%% file: arxiv.tex
\documentclass{article}

\usepackage{microtype}
\usepackage{graphicx}
\usepackage{subcaption}
\usepackage{booktabs}
\usepackage{array}
\usepackage{multirow}
\usepackage{stfloats}
\usepackage{placeins}

\renewcommand{\textfraction}{0.10}

\usepackage{hyperref}

\let\origaddcontentsline\addcontentsline

\usepackage{spancast_arxiv}
\usepackage{titletoc}

\usepackage{amsmath}
\usepackage{amssymb}
\usepackage{mathtools}
\usepackage{amsthm}

\usepackage[capitalize,noabbrev]{cleveref}
\crefname{appendix}{Appendix}{Appendices}
\Crefname{appendix}{Appendix}{Appendices}

\newcommand{\modelrow}[2]{\makebox[1.4em][c]{\raisebox{-0.18em}{\includegraphics[height=0.92em,width=1.35em,keepaspectratio]{#1}}}\hspace{3pt}#2}
\DeclareMathOperator{\RMSNorm}{RMSNorm}
\DeclareMathOperator{\SiLU}{SiLU}

\preprinttitlerunning{Native Draft Architectures for Speculative Decoding in the Coding Era}
\hypersetup{pdfauthor={Haoyang Su, Weiran Huang}}

\begin{document}

\twocolumn[
  \preprinttitle{Native Draft Architectures for Speculative Decoding in the Coding Era}

  \begin{center}
    {\normalsize\bfseries Haoyang Su\textsuperscript{1,2} \qquad Weiran Huang\textsuperscript{2,3}}\par\vspace{7pt}
    {\small \textsuperscript{1}Fudan University \qquad \textsuperscript{2}Shanghai Innovation Institute \qquad \textsuperscript{3}Shanghai Jiao Tong University}
  \end{center}

  \preprintkeywords{Speculative Decoding, Parallel Decoding, Non-Transformer Architectures, Code Generation}

  \vskip 0.16in
  {\centering\captionsetup{hypcap=false}%
    \includegraphics[width=\textwidth]{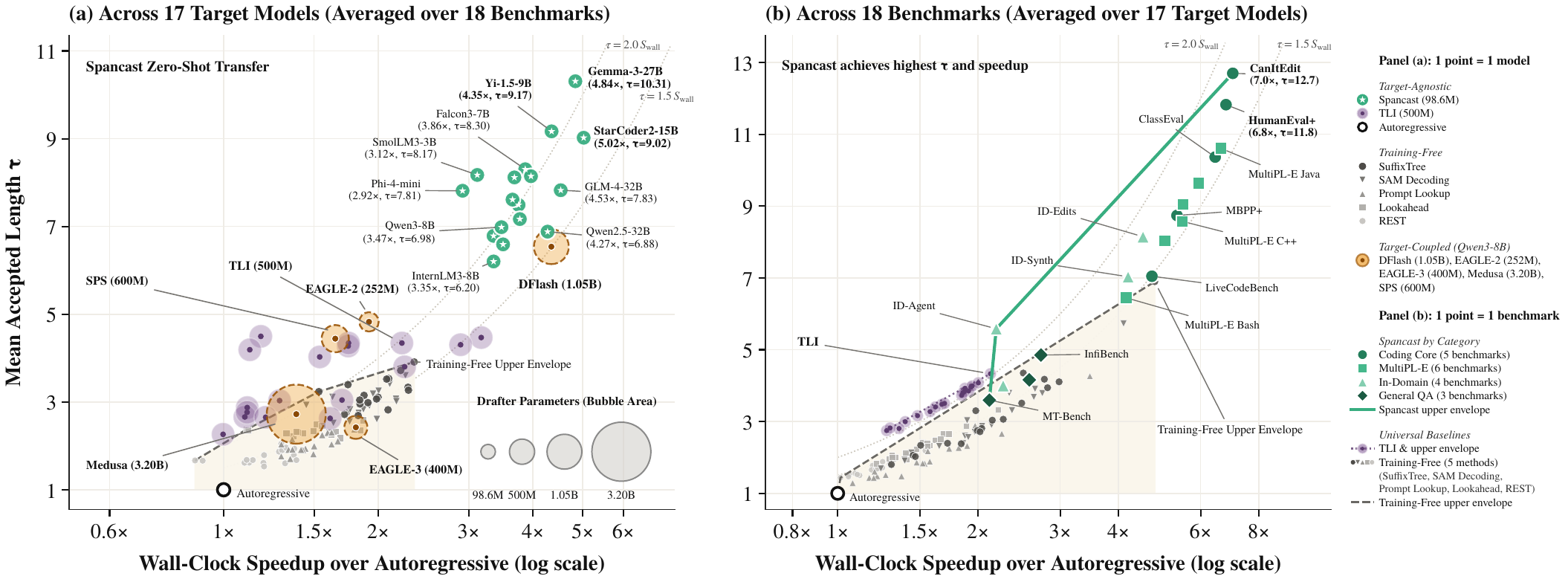}
    \vskip -0.04in
    \captionof{figure}{Mean accepted length $\tau$ versus wall-clock speedup $S_{\mathrm{wall}}$ across 17 target models in 15 families and 18 benchmarks, with dotted lines at $\tau = 2.0\,S_{\mathrm{wall}}$ and $\tau = 1.5\,S_{\mathrm{wall}}$. (a) 18-benchmark mean per model across eight target-agnostic methods and five target-coupled baselines on Qwen3-8B, with bubble area scaled by drafter size. (b) 17-model mean per benchmark across the eight target-agnostic methods.}
    \label{fig:overview}
  \par}
  \vskip 0.18in
]

\begin{abstract}
Modern AI increasingly relies on language model agents that solve tasks by iteratively generating and editing code. Repeatedly producing long code blocks makes token-by-token decoding a major latency bottleneck. Speculative decoding accelerates generation while preserving model outputs by combining a fast draft model with parallel target verification. Unlike natural language, executable code consists largely of predictable syntax and repeated identifiers broken by occasional branching points. However, existing speculative decoding methods fail to exploit the distinct structure of code. Learned drafters rely on stateless Transformer blocks designed for single-step text prediction, while retrieval methods stop at exact substring copies. We introduce \textbf{Spancast}, a native non-Transformer draft architecture with Masked Parallel Tree Decoding. Spancast replaces Transformer layers with Grouped State Channel for stateful recurrence across tokens and Null-Key Attention to skip the prefix via a zero-value key. Masked Parallel Tree Decoding drafts spans in parallel and expands likely branches in constant steps. Spancast surpasses existing learned and retrieval baselines in average acceptance length, lowers inter-token latency across target models, and transfers zero-shot to unseen target models. Code is available at {\urlstyle{same}\mbox{\url{https://github.com/Hoyant-Su/Spancast}}}.
\end{abstract}

\section{Introduction}
\label{sec:intro}

Executable code has become the primary medium through which agents built on large language models (LLMs) solve tasks across domains. In practice, completing real tasks requires many turns of writing programs and revising code from execution feedback~\cite{wang2024codeact,yang2025swesmith,pan2025swegym,su2026cli}, generating long token sequences. Autoregressive LLMs generate only one token per forward pass, making latency scale linearly with sequence length. To break linear scaling while preserving model outputs, speculative decoding~\cite{leviathan2023fast,chen2023accelerating} uses a fast draft model to propose candidate token trees that the target model verifies in parallel~\cite{miao2024specinfer,chen2024sequoia,svirschevski2024specexec,wang2025opttree}.

Practical speedup from speculative decoding on coding agents depends on how many drafted tokens a target model accepts per verification step. In natural language, many words remain plausible at almost every position and accepted spans stay short. In contrast, executable code in agentic workflows follows strict grammar and reuses local identifiers across existing files to form long predictable stretches broken only by occasional branching points. Predictable code spans offer speculative decoding far higher potential speedup on coding agents than open-ended text, provided the draft model can track evolving context across long horizons and cover sparse branching points accurately.

However, existing speculative decoding methods struggle to satisfy both conditions. Learned drafters~\cite{leviathan2023fast,cai2024medusa,li2024eagle2,chen2026dflash} almost uniformly adopt Transformer blocks~\cite{vaswani2017attention,shazeer2020glu}, whose stateless feed-forward networks (FFNs) drop sequential state and whose softmax attention suffers from attention sinks on unseen tokens~\cite{xiao2024efficient}. At decoding time, learned drafters either expand candidate sequences step by step~\cite{chen2023accelerating,li2025eagle3,timor2025accelerating} or predict flat parallel spans that cannot adapt suffixes to alternative branches~\cite{cai2024medusa,chen2026dflash,an2026pard}. Moreover, recent parallel tree extensions~\cite{zhao2026treespark,lee2026cast,zheng2026dforktree} remain tied to target hidden features and Transformer blocks. By contrast, retrieval and training-free methods~\cite{fu2024break,he2024rest,hu2024sam,oliaro2025suffixdecoding} rely on exact context matching or n-gram lookup, lacking neural draft states and halting whenever new code appears. Overall, achieving long accepted spans on coding agents requires a native draft architecture and a constant-depth tree decoder built directly for code.

To align speculative drafting with the structure of code, we introduce \textbf{Spancast}, a native draft architecture with Masked Parallel Tree Decoding. Our contributions are as follows. First, Spancast replaces Transformer blocks with Grouped State Channel (GSC) and Null-Key Attention. GSC replaces stateless FFNs with a grouped recurrent state whose hidden vector stays at unit norm while gated outputs remain free in scale. Null-Key Attention adds a zero-value key with continuous phase shifts, letting attention heads skip the prefix on unseen tokens while preserving exact copying. Second, Masked Parallel Tree Decoding builds verification trees in constant depth. A causal pass scores an initial parallel span to rank likely branches by path probability, and masked parallel passes predict the continuation for each selected branch without sequential rollout. Third, across 18 benchmarks and 17 target models in 15 families, Spancast achieves state-of-the-art acceptance lengths over learned and retrieval baselines and the lowest average inter-token latency (ITL) in zero-shot plain-text transfer, as summarized in \cref{fig:overview}.

\section{Related Work}
\label{sec:related}

\subsection{Speculative Decoding}
\label{sec:rel_sd}

Lossless speculative decoding accelerates autoregressive generation by verifying multiple proposed tokens in one target forward pass while keeping the target distribution exact~\cite{leviathan2023fast,chen2023accelerating}. Sequential neural drafters generate candidate tokens step by step using smaller text-based language models, progressing from linear chains to tree attention verification in SpecInfer~\cite{miao2024specinfer}, adaptive draft trees~\cite{chen2024sequoia,svirschevski2024specexec,wang2025opttree}, and pipelined draft-verify overlap~\cite{liu2025pearl}, while cross-vocabulary mapping removes shared tokenizer constraints~\cite{timor2025accelerating,hu2025griffin,tokentiming2026}. To raise acceptance rates further, feature-based sequential drafters ingest internal target hidden states, advancing from next-feature regression in EAGLE~\cite{li2024eagle} to dynamic confidence trees in EAGLE-2~\cite{li2024eagle2}, multi-layer feature fusion in EAGLE-3~\cite{li2025eagle3}, and related feature-coupled or early-exit self-speculative drafters~\cite{ankner2024hydra,du2024glide,zhang2025hass,elhoushi2024layerskip,liu2024kangaroo,xia2025swift}. Text-based autoregressive drafters incur drafting latency linear in span length, whereas feature-coupled drafters bind every trained model to a single target architecture while keeping sequential rollout depth.

To remove sequential draft loops, parallel neural drafters predict multiple future tokens in a single forward pass. Medusa~\cite{cai2024medusa} appends independent projection heads atop target hidden states, and DFlash~\cite{chen2026dflash} applies block diffusion over target features to generate a flat candidate span in one pass, alongside related target-coupled or target-finetuned parallel drafters~\cite{an2026pard2,liu2025tidar,hu2026jacobiforcing,huang2026domino,cheng2026dspark,zhang2026dflow}. Target-agnostic parallel and diffusion drafters avoid hidden-state coupling~\cite{christopher2025sdd,an2026pard,li2026diffuspec}, while recent block-diffusion extensions introduce tree decoding or iterative refinement~\cite{zhao2026treespark,lee2026cast,zheng2026dforktree,nguyen2026wavefront,moradi2026lookback}. Across both flat and tree-based parallel designs, existing approaches either remain tied to target weights and features or build on Transformer blocks that cannot adapt suffixes across branches in constant depth.

Training-free and retrieval methods avoid auxiliary draft weights altogether by reusing tokens from ongoing generation or indexed corpora. Lookahead Decoding~\cite{fu2024break} and related phrase or token reuse schemes~\cite{zhao2024ouroboros,luo2025tokenrecycling} extract parallel n-gram trajectories directly from target decoding, yet extra per-step target compute and short n-gram windows cap acceptance length and wall-clock speedup. Non-parametric retrieval methods instead match exact continuations from indexed suffix datastores in REST~\cite{he2024rest}, static and dynamic suffix automata in SAM Decoding~\cite{hu2024sam}, or suffix trees built for agentic workflows~\cite{oliaro2025suffixdecoding,lee2026agspec}. Lacking neural context representations, retrieval drafters stall whenever generation shifts from verbatim repetition to new code.

\subsection{Draft Architectures and Sequence Modeling}
\label{sec:rel_arch}

Across learned speculative decoding methods, draft backbones almost uniformly rely on the Transformer block~\cite{vaswani2017attention}, with isolated exceptions exploring recurrent or Mamba draft heads tied to target hidden states~\cite{cheng2024redrafter,choi2025mambadrafter,sun2026ready}. Conventional layers combine gated pointwise FFNs such as SwiGLU~\cite{shazeer2020glu} with rotary position embeddings (RoPE)~\cite{su2024roformer} and softmax self-attention. Pointwise FFN layers discard sequential state between adjacent positions and force prefix attention to absorb all cross-token memory. Meanwhile, softmax normalization constrains weights over visible prefix keys to sum to one. When a query encounters unseen syntax with no useful prefix match, residual probability mass concentrates on early tokens as attention sinks~\cite{xiao2024efficient} and degrades draft representations across abrupt transitions between copying and new generation.

Two broader lines of sequence modeling inform both draft-architecture bottlenecks, yet neither directly solves parallel code drafting. Linear recurrent and state space models retain cross-token memory through recurrence or selective state updates, including RWKV~\cite{peng2023rwkv}, RetNet~\cite{sun2023retnet}, Gated Linear Attention (GLA)~\cite{yang2024gla}, and Mamba~\cite{gu2023mamba}, yet target single-step language modeling and do not separate unit-norm state stability from unconstrained output scale. Separately, pointer-generator heads~\cite{see2017get} blend vocabulary prediction with copying, while zero-output attention heads~\cite{bondarenko2023quantizable} and static attention bias slots~\cite{sun2024massive} curb softmax outliers in autoregressive Transformers but lack query-dependent prefix skipping for parallel draft decoding. Spancast brings both mechanisms directly into speculative decoding by combining GSC and Null-Key Attention with constant-depth Masked Parallel Tree Decoding over plain text.

\section{Method}
\label{sec:method}

\begin{figure*}[t]
\centering
\includegraphics[width=\textwidth]{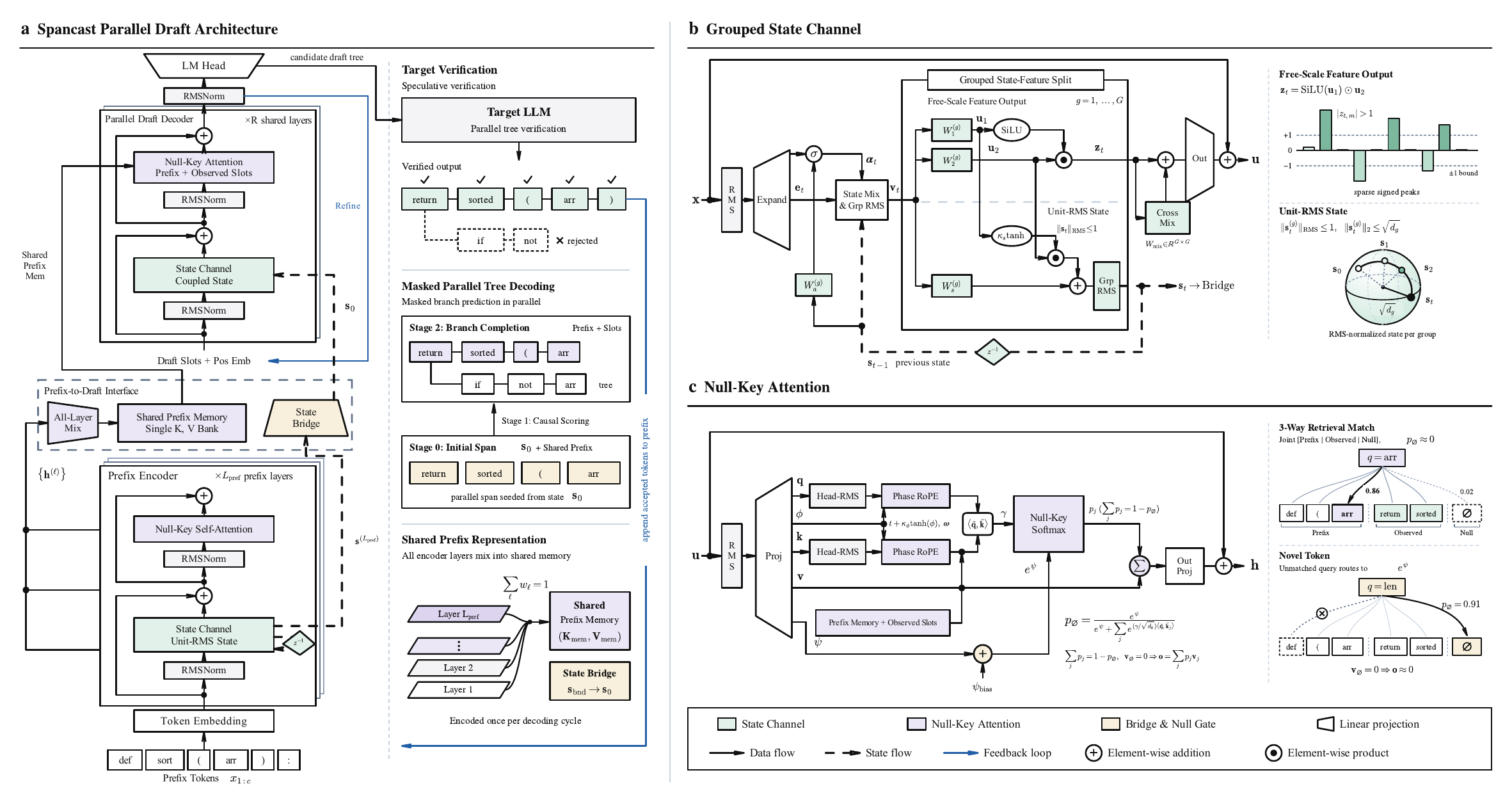}
\caption{Overview of the Spancast architecture and decoding workflow. (a) An $L_{\mathrm{pref}}$-layer prefix encoder feeds a shared $R$-layer parallel draft decoder via an all-layer memory bank and state bridge for Masked Parallel Tree Decoding and lossless verification. (b) Grouped State Channel maintains $G$ parallel unit root mean square (RMS) states while leaving gated residual outputs unconstrained. (c) Null-Key Attention adds a learned zero-value null key $\varnothing$ and continuous phase RoPE to skip the prefix on novel tokens.}
\label{fig:arch}
\end{figure*}

Given a frozen target LLM $\mathcal{M}_{\mathrm{tgt}}$ with prefix $x_{1:c}^{\mathrm{tgt}}$ over vocabulary $\mathcal{V}_{\mathrm{tgt}}$, lossless speculative verification evaluates a candidate tree $\mathcal{T}$ of at most $N_{\mathrm{tree}}$ nodes in parallel and accepts the longest root-to-node path matching greedy decoding of $\mathcal{M}_{\mathrm{tgt}}$~\cite{leviathan2023fast,miao2024specinfer}. Spancast operates over an independent draft vocabulary $\mathcal{V}_d$ and communicates with $\mathcal{M}_{\mathrm{tgt}}$ through plain text, decoupling draft modeling from target representations.

\subsection{Spancast Backbone}
\label{sec:backbone}

As illustrated in \cref{fig:arch}, both the $L_{\mathrm{pref}}$-layer prefix encoder and the parallel draft decoder share the same two-sublayer residual block design composed of GSC and Null-Key Attention, with causal self-attention in the prefix encoder and joint attention over shared prefix memory and observed draft positions in the parallel draft decoder,
\begin{align}
    \mathbf{u}^{(\ell)} &= \mathbf{h}^{(\ell-1)} + \textsc{GroupedState}^{(\ell)}\!\left(\mathbf{h}^{(\ell-1)},\, \mathbf{s}_0^{(\ell)}\right), \nonumber \\
    \mathbf{h}^{(\ell)} &= \mathbf{u}^{(\ell)} + W_o^{(\ell)}\,\textsc{NullKeyAttn}^{(\ell)}\!\left(\mathbf{u}^{(\ell)}\right),
    \label{eq:block}
\end{align}
where $\mathbf{s}_0^{(\ell)}$ denotes the initial recurrent state, set to zero in the prefix encoder and seeded through a state bridge from the prefix boundary in the parallel draft decoder.

\subsubsection{Grouped State Channel}
\label{sec:grouped_state}

Tracking syntax and local identifiers across long prefixes and draft windows requires propagating sequential state across positions. However, unconstrained linear recurrences can drift exponentially in norm over long sequences, while directly normalizing the output residual vector compresses selective channel amplitudes.

GSC resolves the norm-selectivity tension by partitioning channel state width $d_s = G \cdot d_g$ into $G$ parallel groups of dimension $d_g$ and decoupling spherical state updates from unconstrained gated outputs. Taking layer input $\mathbf{x}_t = \mathbf{h}_t^{(\ell-1)}$, learnable-scale RMS normalization~\cite{zhang2019rmsnorm} yields $\hat{\mathbf{x}}_t = \RMSNorm(\mathbf{x}_t)$, and a linear projection produces per-group token evidence $\mathbf{e}_t \in \mathbb{R}^{G \times d_g}$ and per-group scalar gate logits $\boldsymbol{\rho}_t \in \mathbb{R}^G$. For every step $t$ and group $g \in \{1,\dots,G\}$ in parallel,
\begin{align}
    \boldsymbol{\alpha}_t^{(g)} &= \sigma\!\left(W_a^{(g)}\mathbf{s}_{t-1}^{(g)} + \rho_t^{(g)}\mathbf{1}_{d_g} + \mathbf{b}_a^{(g)}\right), \label{eq:alpha} \\
    \mathbf{v}_t^{(g)} &= \RMSNorm_0\bigl(\boldsymbol{\alpha}_t^{(g)}\!\odot\!\mathbf{s}_{t-1}^{(g)} + (1\!-\!\boldsymbol{\alpha}_t^{(g)})\!\odot\!\mathbf{e}_t^{(g)}\bigr), \label{eq:blend} \\
    \mathbf{u}_{1,t}^{(g)} &= W_1^{(g)}\mathbf{v}_t^{(g)},\;\; \mathbf{u}_{2,t}^{(g)} = W_2^{(g)}\mathbf{v}_t^{(g)}, \nonumber \\
    \mathbf{v}_{\mathrm{rot},t}^{(g)} &= W_s^{(g)}\mathbf{v}_t^{(g)}, \label{eq:proj} \\
    \mathbf{z}_t^{(g)} &= \SiLU(\mathbf{u}_{1,t}^{(g)}) \odot \mathbf{u}_{2,t}^{(g)}, \label{eq:chan_output} \\
    \mathbf{s}_t^{(g)} &= \RMSNorm_0\bigl(\mathbf{v}_{\mathrm{rot},t}^{(g)} + \kappa_s\!\tanh(\mathbf{u}_{1,t}^{(g)})\!\odot\!\mathbf{u}_{2,t}^{(g)}\bigr), \label{eq:carry}
\end{align}
where $W_1^{(g)}, W_2^{(g)}, W_a^{(g)}, W_s^{(g)} \in \mathbb{R}^{d_g \times d_g}$ are per-group projection matrices, $\mathbf{b}_a^{(g)} \in \mathbb{R}^{d_g}$ denotes per-channel retention biases, $\kappa_s > 0$ scales the nonlinear state increment, and $\RMSNorm_0(\mathbf{a}) = \mathbf{a} / \sqrt{D^{-1}\|\mathbf{a}\|_2^2 + \varepsilon}$ denotes parameter-free RMS normalization for any $\mathbf{a} \in \mathbb{R}^D$, while $\RMSNorm$ applies trainable channel scales for input pre-normalization and query-key normalization.

\Cref{eq:chan_output,eq:carry} enforce two complementary invariants. For all $t \ge 1$, \cref{eq:carry} restricts the recurrent state norm to $\|\mathbf{s}_t^{(g)}\|_{\mathrm{RMS}} \le 1$, approaching unity up to $\varepsilon$. State propagation remains stable over long prefixes while allowing smooth nonlinear transitions around $\mathbf{v}_{\mathrm{rot},t}^{(g)}$. In contrast, \cref{eq:chan_output} leaves the gated residual output $\mathbf{z}_t^{(g)}$ free in scale and sign to keep active channels sharp while inactive channels vanish. A cross-group bilinear residual couples representations across groups before projecting back to model width $d$,
\begin{align}
    \tilde{\mathbf{z}}_t &= \mathbf{z}_t + \RMSNorm_0\!\left(\mathbf{z}_t \odot (W_{\mathrm{mix}}\mathbf{z}_t)\right) \odot \boldsymbol{\zeta}_{\mathrm{mix}}, \nonumber \\
    \Delta\mathbf{h}_t &= W_o^{\mathrm{ch}}\,\mathrm{vec}(\tilde{\mathbf{z}}_t),
    \label{eq:xmix}
\end{align}
where $\RMSNorm_0$ acts row-wise over each group dimension $d_g$, $W_{\mathrm{mix}} \in \mathbb{R}^{G\times G}$ is a mixing matrix, and $\boldsymbol{\zeta}_{\mathrm{mix}} \in \mathbb{R}^{G\times d_g}$ are channel scales.

\subsubsection{Null-Key Attention}
\label{sec:null_key}

Code drafting alternates constantly between copying prefix spans verbatim and predicting new tokens with no prior occurrence. Under softmax attention enforcing $\sum_{j \in \mathcal{M}(i)} p_{ij} = 1$, queries on unseen tokens must place leftover weight on visible prefix positions, empirically position zero~\cite{xiao2024efficient}, and mix sink values into the residual stream.

Null-Key Attention relaxes the sum-to-one constraint over prefix keys by augmenting valid key set $\mathcal{M}(i)$ for every head $h$ with a query-dependent null key $\varnothing$ carrying zero value vector $\mathbf{v}_\varnothing \equiv \mathbf{0}$. From $\hat{\mathbf{u}}_t = \RMSNorm(\mathbf{u}_t)$, each head with per-head dimension $d_k$ projects query $\mathbf{q}_{t,h}$, key $\mathbf{k}_{t,h}$, value $\mathbf{v}_{t,h}$, scalar phase shift $\phi_{t,h}$, and null logit $\psi_{t,h} = \tilde{\psi}_{t,h} + \psi_{\mathrm{bias},h}$ combining a linear query projection $\tilde{\psi}_{t,h}$ with a per-head bias $\psi_{\mathrm{bias},h}$. Normalized projections $(\hat{\mathbf{q}}_{t,h}, \hat{\mathbf{k}}_{t,h}) = (\RMSNorm(\mathbf{q}_{t,h}), \RMSNorm(\mathbf{k}_{t,h}))$ receive RoPE~\cite{su2024roformer} evaluated at continuous phase $\tilde{t}_h(t) = t + \kappa_\phi \tanh(\phi_{t,h})$ with headwise frequencies $\boldsymbol{\omega}_h \in \mathbb{R}_{>0}^{d_k/2}$ and phase scale $\kappa_\phi > 0$, producing $(\tilde{\mathbf{q}}_{t,h}, \tilde{\mathbf{k}}_{t,h})$. Over $\mathcal{M}(i) \cup \{\varnothing\}$ with trainable inverse temperatures $\gamma_h > 0$, Null-Key Attention computes
\begin{align}
    Z_{i,h} &= e^{\psi_{i,h}} + \sum_{j \in \mathcal{M}(i)} e^{\frac{\gamma_h}{\sqrt{d_k}} \langle \tilde{\mathbf{q}}_{i,h}, \tilde{\mathbf{k}}_{j,h}\rangle}, \nonumber \\
    p_\varnothing(i,h) &= \frac{e^{\psi_{i,h}}}{Z_{i,h}}, \qquad
    p_{ij,h} = \frac{e^{\frac{\gamma_h}{\sqrt{d_k}} \langle \tilde{\mathbf{q}}_{i,h}, \tilde{\mathbf{k}}_{j,h}\rangle}}{Z_{i,h}}, \nonumber \\
    \mathbf{o}_{i,h} &= \sum_{j \in \mathcal{M}(i)} p_{ij,h} \mathbf{v}_{j,h}.
    \label{eq:null_key}
\end{align}
From \cref{eq:null_key}, prefix weights satisfy $\sum_{j \in \mathcal{M}(i)} p_{ij,h} = 1 - p_\varnothing(i,h) \in (0, 1)$. On novel tokens, increasing $\psi_{i,h}$ concentrates probability mass on $\varnothing$ and drives $\mathbf{o}_{i,h} \to \mathbf{0}$, whereas on copied spans $p_\varnothing(i,h)$ drops toward zero and attention sharpens onto matching prefix keys.

\subsection{Masked Parallel Tree Decoding}
\label{sec:solver}

Let $y_{1:K}$ denote a $K$-token draft continuation following draft prefix $x_{1:c}$, with horizon $K_{\mathrm{train}}$ during training and $K_{\mathrm{infer}}$ during decoding. Optimal tree pruning ranks every candidate path $y_{1:k}$ by exact joint reach probability $P(y_{1:k} \mid x_{1:c}) = \prod_{j=1}^k P(y_j \mid x_{1:c}, y_{1:j-1})$. Flat parallel predictors estimate only marginals $P(y_k \mid x_{1:c})$, whereas autoregressive tree drafters evaluate exact next-token distributions at linear depth $O(K)$. Masked Parallel Tree Decoding executes three shared-decoder passes of depths $R \in \{R_0, R_{\mathrm{path}}, R_1\}$, cycling $N_{\mathrm{cells}}$ parameter-shared decoder cells with per-layer depth embeddings $\mathbf{e}_{\mathrm{depth}}^{(r)}$ and residual scales $(\eta_{\mathrm{ch}}^{(r)}, \eta_{\mathrm{att}}^{(r)})$, yielding constant total depth $R_0 + R_{\mathrm{path}} + 2 R_1$ independent of $K$.

\paragraph{Shared prefix memory and state bridge.}
All stages of the parallel draft decoder attend to one shared prefix representation $\mathcal{C}_{\mathrm{mem}} = (\mathbf{K}_{\mathrm{mem}}, \mathbf{V}_{\mathrm{mem}}, \mathbf{s}_{\mathrm{bnd}})$ formed from convex layer mixtures,
\begin{equation}
    \mathbf{h}_{\mathrm{lex}} = \sum_{\ell=1}^{L_{\mathrm{pref}}} w_{\mathrm{lex},\ell}\,\mathbf{h}^{(\ell)}, \quad
    \mathbf{h}_{\mathrm{ctx}} = \sum_{\ell=1}^{L_{\mathrm{pref}}} w_{\mathrm{ctx},\ell}\,\mathbf{h}^{(\ell)}.
    \label{eq:layer_mix}
\end{equation}
Normalized linear projections map $(\mathbf{h}_{\mathrm{lex}}, \mathbf{h}_{\mathrm{ctx}})$ into shared prefix keys and values $(\mathbf{K}_{\mathrm{mem}}, \mathbf{V}_{\mathrm{mem}})$, while the state bridge projects the final encoder state at position $c$ via $\mathbf{s}_{\mathrm{bnd},c} = W_{\mathrm{bnd}}\RMSNorm(\mathrm{vec}(\mathbf{s}_c^{(L_{\mathrm{pref}})}))$ and applies group-wise $\RMSNorm_0$ to form $\mathbf{s}_0$ seeding all decoder layers.

\paragraph{Initial span and causal path scoring.}
Starting from masked horizon queries, Stage~0 applies $R_0$ layers of the parallel draft decoder to produce initial span states $H_{\mathrm{blk}} \in \mathbb{R}^{K \times d}$ and greedy primary path $\mathbf{y}^{(0)}$. Stage~1 fuses projected primary-path embeddings $E_{\mathrm{in}} = \RMSNorm(\mathrm{Emb}(\mathbf{y}^{(0)}))W_{\mathrm{in}}^\top \in \mathbb{R}^{K \times d}$ with $H_{\mathrm{blk}}$ through gated residual mapping
\begin{align}
    \Phi(E_{\mathrm{in}}, H_{\mathrm{blk}}) &= E_{\mathrm{in}} + \sigma\Bigl(\RMSNorm(E_{\mathrm{in}})(W_1^{\Phi})^\top \nonumber \\
    &\quad + \RMSNorm(H_{\mathrm{blk}})(W_2^{\Phi})^\top + \mathbf{1}_K\mathbf{b}_{\Phi}^\top\Bigr) \nonumber \\
    &\quad \odot \left(H_{\mathrm{blk}}(W_3^{\Phi})^\top\right),
    \label{eq:cond_fuse}
\end{align}
with projections $W_1^{\Phi}, W_2^{\Phi}, W_3^{\Phi} \in \mathbb{R}^{d \times d}$ and bias $\mathbf{b}_{\Phi} \in \mathbb{R}^d$, and runs $R_{\mathrm{path}}$ causally masked layers to compute causal token probabilities $q_k(y) = P_\theta(y \mid x_{1:c}, y_{1:k-1}^{(0)})$ and cumulative reach probabilities $\pi_k = \prod_{j=1}^k q_j(y_j^{(0)})$ with $\pi_0 = 1$.

\paragraph{Two-level masked branch completion.}
Stage~2 selects top-$B$ branch alternatives $(a_b^{(1)}, \tilde{y}_b^{(1)})$ maximizing $\pi_{a-1}\cdot q_a(\tilde{y})$ over $\tilde{y} \neq y_a^{(0)}$, masks suffix positions $k > a_b^{(1)}$, and runs $R_1$ decoder layers via \cref{eq:cond_fuse} to predict $P_\theta(y_k \mid x_{1:c}, y_{1:a_b^{(1)}-1}^{(0)}, \tilde{y}_b^{(1)})$ across all suffix positions in parallel. Applying one additional top-$B$ expansion forms verification tree $\mathcal{T}$ mapped to target text, with complete decoding procedures detailed in \cref{alg:spancast_infer}.

\subsection{Composite Masked Training Objective}
\label{sec:training_systems}

To copy local identifiers accurately while generating new tokens, output distributions $\mathrm{MixDist}(H, \mathcal{C}_{\mathrm{mem}})$ at every predicting state use a gated pointer-generator head~\cite{see2017get} mixing a tied vocabulary softmax with direct copying attention over prefix positions $t \le c$, with corresponding negative log-likelihood (NLL) $\mathrm{MixNLL}$. Given a draft-tokenized sequence $x_{1:T+1}$, Spancast optimizes all four prediction objectives jointly over sampled prefix positions $c \in \mathcal{P}$,
\begin{align}
    \mathcal{L}(\theta) &= \lambda_{\mathrm{pref}}\mathcal{L}_{\mathrm{pref}} + \lambda_{\mathrm{blk}}\mathcal{L}_{\mathrm{blk}} \nonumber \\
    &\quad + \lambda_{\mathrm{path}}\mathcal{L}_{\mathrm{path}} + \lambda_{\mathrm{branch}}\mathcal{L}_{\mathrm{branch}}.
    \label{eq:loss}
\end{align}
Here $\mathcal{L}_{\mathrm{pref}}$ is prefix next-token negative log-likelihood, $\mathcal{L}_{\mathrm{blk}}$ applies decaying horizon weights $\mu_k$ across span offsets, $\mathcal{L}_{\mathrm{path}}$ supervises causal path scoring from $H_{\mathrm{blk}}$, and $\mathcal{L}_{\mathrm{branch}}$ computes masked branch continuation loss with position weights $\mu_k^{\mathrm{branch}}$ over $k > a$ for $a \sim \mathcal{U}\{1,\dots,K-1\}$, jointly optimizing all stages end-to-end as summarized in \cref{alg:spancast_train}.

\section{Results}
\label{sec:results}


\subsection{Dataset Usage and Construction}
\label{sec:data}

\begin{table*}[t]
\centering
\caption{Main benchmark comparison on Qwen3-8B, reporting mean accepted tokens per step ($\tau$, higher is better) and ITL (ms/tok, lower is better) in parentheses. Params lists drafter size and Target-Agnostic indicates zero-shot cross-model portability. Bold marks best $\tau$, underline marks second best, and MultiPL-E aggregates six languages (\cref{tab:app_qwen3_8b}).}
\label{tab:main_benchmarks}
\renewcommand{\arraystretch}{0.89}
\resizebox{\textwidth}{!}{%
\begin{tabular}{lrcrrrrrrrrrrrrr}
\toprule
\multirow{2}{*}{\textbf{Method}} & \multirow{2}{*}{\textbf{Params}} & \multirow{2}{*}{\textbf{Target-Agnostic}} & \multicolumn{4}{c}{\textbf{In-Domain}} & \multicolumn{6}{c}{\textbf{Coding}} & \multicolumn{3}{c}{\textbf{General QA}} \\
\cmidrule(lr){4-7} \cmidrule(lr){8-13} \cmidrule(lr){14-16}
 & & & Edits & Synth & Agent & QA & CanItEdit & ClassEval & HumanEval+ & MBPP+ & LiveCode & MultiPL-E & InfiBench & StackEval & MT-Bench \\
\midrule
Autoregressive & -- & -- & 1.00 (6.56) & 1.00 (6.65) & 1.00 (7.13) & 1.00 (6.66) & 1.00 (6.83) & 1.00 (6.86) & 1.00 (6.51) & 1.00 (6.45) & 1.00 (6.87) & 1.00 (6.48) & 1.00 (6.57) & 1.00 (6.56) & 1.00 (6.38) \\
\midrule
\multicolumn{16}{l}{\textit{Pretrained Checkpoints}} \\
SPS & 600M & $\times$ & 3.98 (4.37) & 4.19 (4.17) & 3.91 (4.79) & 3.34 (5.45) & 5.40 (3.04) & 4.84 (3.47) & 4.90 (3.62) & 4.64 (3.63) & 4.49 (3.81) & 4.99 (3.41) & 3.56 (5.00) & 3.29 (5.04) & 3.51 (5.24) \\
TLI & 500M & $\checkmark$ & 3.80 (4.07) & 3.92 (4.03) & 3.56 (4.36) & 3.07 (5.00) & 5.41 (2.75) & 4.66 (3.29) & 4.79 (3.29) & 4.52 (3.39) & 4.09 (3.76) & 4.94 (3.12) & 3.36 (4.90) & 3.02 (5.27) & 3.09 (5.23) \\
DFlash & 1.05B & $\times$ & \underline{4.94} (1.79) & \underline{5.27} (1.66) & \textbf{4.77} (1.94) & \underline{3.58} (2.60) & \underline{9.72} (0.83) & \underline{7.67} (1.14) & \underline{9.12} (1.00) & \underline{6.68} (1.26) & \textbf{6.92} (1.21) & \underline{7.82} (1.14) & 4.22 (2.21) & \underline{3.74} (2.33) & \textbf{4.17} (2.56) \\
EAGLE-3 & 400M & $\times$ & 2.30 (3.83) & 2.34 (3.73) & 2.34 (4.05) & 2.01 (4.68) & 2.89 (3.09) & 2.73 (3.25) & 2.74 (3.07) & 2.42 (3.45) & 2.34 (3.37) & 2.52 (3.43) & 2.16 (4.19) & 2.07 (4.36) & 2.11 (4.11) \\
\midrule
\multicolumn{16}{l}{\textit{Training-Free}} \\
SuffixTree & 0 & $\checkmark$ & 3.17 (3.28) & 2.18 (4.35) & 2.32 (4.48) & 1.77 (5.22) & 6.93 (1.34) & 3.43 (2.76) & 3.80 (2.72) & 2.53 (3.58) & 2.27 (3.77) & 3.17 (2.98) & 2.25 (4.71) & 1.92 (4.71) & 1.60 (5.73) \\
SAM Decoding & 0 & $\checkmark$ & 2.92 (3.49) & 2.12 (4.38) & 2.21 (4.77) & 1.67 (5.55) & 5.84 (1.55) & 3.19 (2.91) & 3.56 (2.76) & 2.48 (3.61) & 2.31 (3.58) & 3.00 (3.17) & 2.03 (5.02) & 1.78 (5.16) & 1.51 (6.02) \\
Prompt Lookup & 0 & $\checkmark$ & 2.26 (3.94) & 1.43 (5.51) & 1.59 (5.74) & 1.31 (6.19) & 4.36 (1.84) & 2.34 (3.52) & 2.03 (4.07) & 1.39 (5.49) & 1.53 (4.38) & 2.07 (4.02) & 1.63 (5.63) & 1.44 (5.54) & 1.19 (6.42) \\
Lookahead & 0 & $\checkmark$ & 2.45 (4.10) & 2.10 (4.74) & 2.19 (4.99) & 1.92 (5.25) & 3.32 (2.99) & 2.72 (3.79) & 2.38 (4.17) & 1.98 (4.94) & 1.87 (4.88) & 2.48 (4.10) & 2.06 (5.00) & 2.08 (4.95) & 1.78 (5.44) \\
REST & 0 & $\checkmark$ & 1.46 (6.46) & 1.78 (5.55) & 1.75 (6.15) & 1.36 (7.02) & 1.64 (6.10) & 1.55 (6.19) & 2.00 (4.78) & 2.12 (4.33) & 2.02 (5.45) & 1.56 (5.95) & 1.39 (6.56) & 1.32 (7.16) & 1.33 (6.91) \\
\midrule
\multicolumn{16}{l}{\textit{Trained Drafters}} \\
Medusa & 3.20B & $\times$ & 2.35 (5.33) & 3.01 (4.34) & 2.74 (4.96) & 2.12 (6.09) & 2.95 (4.44) & 2.89 (4.35) & 3.33 (3.78) & 3.52 (3.53) & 3.14 (4.22) & 2.76 (4.48) & 2.24 (5.64) & 2.10 (5.96) & 2.08 (6.34) \\
EAGLE-2 & 252M & $\times$ & 4.57 (3.51) & 5.01 (3.31) & \underline{4.43} (3.94) & \textbf{3.77} (4.34) & 5.29 (3.13) & 5.26 (3.10) & 5.40 (3.01) & 5.39 (2.96) & 4.94 (3.35) & 5.15 (3.12) & \underline{4.23} (3.95) & \textbf{4.03} (4.05) & \underline{3.63} (4.60) \\
\textbf{Spancast} & 98.6M & $\checkmark$ & \textbf{6.06} (1.85) & \textbf{6.02} (1.93) & 4.04 (3.65) & 3.23 (3.58) & \textbf{12.31} (1.01) & \textbf{8.46} (1.20) & \textbf{10.17} (1.13) & \textbf{7.78} (1.37) & \underline{6.29} (1.61) & \textbf{8.42} (1.28) & \textbf{4.30} (2.90) & 3.54 (2.89) & 3.01 (3.42) \\
\bottomrule
\end{tabular}%
}
\end{table*}

Spancast trains over an independent byte-pair encoding vocabulary~\cite{sennrich2016bpe} on a public code and question answering (QA) corpus partitioned into 90\% training, 9.9\% validation, and 0.1\% test splits. The corpus combines source code and code edits from The Stack~\cite{kocetkov2023stack} and CommitPackFT~\cite{muennighoff2024octopack} with code synthesis, execution feedback, coding agents, and general QA from OpenCoder~\cite{huang2024opencoder}, OpenCodeInterpreter~\cite{zheng2024opencodeinterpreter}, SWE-smith~\cite{yang2025swesmith}, SWE-Gym~\cite{pan2025swegym}, CodeAct~\cite{wang2024codeact}, and UltraChat~\cite{ding2023ultrachat}.

Evaluation spans 18 benchmarks, starting with four in-domain sets, Edits, Synth, Agent, and QA, drawn from the 0.1\% test partition. External coding benchmarks include CanItEdit~\cite{cassano2024canitedit}, ClassEval~\cite{du2024classeval}, HumanEval+~\cite{liu2023evalplus}, MBPP+~\cite{liu2023evalplus}, LiveCodeBench~\cite{jain2025livecodebench}, and six languages from MultiPL-E~\cite{cassano2023multiple}, while InfiBench~\cite{li2024infibench}, StackEval~\cite{shah2024stackeval}, and MT-Bench~\cite{zheng2023mtbench} evaluate QA. Further data preparation details appear in \cref{app:data}.

\subsection{Experimental Configuration}
\label{sec:config}

\begin{table*}[t]
\centering
\caption{Zero-shot generalization across 17 target models, reporting mean $\tau$ and ITL (ms/tok) in parentheses. Bold marks best $\tau$ and underline marks second best, with per-benchmark results in \crefrange{tab:app_qwen3_8b}{tab:app_exaone3_5_8b}.}
\label{tab:main_transfer}
\renewcommand{\arraystretch}{0.87}
\resizebox{\textwidth}{!}{%
\begin{tabular}{lrrrrrrrr}
\toprule
\multirow{2}{*}{\textbf{Target Model}} & \multirow{2}{*}{Autoregressive} & \textbf{Pretrained} & \multicolumn{5}{c}{\textbf{Training-Free}} & \textbf{Trained} \\
\cmidrule(lr){3-3} \cmidrule(lr){4-8} \cmidrule(lr){9-9}
 & & TLI & SuffixTree & SAM Decoding & Prompt Lookup & Lookahead & REST & \textbf{Spancast} \\
\midrule
\multicolumn{9}{l}{\textit{3B--9B Target Models}} \\
\modelrow{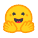}{SmolLM3-3B} & 1.00 (3.36) & \underline{4.50} (2.84) & 3.40 (1.92) & 3.11 (2.06) & 2.15 (2.47) & 2.38 (3.03) & 1.66 (3.69) & \textbf{8.17} (1.08) \\
\modelrow{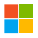}{Phi-4-mini} & 1.00 (3.80) & \underline{4.19} (3.38) & 3.24 (2.48) & 2.93 (2.62) & 2.04 (2.93) & 2.35 (3.40) & 1.67 (4.32) & \textbf{7.81} (1.30) \\
\modelrow{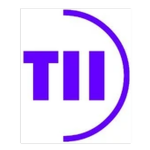}{Falcon3-7B} & 1.00 (5.79) & 2.87 (5.21) & \underline{3.15} (3.08) & 2.97 (3.16) & 1.91 (4.32) & 2.28 (4.37) & 2.05 (4.47) & \textbf{8.30} (1.50) \\
\modelrow{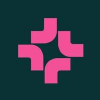}{OLMo-2-7B} & 1.00 (6.03) & \underline{4.03} (3.92) & 2.72 (3.51) & 2.52 (3.69) & 1.77 (4.66) & 2.23 (4.41) & 1.62 (5.38) & \textbf{6.79} (1.80) \\
\modelrow{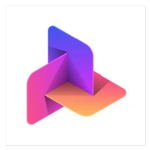}{EXAONE-3.5-7.8B} & 1.00 (6.26) & 2.66 (5.70) & \underline{2.69} (3.43) & 2.55 (3.56) & 1.71 (4.65) & 2.28 (4.39) & 1.87 (4.89) & \textbf{6.59} (1.79) \\
\modelrow{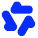}{Qwen3-8B} & 1.00 (6.61) & \underline{4.28} (3.78) & 2.96 (3.59) & 2.76 (3.77) & 1.94 (4.58) & 2.32 (4.44) & 1.62 (6.02) & \textbf{6.98} (1.90) \\
\modelrow{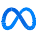}{Llama-3.1-8B} & 1.00 (6.16) & \underline{4.34} (3.52) & 2.98 (3.22) & 2.75 (3.36) & 1.91 (4.31) & 2.30 (4.42) & 1.68 (5.40) & \textbf{7.49} (1.64) \\
\modelrow{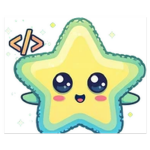}{OpenCoder-8B} & 1.00 (6.02) & 2.77 (5.42) & \underline{3.53} (2.87) & 3.25 (3.01) & 2.30 (3.78) & 2.49 (3.97) & 1.68 (5.43) & \textbf{8.15} (1.52) \\
\modelrow{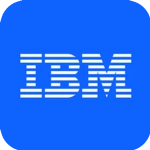}{Granite-3.3-8B} & 1.00 (6.94) & 3.03 (5.40) & \underline{3.04} (3.77) & 2.83 (3.94) & 1.92 (5.09) & 2.32 (5.00) & 1.79 (5.79) & \textbf{8.12} (1.88) \\
\modelrow{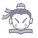}{InternLM3-8B} & 1.00 (7.28) & 2.26 (7.30) & \underline{3.11} (3.65) & 2.91 (3.79) & 1.91 (5.15) & 2.35 (4.87) & 1.90 (5.61) & \textbf{6.20} (2.17) \\
\modelrow{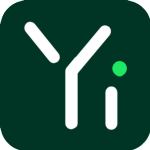}{Yi-1.5-9B} & 1.00 (7.62) & 2.65 (6.32) & \underline{3.72} (3.45) & 3.41 (3.62) & 2.25 (4.90) & 2.46 (4.90) & 1.96 (5.76) & \textbf{9.17} (1.75) \\
\midrule
\multicolumn{9}{l}{\textit{14B--32B Target Models}} \\
\modelrow{figures/model_logos/qwen.pdf}{Qwen3-14B} & 1.00 (11.03) & \underline{4.34} (4.96) & 3.07 (5.56) & 2.83 (5.90) & 2.00 (7.35) & 2.32 (6.88) & 1.61 (9.23) & \textbf{7.17} (2.93) \\
\modelrow{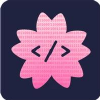}{StarCoder2-15B} & 1.00 (12.11) & 3.04 (7.12) & \underline{3.34} (5.30) & 3.07 (5.59) & 2.04 (7.47) & 2.26 (7.46) & 1.94 (8.82) & \textbf{9.02} (2.41) \\
\modelrow{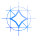}{Gemma-3-27B} & 1.00 (21.06) & 2.63 (13.07) & \underline{3.91} (8.97) & 3.60 (9.33) & 2.38 (11.73) & 2.58 (11.26) & 1.79 (15.38) & \textbf{10.31} (4.35) \\
\modelrow{figures/model_logos/meta.pdf}{Muse-Glimmer} & 1.00 (21.16) & \underline{3.80} (9.40) & 3.52 (10.19) & 3.18 (10.83) & 2.31 (13.04) & 2.31 (12.81) & 1.53 (17.66) & \textbf{7.61} (5.80) \\
\modelrow{figures/model_logos/qwen.pdf}{Qwen2.5-32B} & 1.00 (24.26) & \underline{4.47} (7.65) & 2.82 (11.61) & 2.61 (12.21) & 1.81 (16.23) & 2.18 (14.37) & 1.68 (17.51) & \textbf{6.88} (5.68) \\
\modelrow{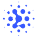}{GLM-4-32B} & 1.00 (24.14) & \underline{4.30} (8.35) & 3.27 (10.55) & 3.01 (11.13) & 2.11 (14.47) & 2.35 (13.10) & 1.60 (18.33) & \textbf{7.83} (5.33) \\
\bottomrule
\end{tabular}%
}
\end{table*}

All experiments run on one NVIDIA H100 GPU in bfloat16 using vLLM~\cite{kwon2023vllm} under greedy decoding at batch size 1 and maximum length 8,192, reporting mean acceptance length $\tau$ and ITL in milliseconds per token. Zero-shot evaluation spans 17 target LLMs across 15 families~\cite{qwen2025qwen3,grattafiori2024llama3,qwen2024qwen25,glm2024chatglm,gemma2025gemma3,meta2026museglimmer,lozhkov2024starcoder2,olmo2025olmo2,young2024yi,exaone2024exaone35,huang2024opencoder,microsoft2025phi4mini,bakouch2025smollm3,tii2024falcon3,granite2024granite3,internlm2025internlm3}, with Qwen3-8B serving as the primary benchmark target for trained baselines and parameter-matched ablations.

Besides autoregressive decoding, speculative baselines span three families. Pretrained drafters include Speculative Sampling (SPS)~\cite{leviathan2023fast,chen2023accelerating} with Qwen3-0.6B~\cite{qwen2025qwen3}, Token-Level Intersection (TLI)~\cite{timor2025accelerating} with Qwen2.5-0.5B~\cite{qwen2024qwen25}, DFlash~\cite{chen2026dflash}, and EAGLE-3~\cite{li2025eagle3}. Training-free retrieval methods comprise SuffixTree~\cite{oliaro2025suffixdecoding}, SAM Decoding~\cite{hu2024sam}, Prompt Lookup~\cite{saxena2023promptlookup}, Lookahead Decoding~\cite{fu2024break}, and REST~\cite{he2024rest}. Target-coupled drafters Medusa~\cite{cai2024medusa} and EAGLE-2~\cite{li2024eagle2} train alongside Spancast for one epoch with AdamW~\cite{loshchilov2019adamw} under the hyperparameters in \cref{tab:app_hyperparams}.

\subsection{Main Results}
\label{sec:main_results}

\begin{table*}[t]
\centering
\caption{Zero-shot ablation study averaged over all 17 target models under matched drafter parameters, reporting mean $\tau$ and ITL (ms/tok) in parentheses. Removing Spancast blocks replaces all blocks with Transformer layers. Bold marks best $\tau$ and underline marks second best, with per-model and per-domain breakdowns in \crefrange{tab:app_ablation_17models}{tab:app_domain_ablation_qa}.}
\label{tab:main_ablation}
\renewcommand{\arraystretch}{0.88}
\resizebox{\textwidth}{!}{%
\begin{tabular}{lccccccc}
\toprule
\multirow{2}{*}{\textbf{Variant}} & \multicolumn{4}{c}{\textbf{By Domain (17-Model Mean)}} & \multicolumn{2}{c}{\textbf{By Target Scale (18 Benchmarks)}} & \textbf{Overall} \\
\cmidrule(lr){2-5} \cmidrule(lr){6-7} \cmidrule(lr){8-8}
 & In-Domain (4) & Coding Core (5) & MultiPL-E (6) & General QA (3) & 3B--9B (11) & 14B--32B (6) & 17-Model Mean \\
\midrule
\textbf{Spancast ($B = 16$)} & \textbf{6.19} (3.53) & \textbf{10.14} (1.82) & \textbf{8.72} (1.87) & \textbf{4.20} (4.34) & \textbf{7.62} (1.67) & \textbf{8.14} (4.42) & \textbf{7.80} (2.64) \\
\midrule
\multicolumn{8}{l}{\textit{Architecture Ablations}} \\
\quad w/o Grouped State Channel & 5.82 (3.80) & 9.44 (2.07) & 8.15 (1.93) & 4.03 (4.38) & 7.11 (1.79) & 7.67 (4.64) & 7.31 (2.79) \\
\quad w/o State Recurrence & 5.66 (3.87) & 9.15 (2.10) & 7.82 (2.03) & 3.93 (4.51) & 6.87 (1.85) & 7.41 (4.76) & 7.06 (2.87) \\
\quad w/o Cross-Group Mix & \underline{6.16} (3.47) & \underline{10.13} (1.80) & \underline{8.67} (1.84) & \underline{4.18} (4.29) & \underline{7.58} (1.66) & \underline{8.12} (4.33) & \underline{7.77} (2.60) \\
\quad w/o Null-Key Attention & 6.11 (3.30) & 9.97 (1.82) & 8.50 (1.91) & 4.14 (4.34) & 7.48 (1.66) & 7.96 (4.33) & 7.65 (2.60) \\
\quad w/o Spancast Blocks & 5.97 (3.58) & 9.70 (1.90) & 8.33 (1.92) & 4.11 (4.34) & 7.30 (1.69) & 7.82 (4.52) & 7.48 (2.68) \\
\midrule
\multicolumn{8}{l}{\textit{Masked Parallel Tree Decoding Ablations}} \\
\quad Stage-0 Only (Flat Span) & 3.60 (5.57) & 5.87 (3.12) & 4.84 (3.24) & 2.40 (6.93) & 4.29 (2.74) & 4.72 (7.28) & 4.45 (4.34) \\
\quad w/o Stage-1 Causal Scoring & 5.56 (3.69) & 8.96 (1.99) & 7.67 (2.06) & 3.83 (4.53) & 6.73 (1.79) & 7.25 (4.69) & 6.92 (2.81) \\
\quad Level-1 Branching Only & 5.68 (3.67) & 9.33 (1.93) & 7.90 (2.00) & 3.85 (4.52) & 6.95 (1.75) & 7.46 (4.64) & 7.13 (2.77) \\
\quad Branch Width ($B = 4$) & 5.43 (3.98) & 9.15 (2.04) & 7.70 (2.09) & 3.58 (4.97) & 6.73 (1.88) & 7.24 (4.99) & 6.91 (2.97) \\
\quad Branch Width ($B = 8$) & 5.87 (3.67) & 9.79 (1.88) & 8.34 (1.93) & 3.92 (4.56) & 7.27 (1.73) & 7.79 (4.59) & 7.46 (2.74) \\
\bottomrule
\end{tabular}%
}
\end{table*}

\begin{table}[t]
\centering
\caption{Controlled 100M-parameter backbone comparison with a shared decoding head after 72,000 steps, reporting validation prefix NLL ($\downarrow$) and expected accepted chain and tree lengths ($\uparrow$). Bold marks best and underline marks second best.}
\label{tab:main_arch_baselines}
\renewcommand{\arraystretch}{0.89}
\resizebox{\columnwidth}{!}{%
\setlength{\tabcolsep}{5pt}
\begin{tabular}{lrrrr}
\toprule
\textbf{Backbone Architecture} & \textbf{Params} & \textbf{NLL $\downarrow$} & \textbf{Chain $\uparrow$} & \textbf{Tree $\uparrow$} \\
\midrule
Transformer~\cite{vaswani2017attention} & 99.8M & \underline{1.29} & 6.42 & 8.30 \\
RetNet~\cite{sun2023retnet} & 99.1M & 1.40 & 5.40 & 7.60 \\
GLA~\cite{yang2024gla} & 98.8M & 1.36 & 5.24 & 7.82 \\
Mamba-2~\cite{dao2024mamba2} & 99.1M & \textbf{1.28} & \underline{6.69} & 8.36 \\
RWKV-7~\cite{peng2025rwkv7} & 99.3M & \textbf{1.28} & 6.46 & \underline{8.56} \\
\textbf{Spancast} & 98.6M & 1.30 & \textbf{7.04} & \textbf{8.70} \\
\bottomrule
\end{tabular}%
}
\end{table}

Spancast achieves the longest accepted spans on eight of the thirteen Qwen3-8B benchmark groups in \cref{tab:main_benchmarks} despite using only 98.6M parameters, peaking at 12.31 tokens per step on CanItEdit and 10.17 on HumanEval+ while cutting ITL by nearly 6 to 7 times over autoregressive decoding. Training-free retrieval drops sharply whenever exact prompt overlap is sparse, whereas target-coupled 1.05B DFlash uses more than ten times as many parameters yet trails Spancast on nearly every code editing and synthesis suite. Conversely, on low-reuse, high-entropy open tasks such as Agent, QA, LiveCodeBench, StackEval, and MT-Bench, target-coupled DFlash and EAGLE-2 retain an acceptance advantage by reading hidden states directly from the target model, whereas Spancast relies solely on plain-text context. Lossless verification and token-level decoding traces are documented in \cref{app:lossless,app:case_studies}.

Operating on plain text, one Spancast drafter traces the upper latency-acceptance frontier in \cref{fig:overview} and beats every training-free baseline and TLI across all 17 target models in \cref{tab:main_transfer}, with mean acceptance spanning 6.20 to 10.31 tokens per step. Long accepted spans pair with low drafting overhead to cut decoding latency substantially across both 3B--9B and 14B--32B targets, with full per-benchmark heatmaps and sample distributions in \cref{fig:app_17x18_heatmap,fig:app_distributions}.

\subsection{Ablations}
\label{sec:ablations}

\begin{figure*}[t]
\centering
\includegraphics[width=\textwidth]{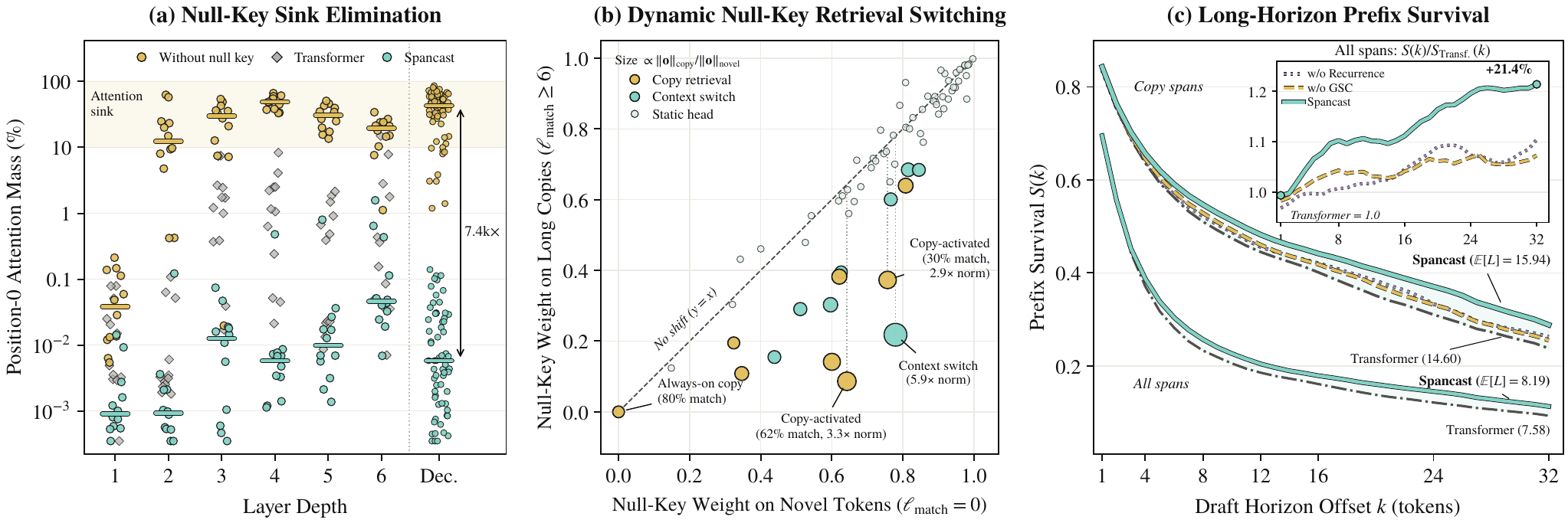}
\vspace{-6pt}
\caption{Internal architectural mechanisms of Spancast on Qwen3-8B. (a) Novel-token position-0 attention mass per head with layer medians (bars), showing Null-Key Attention eliminates the decoder attention sink. (b) Prefix-head null-key weights on novel tokens ($\ell_{\mathrm{match}}{=}0$) versus long copies ($\ell_{\mathrm{match}}{\ge}6$) by prefix match length $\ell_{\mathrm{match}}$. (c) Prefix survival over a 32-token horizon, with slower decay and longer expected chains than a matched Transformer.}
\label{fig:arch_mechanisms}
\end{figure*}

Full Spancast leads every domain and target scale tier in \cref{tab:main_ablation}, averaging 7.80 tokens per step across all 17 models. Removing GSC or disabling state recurrence causes the largest architectural losses, while removing Null-Key Attention or reverting to Transformer layers degrades acceptance consistently across small and large targets. On the decoding side, Masked Parallel Tree Decoding raises average acceptance from 4.45 on flat Stage-0 spans to 7.80 while cutting mean ITL by nearly 40\%, with steady gains from causal path scoring, two-level branching, and wider branch budgets.

Strong next-token perplexity alone does not maximize parallel span drafting. Under a matched 100M budget in \cref{tab:main_arch_baselines}, Mamba-2 and RWKV-7 achieve slightly lower single-step prefix NLL, yet Spancast delivers the longest accepted chains and verification trees, a ranking that carries over to downstream tree decoding in \cref{tab:app_arch_baselines_test} and multi-scale scaling in \cref{fig:app_arch_scaling}. Pure recurrent and state space backbones compress prefix history into fixed-size states that blur exact token alignment on long edits, whereas stateless Transformers lack continuous local state tracking.

\subsection{Mechanistic Analysis}
\label{sec:mechanistic_results}

\begin{figure*}[t]
\centering
\includegraphics[width=\textwidth]{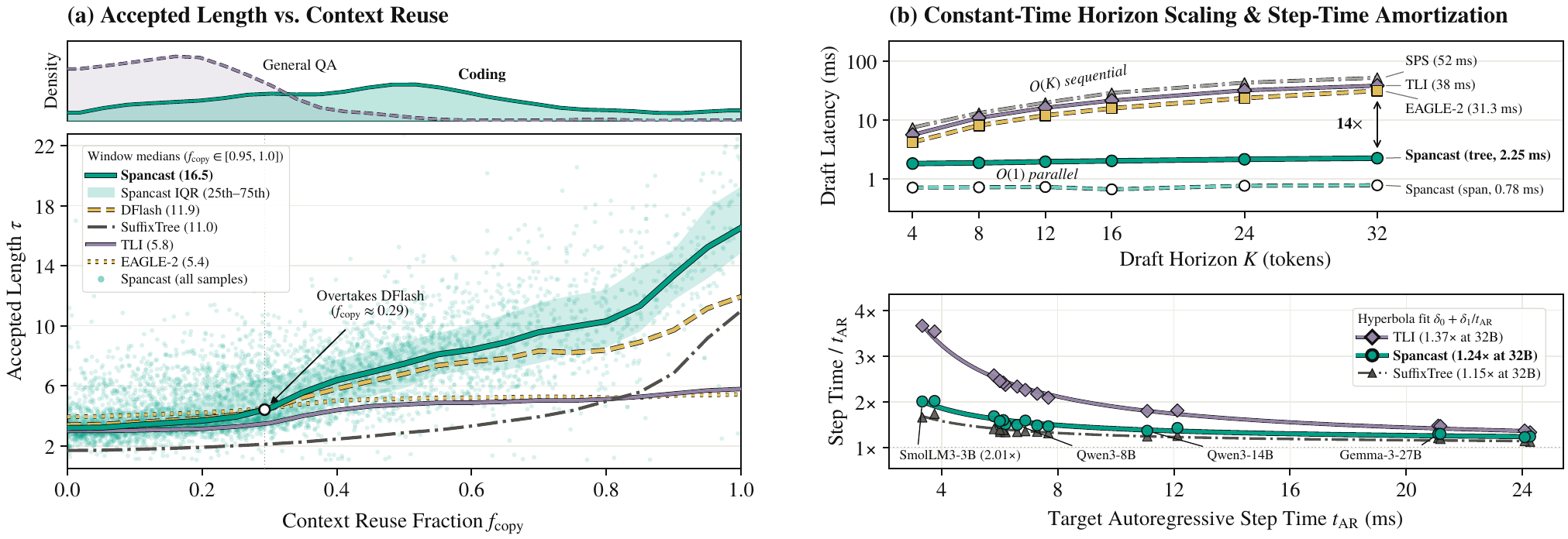}
\vspace{-6pt}
\caption{Context reuse, parallel horizon scaling, and target-scale amortization. (a) Accepted length $\tau$ versus context reuse fraction $f_{\mathrm{copy}}$ across Qwen3-8B samples alongside Coding and General QA densities (bucket averages in \cref{tab:app_context_copy_strat}). (b) Top, isolated full-step drafting latency over horizon $K$, contrasting constant-depth Spancast with linear sequential drafters. Bottom, normalized decoding step time across 17 target models from 3B to 32B parameters.}
\label{fig:system_mechanisms}
\end{figure*}

Null-Key Attention and GSC address distinct bottlenecks inside the draft backbone, as quantified in \cref{fig:arch_mechanisms} and detailed in \cref{app:null_key,app:gsc}. Without a null key, softmax normalization concentrates over 40\% of draft-decoder attention mass onto position zero during novel generation, whereas Null-Key Attention eliminates this sink almost completely. Specialized prefix copy heads drop null-key weight on repeated spans and amplify output norms to retrieve matching tokens, while GSC slows survival decay across multi-token horizons from step four onward and raises expected chain length on both copied and general spans.

Workloads separate cleanly by context reuse in \cref{fig:system_mechanisms}, with roofline profiling and optimal drafter sizing in \cref{app:latency,app:optimal_sizing}. Coding tasks cluster at high reuse while General QA sits near novel generation. Spancast matches neural baselines on novel text, overtakes target-coupled DFlash once moderate reuse appears, and approaches 16.5 median accepted tokens on edit-heavy spans. Expanding the draft horizon eightfold from 4 to 32 tokens keeps full-tree latency nearly flat near 2 ms while sequential drafters scale linearly, allowing constant drafting overhead to amortize across target scales and bringing 32B step-time ratios close to non-parametric SuffixTree.

\section{Conclusion}
\label{sec:conclusion}

Spancast introduces a native neural draft architecture for speculative decoding in agentic coding. Pairing Grouped State Channels with Null-Key Attention supports unit-norm state tracking and selective prefix copying across coding trajectories, while Masked Parallel Tree Decoding builds verification trees in constant parallel depth. Across 18 benchmarks and 17 target models in 15 families, a single plain-text drafter delivers long accepted spans, low decoding latency, and zero-shot acceleration across diverse unseen LLMs without per-target retraining.

\paragraph{Limitations.}
Prompts beyond the 2,048-token training window trigger rotary extrapolation and degrade acceptance, plain-text portability trails larger target-coupled drafters on low-reuse open QA, and our evaluation focuses on single-stream greedy decoding (batch size 1, temperature 0). Extending native parallel drafters to longer contexts, stochastic sampling~\cite{leviathan2023fast,chen2023accelerating}, batched serving~\cite{chen2024sequoia,svirschevski2024specexec}, and larger targets remains future work.

\section*{AI Use Statement}

Large language models were used to assist with literature organization, LaTeX formatting, and editing for clarity during manuscript preparation. All experimental designs, implementations, mathematical formulations, and reported results were independently verified by the authors.

\section*{Impact Statement}

This paper presents work whose goal is to advance the field of Machine Learning. There are many potential societal consequences of our work, none which we feel must be specifically highlighted here.

\bibliography{references}
\bibliographystyle{spancast_arxiv}

\newpage
\appendix
\crefalias{section}{appendix}
\crefalias{subsection}{appendix}
\onecolumn
\raggedbottom
\renewcommand{\topfraction}{0.92}
\renewcommand{\bottomfraction}{0.85}
\renewcommand{\textfraction}{0.06}
\renewcommand{\floatpagefraction}{0.78}
\setcounter{topnumber}{4}
\setcounter{bottomnumber}{3}
\setcounter{totalnumber}{5}

\let\addcontentsline\origaddcontentsline
\startcontents[appendix]
\titlecontents{lsection}[1.8em]
  {\addvspace{6pt}\bfseries}
  {\contentslabel{1.8em}}
  {}
  {\titlerule*[0.6pc]{.}\contentspage}
\titlecontents{lsubsection}[4.2em]
  {\addvspace{2pt}\normalfont}
  {\contentslabel{2.4em}}
  {}
  {\titlerule*[0.6pc]{.}\contentspage}
\printcontents[appendix]{l}{1}{\section*{Contents of the Appendix}\vspace{4pt}\hrule\vspace{8pt}\setcounter{tocdepth}{2}}
\vspace{10pt}\hrule
\clearpage

\section{Training and Inference Algorithms}
\label{app:algorithms}
\input{appendix_algorithms}

\clearpage
\section{Data Preparation Details}
\label{app:data}

\paragraph{Filtering and decontamination.}
Raw documents undergo length filtering, repetition screening, and exact 13-gram benchmark decontamination prior to tokenization, using the thresholds listed in \cref{tab:app_data_prep}. Repetition screening removes degenerate loop trajectories, and decontamination excludes overlaps with all 14 external evaluation benchmarks~\cite{cassano2024canitedit,du2024classeval,liu2023evalplus,jain2025livecodebench,cassano2023multiple,li2024infibench,shah2024stackeval,zheng2023mtbench} as well as synthetic outputs originating from evaluated target families.

\paragraph{Partitioning, packing, and in-domain test construction.}
Each cleaned source is grouped into shuffled document blocks, partitioned deterministically into training, validation, and test splits, and packed into fixed-length byte-pair encoding~\cite{sennrich2016bpe} training windows separated by document boundaries, with all split ratios and length limits collected in \cref{tab:app_data_prep}. All 18 evaluation benchmarks are formatted using each target model's native chat template with chain-of-thought reasoning disabled. For in-domain evaluation, Edits draws multi-language file-editing tasks from CommitPackFT~\cite{muennighoff2024octopack}, Synth draws synthesis tasks from OpenCoder~\cite{huang2024opencoder}, Agent draws multi-turn tool-use trajectories from SWE-smith~\cite{yang2025swesmith}, CodeAct~\cite{wang2024codeact}, and OpenCodeInterpreter~\cite{zheng2024opencodeinterpreter}, and QA draws developer and general turns from OpenCoder, UltraChat~\cite{ding2023ultrachat}, and CodeAct.

\begin{table*}[htbp]
\centering
\caption{Corpus filtering, decontamination, and splitting configuration used to prepare the Spancast training, validation, and in-domain test data.}
\label{tab:app_data_prep}
\resizebox{\textwidth}{!}{%
\begin{tabular}{ll@{\hskip 20pt}ll}
\toprule
\textbf{Preprocessing Parameter} & \textbf{Value} & \textbf{Partitioning Parameter} & \textbf{Value} \\
\midrule
Character length bounds & $64$ to $131{,}072$ & Split ratio (train / val / test) & $90\%$ / $9.9\%$ / $0.1\%$ \\
Maximum document length & $32{,}768$ tokens & Partition random seed & $42$ \\
Decontamination overlap window & $13$-gram exact match & Records per block & $200$ \\
Decontaminated external benchmarks & $14$ benchmarks & Minimum blocks per source & $20$ \\
Loop-detection window & $8$-gram & In-domain test prompt cap & $7{,}040$ tokens \\
Max repeated 8-gram fraction (code / agent) & $0.35$ / $0.55$ & Training window length & $2{,}048$ tokens \\
\bottomrule
\end{tabular}%
}
\end{table*}

\FloatBarrier
\section{Implementation and Hyperparameter Details}
\label{app:hyperparams}

All trained drafters, architectural ablations, and 100M sequence-backbone comparisons share the same one-epoch training budget and optimization schedule summarized in \cref{tab:app_hyperparams}. Training the 98.6M Spancast drafter for 72,000 steps takes 2.8 hours on four H100 GPUs (11.2 GPU-hours), and its bfloat16 weights occupy 197 MB in memory. During evaluation on targets with native 4,096-token context limits, OLMo-2-7B and Yi-1.5-9B use uniform rotary position extension to 12,288 tokens shared identically across all compared decoding methods.

\begin{table*}[htbp]
\centering
\caption{Architectural dimensions, optimization schedule, and inference hyperparameters of the Spancast drafter.}
\label{tab:app_hyperparams}
\resizebox{\textwidth}{!}{%
\begin{tabular}{ll@{\hskip 20pt}ll}
\toprule
\textbf{Architecture Parameter} & \textbf{Value} & \textbf{Training \& Inference Parameter} & \textbf{Value} \\
\midrule
Total parameters & $98.6\text{M}$ ($73.4\text{M}$ backbone, $25.2\text{M}$ tied) & Optimizer & AdamW ($\beta_1 = 0.9$, $\beta_2 = 0.95$) \\
Draft vocabulary size $|\mathcal{V}_d|$ & $32{,}768$ & Weight decay / gradient clip & $0.1$ / $1.0$ \\
Model width $d$ & $768$ & Training steps / epochs & $72{,}000$ ($1$ epoch, $2.36\text{B}$ tokens) \\
Prefix encoder layers $L_{\mathrm{pref}}$ & $6$ & Learning rate schedule & Cosine ($6 \times 10^{-4} \to 6 \times 10^{-5}$) \\
Attention heads (prefix / decoder), $d_k$ & $12$ / $16$, $d_k = 64$ & Warmup steps & $400$ \\
RoPE base frequency & $65{,}536$ & Global batch size / sequence length & $16$ / $2{,}048$ \\
Group width $d_g$ & $32$ & Prefix positions per sequence $|\mathcal{P}|$ & $64$ \\
Prefix / decoder groups $G$ & $96$ / $64$ & Loss weights $(\lambda_{\mathrm{pref}}, \lambda_{\mathrm{blk}}, \lambda_{\mathrm{path}}, \lambda_{\mathrm{branch}})$ & $(1.0, 1.0, 1.0, 1.0)$ \\
Shared decoder cells $N_{\mathrm{cells}}$ & $2$ & Branch expansion width $B$ & $16$ \\
Decoding depths $(R_0, R_{\mathrm{path}}, R_1)$ & $(4, 2, 2)$ & Verification tree budget $N_{\mathrm{tree}}$ & $127$ \\
Span horizon $K$ (train / inference) & $33$ / $32$ & Decoding temperature / batch size & $0$ (greedy) / $1$ \\
Normalization $\varepsilon$ / precision & $10^{-6}$ / bfloat16 & Random seed & $42$ \\
\bottomrule
\end{tabular}%
}
\end{table*}

\FloatBarrier
\section{Mechanistic Analysis and Architectural Evidence}
\label{app:mechanistic}

\subsection{Null-Key Attention Allocation}
\label{app:null_key}

Without a zero-value null key, standard softmax concentrates over 40\% of parallel-decoder attention onto position zero on novel tokens and collapses prefix entropy, as quantified in \cref{tab:app_null_key_probe}. Spancast eliminates this sink almost completely, holding position-zero weight below 0.001 and routing roughly three quarters of novel-token mass to the null key. Removing the sink sharpens verbatim retrieval on long copies, lifting peak per-head copy weight to roughly 0.80 well above both the no-null-key ablation and a matched Transformer. In Panel~C, dedicated copy heads such as Layer~5 Head~1 drop null-key weight on repeated spans and amplify output norms onto matching prefix positions, confirming that the query-dependent null logit $\psi_{i,h}$ in \cref{eq:null_key} keeps attention outputs quiet on novel tokens and focused during copying.

\begin{table*}[htbp]
\centering
\caption{Null-Key Attention probe on Qwen3-8B within the 2,048-token window. Panel~A groups prefix encoder tokens by predictive prefix match length $\ell_{\mathrm{match}}$, Panel~B evaluates Stage-0 decoder cross-attention across future token classes, and Panel~C lists the six prefix heads with the largest null-key drop $\Delta p_\varnothing$ between novel and long-copy tokens.}
\label{tab:app_null_key_probe}
\resizebox{\textwidth}{!}{%
\begin{tabular}{llrrrrrrr}
\toprule
\multicolumn{9}{l}{\textbf{Panel A: Prefix Encoder Attention by Predictive Prefix Match Length ($\ell_{\mathrm{match}}$)}} \\
\midrule
\textbf{Model} & \textbf{Match Length} & \textbf{Tokens} & \textbf{Mean $p_\varnothing$} & \textbf{Mean $p_{\mathrm{pos0}}$} & \textbf{Max-Head $p_{\mathrm{pos0}}$} & \textbf{First-4 Weight} & \textbf{Output $\|\mathbf{o}\|$} & \textbf{Max Copy Attn} \\
\midrule
\textbf{Spancast} & $\ell_{\mathrm{match}}{=}0$ (Novel) & 1,254,659 & 0.7366 & 0.0007 & 0.0157 & 0.0017 & 0.745 & -- \\
 & $\ell_{\mathrm{match}}{=}1$ & 359,705 & 0.6948 & 0.0007 & 0.0160 & 0.0018 & 0.868 & -- \\
 & $\ell_{\mathrm{match}}{=}2$ & 221,526 & 0.6823 & 0.0007 & 0.0168 & 0.0019 & 0.923 & 0.412 \\
 & $\ell_{\mathrm{match}}{=}3\text{--}5$ & 313,534 & 0.6880 & 0.0007 & 0.0169 & 0.0018 & 0.935 & 0.500 \\
 & $\ell_{\mathrm{match}}{\ge}6$ (Long Copy) & 661,024 & 0.6693 & 0.0007 & 0.0160 & 0.0017 & 1.064 & 0.799 \\
\midrule
w/o Null-Key & $\ell_{\mathrm{match}}{=}0$ (Novel) & 1,254,659 & 0.0000 & 0.2403 & 0.6646 & 0.2443 & 1.082 & -- \\
 & $\ell_{\mathrm{match}}{=}1$ & 359,705 & 0.0000 & 0.1996 & 0.6262 & 0.2030 & 1.180 & -- \\
 & $\ell_{\mathrm{match}}{=}2$ & 221,526 & 0.0000 & 0.1846 & 0.5935 & 0.1879 & 1.224 & 0.420 \\
 & $\ell_{\mathrm{match}}{=}3\text{--}5$ & 313,534 & 0.0000 & 0.1838 & 0.5758 & 0.1870 & 1.238 & 0.494 \\
 & $\ell_{\mathrm{match}}{\ge}6$ (Long Copy) & 661,024 & 0.0000 & 0.1594 & 0.6321 & 0.1625 & 1.391 & 0.598 \\
\midrule
Transformer & $\ell_{\mathrm{match}}{=}0$ (Novel) & 1,254,659 & 0.0000 & 0.0357 & 0.4111 & 0.0378 & 3.480 & -- \\
 & $\ell_{\mathrm{match}}{=}1$ & 359,705 & 0.0000 & 0.0224 & 0.1884 & 0.0241 & 3.602 & -- \\
 & $\ell_{\mathrm{match}}{=}2$ & 221,526 & 0.0000 & 0.0176 & 0.1260 & 0.0191 & 3.707 & 0.428 \\
 & $\ell_{\mathrm{match}}{=}3\text{--}5$ & 313,534 & 0.0000 & 0.0151 & 0.1214 & 0.0165 & 3.834 & 0.532 \\
 & $\ell_{\mathrm{match}}{\ge}6$ (Long Copy) & 661,024 & 0.0000 & 0.0141 & 0.1241 & 0.0155 & 4.182 & 0.738 \\
\midrule
\multicolumn{9}{l}{\textbf{Panel B: Decoder Stage-0 Cross-Attention Across Future Token Classes ($R_0 = 4$ Layers)}} \\
\midrule
\textbf{Model} & \textbf{Future Class} & \textbf{Positions} & \textbf{Mean $p_\varnothing$} & \textbf{Mean $p_{\mathrm{pos0}}$} & \textbf{Max-Head $p_{\mathrm{pos0}}$} & \textbf{First-4 Weight} & \textbf{Output $\|\mathbf{o}\|$} & \textbf{Prefix Entropy} \\
\midrule
\textbf{Spancast} & Novel ($\ell_{\mathrm{match}}{=}0$) & 270,964 & 0.6761 & 0.0002 & 0.0014 & 0.0009 & 1.629 & 3.886 \\
 & Short Copy ($\ell_{\mathrm{match}}{=}1\text{--}2$) & 105,272 & 0.6611 & 0.0002 & 0.0013 & 0.0007 & 1.718 & 4.005 \\
 & Span Copy ($\ell_{\mathrm{match}}{\ge}3$) & 198,132 & 0.6769 & 0.0002 & 0.0014 & 0.0006 & 1.790 & 3.887 \\
\midrule
w/o Null-Key & Novel ($\ell_{\mathrm{match}}{=}0$) & 270,964 & 0.0000 & 0.4148 & 0.8615 & 0.4180 & 2.372 & 2.912 \\
 & Short Copy ($\ell_{\mathrm{match}}{=}1\text{--}2$) & 105,272 & 0.0000 & 0.4003 & 0.8658 & 0.4028 & 2.448 & 3.026 \\
 & Span Copy ($\ell_{\mathrm{match}}{\ge}3$) & 198,132 & 0.0000 & 0.4266 & 0.8701 & 0.4289 & 2.540 & 2.774 \\
\midrule
\multicolumn{9}{l}{\textbf{Panel C: Top-6 Spancast Prefix Heads Ranked by Null-Key Drop ($p_\varnothing(\text{Novel}) - p_\varnothing(\ell_{\mathrm{match}}{\ge}6)$)}} \\
\midrule
\textbf{Layer} & \textbf{Head} & \textbf{$p_\varnothing$ (Novel)} & \textbf{$p_\varnothing$ ($\ell_{\mathrm{match}}{\ge}6$)} & \textbf{$\Delta p_\varnothing$} & \textbf{$p_{\mathrm{pos0}}$ (Novel)} & \textbf{$\|\mathbf{o}\|$ (Novel)} & \textbf{$\|\mathbf{o}\|$ ($\ell_{\mathrm{match}}{\ge}6$)} & \textbf{Copy Attn ($\ell_{\mathrm{match}}{\ge}6$)} \\
\midrule
L6 & H9 & 0.7790 & 0.2180 & +0.5610 & 0.0043 & 0.459 & 2.689 & 0.0009 \\
L5 & H1 & 0.6423 & 0.0865 & +0.5559 & 0.0002 & 1.974 & 6.544 & 0.6228 \\
L5 & H11 & 0.6003 & 0.1415 & +0.4588 & 0.0001 & 1.000 & 2.748 & 0.0815 \\
L3 & H2 & 0.7570 & 0.3729 & +0.3841 & 0.0001 & 1.082 & 3.148 & 0.2984 \\
L6 & H5 & 0.5963 & 0.3028 & +0.2936 & 0.0002 & 1.188 & 2.683 & 0.0021 \\
L6 & H3 & 0.4385 & 0.1549 & +0.2836 & 0.0001 & 2.326 & 4.074 & 0.0032 \\
\bottomrule
\end{tabular}%
}
\end{table*}

\subsection{Grouped State Channel Geometry and Horizon Survival}
\label{app:gsc}

Over continuous 4,096-token streams in \cref{tab:app_gsc_probe}, GSC maintains unit state RMS norm without drift while keeping the gated output $\mathbf{z}_t$ sparse and selective across all six layers. Learned retention gates operate on local syntactic timescales of 1 to 3.5 tokens and retain more state on repeated 3-grams than on novel tokens, complementing long-range attention. For Stage-1 prefix survival $S(k) = P(\hat{y}_{1:k} = y_{1:k})$ in Panel~B, Spancast slows decay from step four onward and widens expected chain length across both general and copy-heavy spans relative to a matched Transformer, whereas replacing GSC with SwiGLU or disabling recurrence removes most of this gain. Decoupling unit-norm state transitions in \cref{eq:carry} from unconstrained outputs in \cref{eq:chan_output} lets the boundary state preserve local context over long horizons without compressing channel selectivity.

\begin{table*}[htbp]
\centering
\caption{GSC geometry and Stage-1 horizon survival on Qwen3-8B. Panel~A reports per-layer retention gates $\boldsymbol{\alpha}_t^{(g)}$, gated output coordinate magnitudes $|z_{t,m}|$, and Cross-Group Mix (Cross-Grp) relative residual $\|\tilde{\mathbf{z}}_t - \mathbf{z}_t\| / \|\mathbf{z}_t\|$, while Panel~B compares Stage-1 prefix survival $S(k)$ and expected chain length $\mathbb{E}[L]$ across five matched ablation models. Bold marks best and underline marks second best per column in Panel~B.}
\label{tab:app_gsc_probe}
\resizebox{\textwidth}{!}{%
\begin{tabular}{lrrrrrrrrrr}
\toprule
\multicolumn{11}{l}{\textbf{Panel A: Per-Layer Retention Gate $\boldsymbol{\alpha}_t^{(g)}$, Output Selectivity $|z_{t,m}|$, and Cross-Group Mix Ratio}} \\
\midrule
\textbf{Layer} & \textbf{$\boldsymbol{\alpha}$ Min} & \textbf{$\boldsymbol{\alpha}$ Med.} & \textbf{$\boldsymbol{\alpha}$ Max} & \textbf{Half-Life (Max)} & \textbf{$\boldsymbol{\alpha}$ (Copy)} & \textbf{$\boldsymbol{\alpha}$ (Novel)} & \textbf{$|z_{t,m}|$ Med.} & \textbf{$|z_{t,m}|\,q_{0.99}/q_{0.50}$} & \textbf{$|z_{t,m}|<0.05$} & \textbf{Cross-Grp $\|\tilde{\mathbf{z}}_t{-}\mathbf{z}_t\|/\|\mathbf{z}_t\|$} \\
\midrule
L1 & 0.26 & 0.35 & 0.51 & 1.0 tok & 0.379 & 0.354 & 0.011 & 14.6$\times$ & 88.4\% & 0.149 \\
L2 & 0.28 & 0.38 & 0.82 & 3.5 tok & 0.446 & 0.403 & 0.012 & 11.1$\times$ & 90.0\% & 0.185 \\
L3 & 0.18 & 0.35 & 0.64 & 1.6 tok & 0.401 & 0.359 & 0.015 & 10.8$\times$ & 85.9\% & 0.127 \\
L4 & 0.19 & 0.31 & 0.78 & 2.8 tok & 0.391 & 0.324 & 0.018 & 10.6$\times$ & 80.8\% & 0.119 \\
L5 & 0.18 & 0.37 & 0.76 & 2.6 tok & 0.428 & 0.365 & 0.022 & 10.2$\times$ & 75.3\% & 0.086 \\
L6 & 0.11 & 0.23 & 0.69 & 1.9 tok & 0.317 & 0.247 & 0.043 & 12.4$\times$ & 54.3\% & 0.121 \\
\midrule
\multicolumn{11}{l}{\textbf{Panel B: Stage-1 Per-Offset Prefix Survival $S(k)$ and Expected Chain Length $\mathbb{E}[L]$ by Span Class}} \\
\midrule
\textbf{Model} & \textbf{$S(1)$} & \textbf{$S(4)$} & \textbf{$S(8)$} & \textbf{$S(16)$} & \textbf{$S(24)$} & \textbf{$S(32)$} & \textbf{Overall} & \textbf{Novel} & \textbf{Copy} & \textbf{Long ($\ge$1,024)} \\
\midrule
\textbf{Spancast} & \underline{0.695} & \textbf{0.387} & \textbf{0.257} & \textbf{0.179} & \textbf{0.145} & \textbf{0.113} & \textbf{8.19} & \textbf{2.61} & \textbf{15.94} & \underline{6.31} \\
w/o Cross-Group Mix & 0.691 & \underline{0.385} & \underline{0.254} & \underline{0.177} & \underline{0.143} & \underline{0.112} & \underline{8.14} & \underline{2.60} & \underline{15.85} & \textbf{6.34} \\
w/o GSC (SwiGLU) & 0.688 & 0.375 & 0.243 & 0.168 & 0.130 & 0.100 & 7.77 & 2.53 & 15.10 & 5.98 \\
w/o State Recurrence ($\boldsymbol{\alpha}{=}0$) & 0.677 & 0.370 & 0.235 & 0.168 & 0.130 & 0.103 & 7.72 & 2.42 & 15.12 & 5.96 \\
Transformer & \textbf{0.699} & 0.371 & 0.233 & 0.161 & 0.121 & 0.093 & 7.58 & 2.56 & 14.60 & 5.71 \\
\bottomrule
\end{tabular}%
}
\end{table*}

\subsection{Performance by Prefix Length and Copy Coverage}
\label{app:context_copy}

\begin{figure*}[htbp]
\centering
\includegraphics[width=\textwidth]{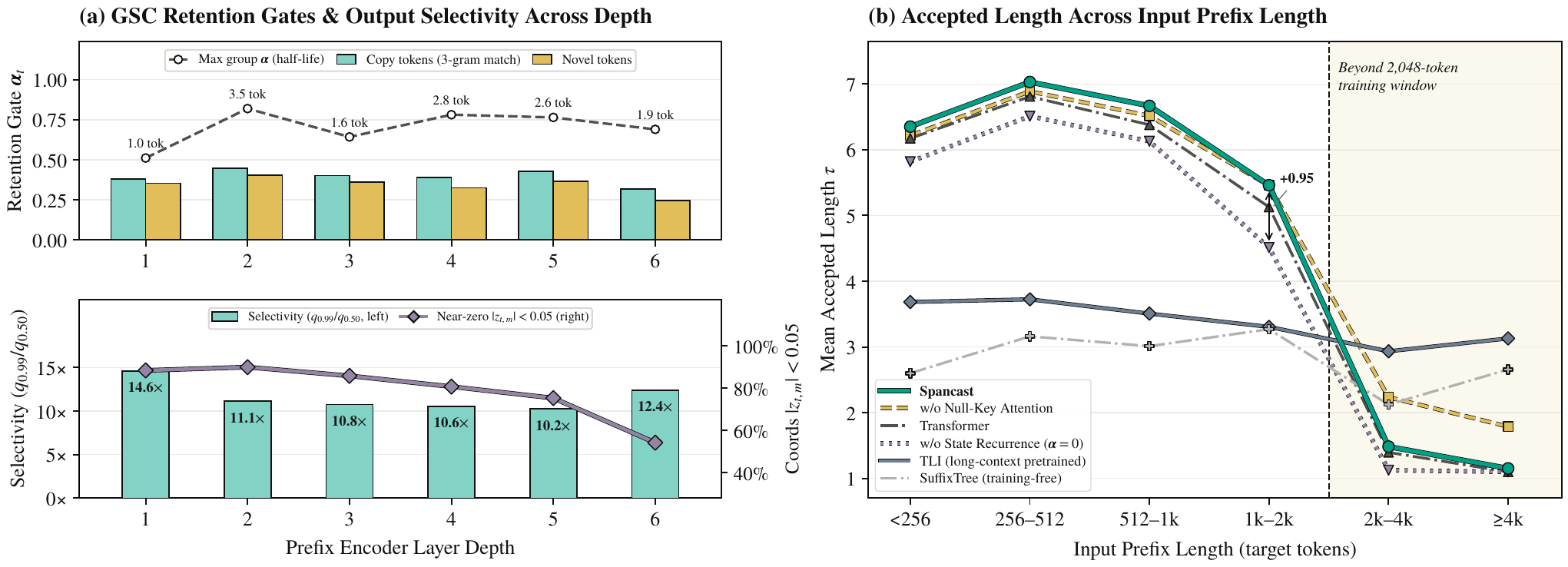}
\vspace{-6pt}
\caption{Layerwise GSC state geometry and prefix-length scaling. (a) Top, retention gate $\boldsymbol{\alpha}_t$ on copied versus novel tokens with per-layer retention half-lives. Bottom, output peak selectivity and near-zero sparsity across prefix layers. (b) Mean accepted length $\tau$ over input prefix lengths on seven representative target models, marking the 2,048-token drafter training window.}
\label{fig:app_gsc_prefix}
\end{figure*}

Inside the 2,048-token training horizon in \cref{tab:app_context_copy_strat,fig:app_gsc_prefix}, the gain of GSC over the zero-recurrence ablation grows with prefix length, reaching $+0.95$ tokens per step between 1,024 and 2,048 tokens. Beyond 2,048 tokens, all fixed-window drafters degrade under rotary position extrapolation, whereas long-context TLI and non-parametric SuffixTree remain stable. Across copy-coverage buckets in Panels~B1 and~B2, Spancast surpasses Transformer and retrieval baselines everywhere, with Null-Key Attention gains widening steadily as edit reuse increases. On Qwen3-8B, target-coupled DFlash and EAGLE-2 edge out Spancast slightly on purely novel text, whereas Spancast pulls ahead once light reuse appears and opens a wide margin on copy-rich code.

\begin{table*}[htbp]
\centering
\caption{Acceptance length $\tau$ by prefix length and prompt 3-gram copy coverage. Panels~A and~B1 pool seven representative target models from 8B to 32B parameters, while Panel~B2 compares Qwen3-8B against published baselines. Bold marks best and underline marks second best per row.}
\label{tab:app_context_copy_strat}
\resizebox{\textwidth}{!}{%
\begin{tabular}{lrccccccccc}
\toprule
\multicolumn{11}{l}{\textbf{Panel A: Acceptance Length by Prefix Length Pooled Across Seven Representative Target Models (Mean $\tau$)}} \\
\midrule
\textbf{Prefix Tokens} & \textbf{Samples} & \textbf{Spancast} & \textbf{w/o Cross-Grp} & \textbf{w/o Null-Key} & \textbf{Transformer} & \textbf{w/o GSC} & \textbf{w/o Recurrence} & \textbf{SuffixTree} & \textbf{TLI} & \textbf{$\Delta(\text{vs }\boldsymbol{\alpha}{=}0)$} \\
\midrule
$<$256 & 19,550 & \textbf{6.35} & \textbf{6.35} & \underline{6.22} & 6.17 & 6.04 & 5.82 & 2.60 & 3.68 & +0.53 \\
256--512 & 9,241 & \textbf{7.03} & \underline{7.02} & 6.89 & 6.81 & 6.71 & 6.51 & 3.16 & 3.72 & +0.52 \\
512--1,024 & 3,790 & \textbf{6.67} & \underline{6.61} & 6.51 & 6.38 & 6.33 & 6.13 & 3.01 & 3.51 & +0.54 \\
1,024--2,048 & 986 & \textbf{5.46} & \underline{5.40} & \textbf{5.46} & 5.13 & 4.45 & 4.51 & 3.27 & 3.31 & +0.95 \\
2,048--4,096 & 142 & 1.48 & 1.49 & \underline{2.24} & 1.40 & 1.15 & 1.13 & 2.12 & \textbf{2.93} & +0.36 \\
$\ge$4,096 & 94 & 1.15 & 1.16 & 1.79 & 1.10 & 1.11 & 1.10 & \underline{2.66} & \textbf{3.13} & +0.05 \\
\midrule
\multicolumn{11}{l}{\textbf{Panel B1: Prompt 3-Gram Copy Coverage Pooled Across Seven Representative Target Models (Mean $\tau$)}} \\
\midrule
\textbf{3-Gram Coverage} & \textbf{Samples} & \textbf{Spancast} & \textbf{w/o Cross-Grp} & \textbf{w/o Null-Key} & \textbf{Transformer} & \textbf{w/o GSC} & \textbf{w/o Recurrence} & \textbf{SuffixTree} & \textbf{TLI} & \textbf{$\Delta(\text{vs Null})$} \\
\midrule
0.0--0.2 (Novel) & 13,008 & \textbf{4.05} & \underline{4.03} & 3.98 & 3.98 & 3.89 & 3.75 & 1.81 & 3.02 & +0.07 \\
0.2--0.5 (Mixed) & 11,899 & \textbf{5.80} & \underline{5.79} & 5.69 & 5.61 & 5.49 & 5.28 & 2.32 & 3.72 & +0.11 \\
0.5--0.8 (Copy-Rich) & 6,503 & \textbf{9.79} & \underline{9.76} & 9.57 & 9.41 & 9.23 & 8.89 & 3.85 & 4.40 & +0.22 \\
0.8--1.0 (Edit-Heavy) & 2,393 & \underline{14.51} & \textbf{14.54} & 14.19 & 13.99 & 13.70 & 13.56 & 7.93 & 4.85 & +0.31 \\
\midrule
\multicolumn{11}{l}{\textbf{Panel B2: Qwen3-8B Prompt 3-Gram Copy Coverage Against Published Baselines (Mean $\tau$)}} \\
\midrule
\textbf{3-Gram Coverage} & \textbf{Samples} & \textbf{Spancast} & \textbf{w/o Null-Key} & \textbf{Transformer} & \textbf{DFlash} & \textbf{EAGLE-2} & \textbf{EAGLE-3} & \textbf{SPS} & \textbf{TLI} & \textbf{SuffixTree} \\
\midrule
0.0--0.2 (Novel) & 1,844 & \underline{3.90} & 3.84 & 3.81 & \textbf{4.14} & \textbf{4.14} & 2.07 & 3.49 & 3.23 & 1.86 \\
0.2--0.5 (Mixed) & 1,848 & \textbf{5.59} & \underline{5.52} & 5.49 & 5.46 & 4.69 & 2.29 & 4.09 & 3.90 & 2.32 \\
0.5--0.8 (Copy-Rich) & 892 & \textbf{8.86} & \underline{8.71} & 8.64 & 7.76 & 5.14 & 2.62 & 4.89 & 4.79 & 3.60 \\
0.8--1.0 (Edit-Heavy) & 245 & \textbf{13.24} & 12.92 & \underline{12.96} & 9.82 & 5.25 & 2.96 & 5.42 & 5.37 & 7.40 \\
\bottomrule
\end{tabular}%
}
\end{table*}

\subsection{Drafter Latency Scaling and Step-Time Amortization}
\label{app:latency}

Constant-depth drafting keeps full-tree Spancast latency nearly flat near 2 ms as the horizon expands eightfold from $K = 4$ to $K = 32$, whereas sequential drafters scale linearly and run more than an order of magnitude slower at $K = 32$ in \cref{tab:app_latency_scaling}. Under CUDA Graph execution, launch overhead drops by more than four-fifths relative to eager mode, leaving Stage-2 tree branching as the main remaining cost while wider branch budgets and longer prefixes each add under a millisecond. As target model size grows in Panel~C, target verification dominates end-to-end step time and amortizes this near-constant drafting overhead across all 17 targets in \cref{fig:system_mechanisms}.

\begin{table*}[htbp]
\centering
\caption{Drafter latency scaling, stage breakdown, and end-to-end step-time amortization. Panel~A compares full-step median latency under CUDA Graph (CG) execution over horizon $K$. Panel~B reports full-step stage latency alongside branch-width ($B$) and prefix-length ($c$) sweeps. Panel~C reports sample-pooled end-to-end decoding step time relative to Autoregressive (AR) decoding for seven representative targets from 8B to 32B.}
\label{tab:app_latency_scaling}
\resizebox{\textwidth}{!}{%
\begin{tabular}{lrrrrrr}
\toprule
\multicolumn{7}{l}{\textbf{Panel A: Full-Step Constant-Depth $O(1)$ vs.\ Autoregressive $O(K)$ Drafter Latency at $c{=}1{,}024$ (Median ms / Step)}} \\
\midrule
\textbf{Draft Horizon $K$} & \textbf{Spancast Stage-0 CG} & \textbf{Spancast $B{=}4$ CG} & \textbf{Spancast $B{=}\min(16,K)$ CG} & \textbf{EAGLE-2 (252M)} & \textbf{TLI (500M CG)} & \textbf{SPS (600M CG)} \\
\midrule
$K = 4$ & \textbf{0.715} & 1.829 & 1.827 & 4.212 & 5.613 & 7.447 \\
$K = 8$ & \textbf{0.722} & 1.851 & 1.875 & 8.089 & 10.863 & 13.213 \\
$K = 12$ & \textbf{0.731} & 1.886 & 1.962 & 11.954 & 16.123 & 19.691 \\
$K = 16$ & \textbf{0.667} & 1.914 & 2.027 & 15.814 & 21.381 & 28.791 \\
$K = 24$ & \textbf{0.767} & 1.994 & 2.156 & 23.534 & 31.890 & 43.020 \\
$K = 32$ & \textbf{0.781} & 2.038 & 2.252 & 31.266 & 38.263 & 52.050 \\
\midrule
\multicolumn{7}{l}{\textbf{Panel B: Full-Step Stage Breakdown ($K{=}32, B{=}16, c{=}1{,}024$), Branch Width Scaling ($B$), and Prefix Scaling ($c$)}} \\
\midrule
\textbf{Stage (CUDA Graph)} & \textbf{Median (ms)} & \textbf{Share} & \textbf{Branch Width (Full Step)} & \textbf{Median (ms)} & \textbf{Prefix Len (Full Step)} & \textbf{Median (ms)} \\
\midrule
Prefix Update ($\Delta c{=}6$) & 0.427 & 18.9\% & Stage-0 ($B{=}0$) & 0.785 & $c = 256$ & 2.191 \\
Stage-0 Flat Span ($R_0 = 4$) & 0.354 & 15.6\% & $B = 4$ & 2.038 & $c = 512$ & 2.195 \\
Stage-1 Causal Scoring ($R_{\mathrm{path}} = 2$) & 0.265 & 11.7\% & $B = 8$ & 2.096 & $c = 1{,}024$ & 2.250 \\
Stage-2 Tree ($B{=}16$, two-level) & 1.218 & 53.8\% & $B = 16$ & 2.253 & $c = 2{,}048$ & 2.449 \\
Full Step (Standard / CG) & 12.61 / \textbf{2.253} & 100.0\% & CG Speedup over Standard & \textbf{5.60$\times$} & $c = 4{,}096$ & 2.630 \\
\midrule
\multicolumn{7}{l}{\textbf{Panel C: End-to-End Target-Scale Step-Time Amortization (ms / Decode Step)}} \\
\midrule
\textbf{Target Model (Params)} & \textbf{AR (ms)} & \textbf{SuffixTree (ms)} & \textbf{Spancast (ms)} & \textbf{TLI (ms)} & \textbf{Spancast / AR} & \textbf{Net vs.\ SuffixTree} \\
\midrule
Qwen3-8B (8B) & 6.60 & 8.90 & 9.91 & 15.43 & 1.50$\times$ & +1.01\,ms \\
Llama-3.1-8B (8B) & 6.12 & 8.51 & 9.82 & 14.84 & 1.60$\times$ & +1.31\,ms \\
Qwen3-14B (14B) & 11.08 & 13.82 & 15.20 & 19.98 & 1.37$\times$ & +1.38\,ms \\
Gemma-3-27B (27B) & 21.10 & 25.59 & 27.52 & 31.26 & 1.30$\times$ & +1.93\,ms \\
Qwen2.5-32B (32B) & 24.26 & 27.47 & 30.25 & 32.44 & 1.25$\times$ & +2.78\,ms \\
GLM-4-32B (32B) & 24.08 & 27.62 & 29.68 & 33.17 & 1.23$\times$ & +2.06\,ms \\
Muse-Glimmer (30B) & 21.17 & 25.26 & 27.61 & 31.24 & 1.30$\times$ & +2.35\,ms \\
\bottomrule
\end{tabular}%
}
\end{table*}

\begin{figure*}[htbp]
\centering
\includegraphics[width=\textwidth]{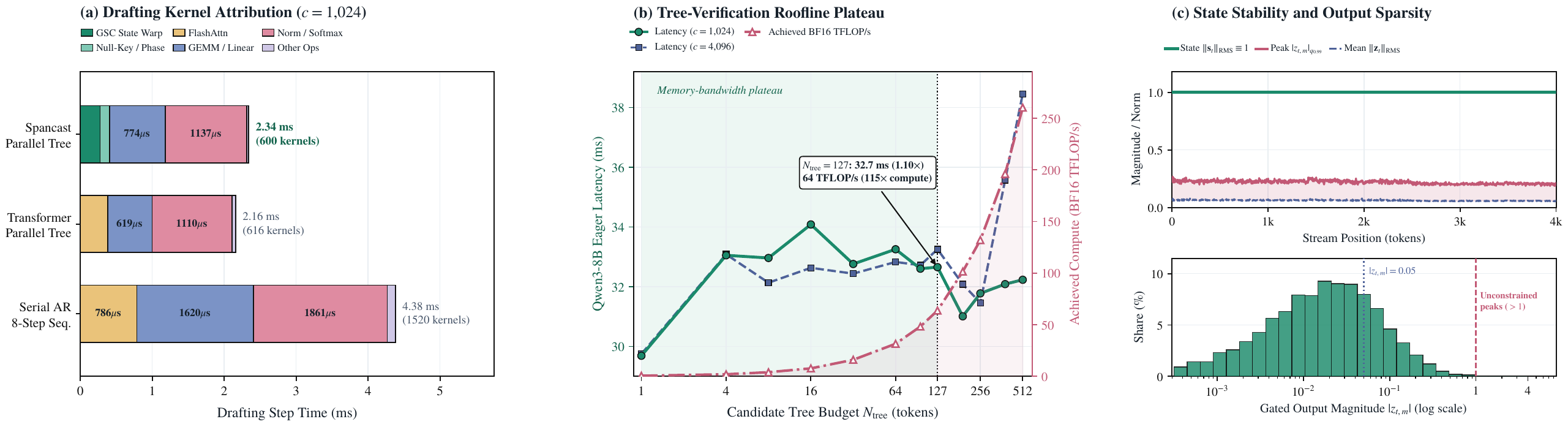}
\vspace{-6pt}
\caption{Kernel attribution, target tree-verification roofline, and recurrent state stability. (a) Drafting step breakdown by kernel family at prefix length $c = 1{,}024$. (b) Qwen3-8B eager forward latency and achieved compute across tree budgets $N_{\mathrm{tree}}$ from 1 to 512, illustrating the memory-bandwidth plateau up to 127 candidate nodes. (c) Recurrent state RMS norm and selective output peaks over a 4,096-token stream (top) alongside the log-scale distribution of output coordinate magnitudes $|z_{t,m}|$ (bottom).}
\label{fig:app_systems_roofline}
\end{figure*}

\Cref{fig:app_systems_roofline} explains why parallel-tree drafting and 127-node verification stay inexpensive. Under kernel profiling at prefix length 1,024, parallel-tree Spancast runs in 2.34 ms, matching a parameter-matched Transformer while running nearly twice as fast as an 8-step serial drafter with fewer than half as many kernel launches. On the target model, memory bandwidth dominates up to 127 candidate tokens, allowing over a hundredfold increase in compute at 1.10 times isolated forward latency. Over a 4,096-token stream, GSC holds recurrent state RMS norm at unity without drift while preserving sparse selective peaks.

\subsection{Optimal Drafter Scale for Frozen Target Models}
\label{app:optimal_sizing}

Choosing the parameter count $N_d$ of a speculative drafter for a frozen target LLM of size $N_t$ balances acceptance length $\tau(N_d)$ against drafting latency $t_{\mathrm{draft}}(N_d)$ relative to the target verification step time $t_{\mathrm{verify}}(N_t)$. Expected inter-token latency obeys
\begin{equation}
\mathrm{ITL}(N_d; N_t) = \frac{t_{\mathrm{verify}}(N_t) + t_{\mathrm{draft}}(N_d)}{\tau(N_d)}.
\label{eq:app_itl_law}
\end{equation}
Differentiating $\ln \mathrm{ITL}(N_d; N_t)$ with respect to $\ln N_d$ and setting the derivative to zero gives the exact first-order optimality condition for the latency-minimizing drafter scale $N_d^*(N_t)$,
\begin{equation}
\frac{\partial \ln \tau(N_d)}{\partial \ln N_d}
= \frac{t_{\mathrm{draft}}(N_d)}{t_{\mathrm{verify}}(N_t) + t_{\mathrm{draft}}(N_d)}
\cdot \frac{\partial \ln t_{\mathrm{draft}}(N_d)}{\partial \ln N_d}.
\label{eq:app_optimal_elasticity}
\end{equation}
In \cref{eq:app_optimal_elasticity}, the optimal drafter scale occurs where the marginal elasticity of acceptance length equals the latency share of the drafter times the latency elasticity of the drafter. As the frozen target model grows larger, $t_{\mathrm{verify}}(N_t)$ increases and lowers the drafter latency share, shifting $N_d^*(N_t)$ smoothly upward.

\begin{figure*}[htbp]
\centering
\includegraphics[width=\textwidth]{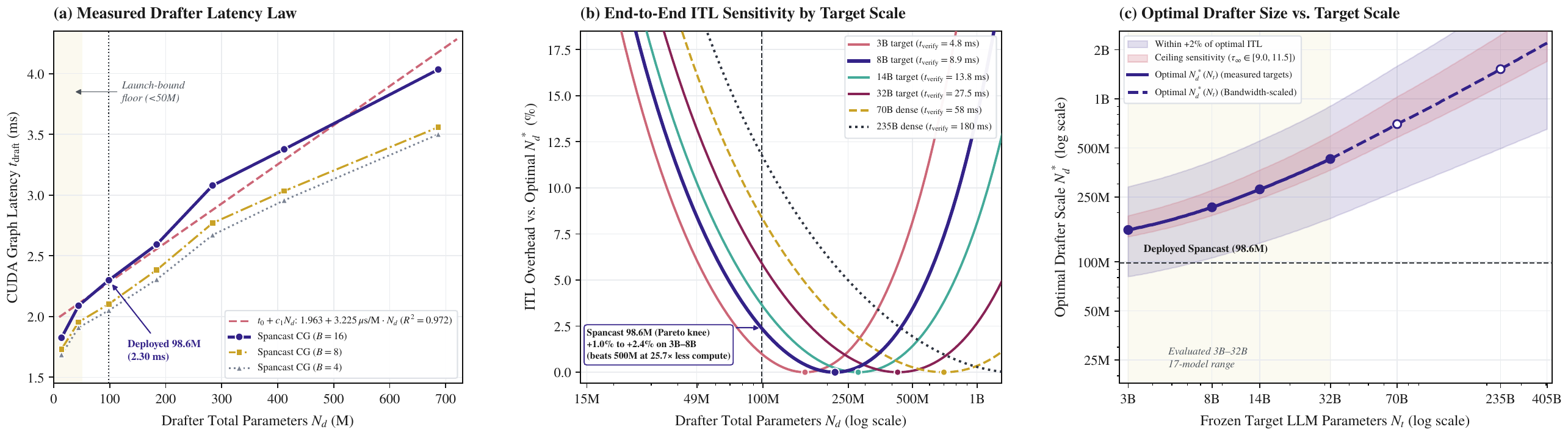}
\vspace{-6pt}
\caption{Optimal Spancast drafter scale versus frozen target size. (a) Drafting step latency across seven drafter scales and the affine fit in \cref{eq:app_latency_affine}. (b) Relative ITL overhead across target sizes from 3B to 235B parameters under compute-optimal acceptance scaling, showing that one 98.6M drafter stays near the single-stream optimum through 32B targets. (c) Continuous optimal drafter scale $N_d^*(N_t)$ up to 405B parameters with ceiling sensitivity and the $+2\%$ ITL band.}
\label{fig:app_optimal_sizing}
\end{figure*}

To ground \cref{eq:app_optimal_elasticity} empirically, drafting latency across seven Spancast scales from 14M to 687M parameters follows an affine launch-overhead plus memory-bandwidth law,
\begin{equation}
t_{\mathrm{draft}}(N_d) = t_0 + c_1 N_d, \qquad t_0 = 1.963\,\mathrm{ms}, \qquad c_1 = 3.225\,\mu\mathrm{s}/\mathrm{M}, \qquad R^2 = 0.972.
\label{eq:app_latency_affine}
\end{equation}
Shrinking the drafter below 50M parameters hits the fixed roughly 2 ms launch floor, saving negligible time while surrendering acceptance length. Across compute-optimal Spancast checkpoints from 15M to 100M parameters, acceptance length follows the saturating power law $\tau(N_d) = \tau_\infty - A_\tau N_d^{-\beta_\tau}$ fitted in \cref{tab:app_optimal_sizing}, where plain-text cross-family drafting imposes a finite agreement ceiling $\tau_\infty$ with sensitivity bounds plotted in \cref{fig:app_optimal_sizing}.

Every target scale exhibits a wide, shallow ITL basin around $N_d^*(N_t)$ in \cref{tab:app_optimal_sizing,fig:app_optimal_sizing}. One 98.6M drafter stays near the single-stream optimum across the 3B--32B evaluation range at a fraction of the training compute of larger drafters, while dedicated drafters above 500M parameters pay off primarily on dense 70B--235B targets with much heavier verification steps.

\begin{table*}[htbp]
\centering
\caption{Derived latency-optimal Spancast drafter scale $N_d^*$ versus frozen target size $N_t$, combining \cref{eq:app_latency_affine} with Chinchilla 20:1 acceptance scaling ($\beta_\tau = 0.386$, $\tau_\infty = 9.5$). The final column reports the quadratic training compute multiplier $(N_d^*/98.6)^2$ relative to the 98.6M drafter.}
\label{tab:app_optimal_sizing}
\resizebox{\textwidth}{!}{%
\begin{tabular}{llrrrrrrr}
\toprule
\textbf{Frozen Target $N_t$} & \textbf{Verification Source} & \textbf{$t_{\mathrm{verify}}$ (ms)} & \textbf{Optimal $N_d^*$} & \textbf{$+2\%$ ITL Band} & \textbf{Optimal ITL} & \textbf{98.6M Gap} & \textbf{500M Gap} & \textbf{Train FLOPs vs.\ 98.6M} \\
\midrule
3B & Measured (SmolLM3-3B) & 4.8 & 157M & 81M to 289M & 0.90\,ms & \textbf{+1.0\%} & $+8.2\%$ & $2.5\times$ \\
8B & Measured (Qwen3-8B) & 8.9 & 216M & 106M to 415M & 1.41\,ms & \textbf{+2.4\%} & $+3.5\%$ & $4.8\times$ \\
14B & Measured (Qwen3-14B) & 13.8 & 279M & 130M to 553M & 2.00\,ms & $+3.7\%$ & $+1.4\%$ & $8.0\times$ \\
32B & Measured (Qwen2.5-32B) & 27.5 & 428M & 184M to 901M & 3.62\,ms & $+5.9\%$ & $+0.1\%$ & $18.8\times$ \\
\midrule
70B & Bandwidth-scaled (70B dense) & 58.0 & 700M & 272M to 1.58B & 7.16\,ms & $+8.4\%$ & $+0.3\%$ & $50.3\times$ \\
235B & Bandwidth-scaled (235B dense) & 180.0 & 1.52B & 494M to 2.60B & 21.01\,ms & $+11.8\%$ & $+2.0\%$ & $238\times$ \\
\bottomrule
\end{tabular}%
}
\end{table*}

\subsection{Downstream Tree Decoding Across Sequence Backbones}
\label{app:arch_baselines}

Spancast ranks first on all 18 downstream tree-decoding benchmarks in \cref{tab:app_arch_baselines_test}, widening its lead over recurrent backbones on edit-heavy suites such as CanItEdit and ClassEval while preserving its margin over the matched Transformer in end-to-end decoding. Fixed-size recurrent states blur exact long-range prefix alignment across edits, while stateless Transformers lack local recurrent continuity. Combining GSC with Null-Key Attention resolves both limitations across every dataset.

\begin{table*}[htbp]
\centering
\caption{Downstream tree decoding acceptance length $\tau$ on Qwen3-8B across the six matched backbones from \cref{tab:main_arch_baselines}. Panel~A pairs validation metrics with downstream domain and end-to-end averages, and Panel~B reports per-benchmark $\tau$. Bold marks best and underline marks second best per column in Panel~A or per row in Panel~B.}
\label{tab:app_arch_baselines_test}
\resizebox{\textwidth}{!}{%
\begin{tabular}{llrrrrrrr}
\toprule
\multicolumn{9}{l}{\textbf{Panel A: Validation Metrics (\cref{tab:main_arch_baselines}) vs.\ Downstream Tree Decoding $\tau$}} \\
\midrule
\textbf{Backbone} & \textbf{Params} & \textbf{Val NLL $\downarrow$} & \textbf{Val Tree $\uparrow$} & \textbf{In-Domain (4)} & \textbf{Coding (11)} & \textbf{General QA (3)} & \textbf{18-Bench Mean $\tau$ $\uparrow$} & \textbf{End-to-End $\tau$} \\
\midrule
\textbf{Spancast} & 98.6M & 1.30 & \textbf{8.70} & \textbf{4.96} & \textbf{8.55} & \textbf{3.55} & \textbf{6.92} & 6.98 \\
Transformer & 99.8M & \underline{1.29} & 8.30 & \underline{4.86} & \underline{8.32} & \underline{3.49} & \underline{6.75} & 6.81 \\
RWKV-7 & 99.3M & \textbf{1.28} & \underline{8.56} & 4.75 & 8.18 & 3.44 & 6.63 & -- \\
Mamba-2 & 99.1M & \textbf{1.28} & 8.36 & 4.57 & 7.61 & 3.31 & 6.22 & -- \\
GLA & 98.8M & 1.36 & 7.82 & 4.46 & 7.49 & 3.25 & 6.11 & -- \\
RetNet & 99.1M & 1.40 & 7.60 & 4.29 & 7.06 & 3.13 & 5.79 & -- \\
\midrule
\multicolumn{9}{l}{\textbf{Panel B: Per-Benchmark Downstream Acceptance Length $\tau$ (Qwen3-8B)}} \\
\midrule
\textbf{Domain} & \textbf{Benchmark} & \textbf{Samples} & \textbf{Spancast} & \textbf{Transformer} & \textbf{RWKV-7} & \textbf{Mamba-2} & \textbf{GLA} & \textbf{RetNet} \\
\midrule
\multirow{4}{*}{In-Domain} & Edits & 311 & \textbf{5.91} & \underline{5.90} & 5.75 & 5.58 & 5.44 & 5.18 \\
 & Synth & 260 & \textbf{5.90} & \underline{5.65} & 5.61 & 5.31 & 5.22 & 4.99 \\
 & Agent & 85 & \textbf{4.78} & \underline{4.70} & 4.47 & 4.33 & 4.19 & 4.12 \\
 & QA & 467 & \textbf{3.25} & \underline{3.21} & 3.18 & 3.07 & 2.99 & 2.89 \\
\midrule
\multirow{11}{*}{Coding} & CanItEdit & 210 & \textbf{12.05} & \underline{11.84} & 11.21 & 10.96 & 10.37 & 9.73 \\
 & ClassEval & 100 & \textbf{8.35} & \underline{8.00} & 7.68 & 7.40 & 7.12 & 6.67 \\
 & HumanEval+ & 164 & \textbf{9.46} & \underline{9.42} & 8.78 & 8.43 & 8.38 & 7.41 \\
 & MBPP+ & 378 & \textbf{7.61} & 7.39 & \underline{7.51} & 6.89 & 6.78 & 6.35 \\
 & LiveCode & 175 & \textbf{6.46} & \underline{6.42} & 6.33 & 5.91 & 5.78 & 5.55 \\
 & MultiPL-E C++ & 161 & \textbf{7.50} & 7.00 & \underline{7.08} & 6.41 & 6.34 & 5.98 \\
 & MultiPL-E Rust & 156 & \textbf{9.64} & \underline{9.37} & 9.15 & 8.43 & 8.52 & 8.28 \\
 & MultiPL-E Java & 158 & \textbf{9.25} & \underline{8.82} & 8.75 & 7.99 & 7.86 & 7.55 \\
 & MultiPL-E Go & 154 & \textbf{7.71} & 7.56 & \underline{7.65} & 6.96 & 6.91 & 6.55 \\
 & MultiPL-E TS & 159 & \textbf{9.14} & 8.99 & \underline{9.01} & 8.22 & 8.10 & 7.76 \\
 & MultiPL-E Bash & 158 & \textbf{6.90} & 6.70 & \underline{6.86} & 6.14 & 6.20 & 5.87 \\
\midrule
\multirow{3}{*}{General QA} & InfiBench & 234 & \textbf{4.16} & \underline{4.05} & 3.97 & 3.81 & 3.73 & 3.61 \\
 & StackEval & 1,419 & \textbf{3.55} & \underline{3.50} & 3.45 & 3.34 & 3.29 & 3.17 \\
 & MT-Bench & 80 & \textbf{2.94} & \underline{2.91} & \underline{2.91} & 2.78 & 2.73 & 2.63 \\
\bottomrule
\end{tabular}%
}
\end{table*}

\begin{figure*}[htbp]
\centering
\includegraphics[width=\textwidth]{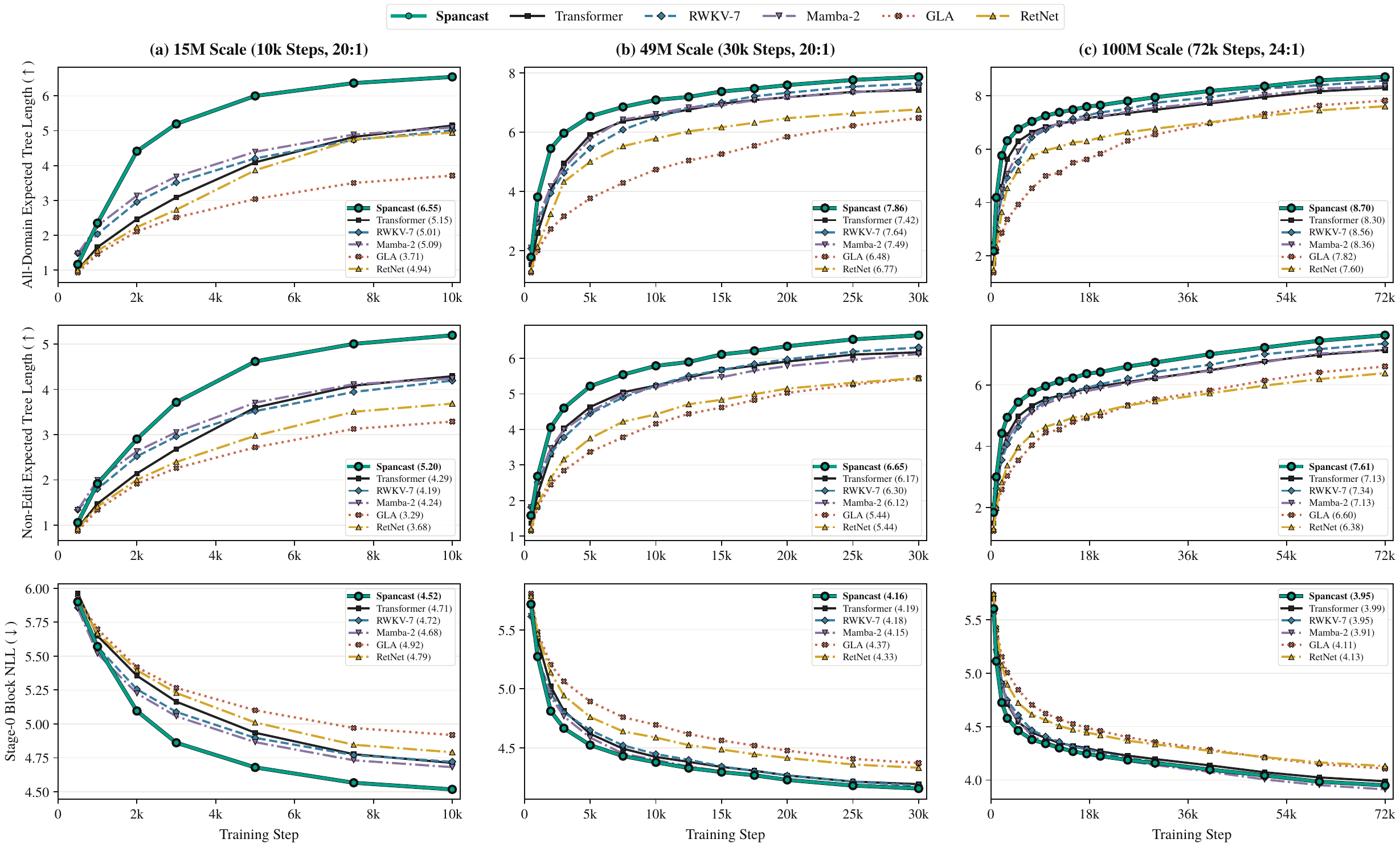}
\vspace{-6pt}
\caption{Controlled multi-scale architecture scaling across 15M, 49M, and 100M parameter budgets trained for 10k, 30k, and 72k steps under identical data, single-cosine schedules, and shared parallel decoding heads. Rows compare all-domain expected accepted tree length, non-edit expected accepted tree length, and Stage-0 parallel block NLL across Spancast, Transformer, RWKV-7, Mamba-2, GLA, and RetNet.}
\label{fig:app_arch_scaling}
\end{figure*}

Spancast leads every competing backbone on both all-domain and non-edit accepted tree length across all three parameter tiers in \cref{fig:app_arch_scaling}. The architectural advantage is especially pronounced in the compact regime, where 15M Spancast opens a 1.40-token lead over every matched baseline and surpasses 49M GLA at under a third of the parameters, while 49M Spancast surpasses both 100M GLA and 100M RetNet at half the scale. Scaling to 100M preserves a consistent margin across every validation curve.

\FloatBarrier
\section{Per-Benchmark Evaluation Results}
\label{app:benchmarks}

\begin{figure*}[htbp]
\centering
\includegraphics[width=\textwidth]{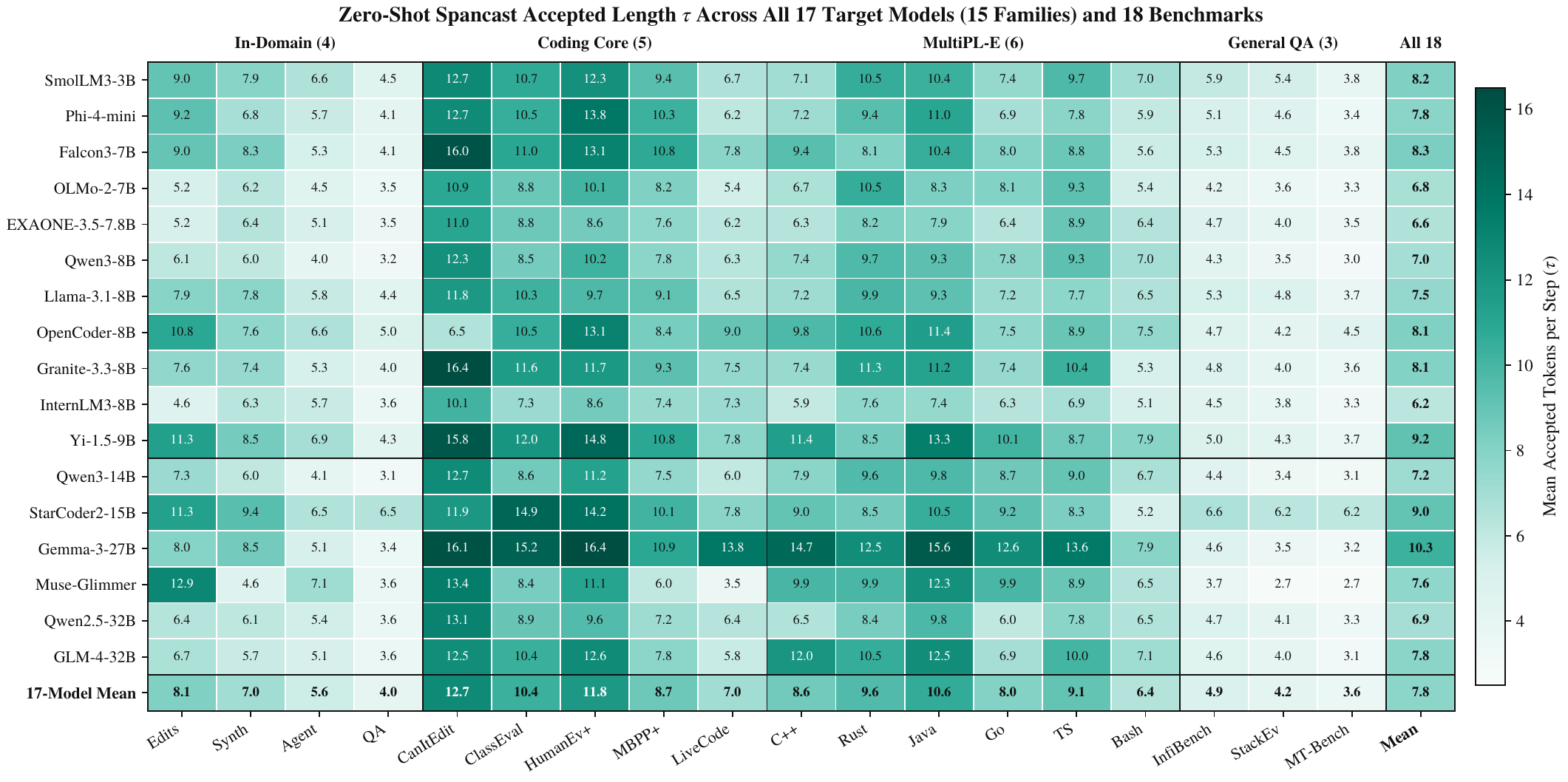}
\vspace{-6pt}
\caption{Zero-shot acceptance length $\tau$ of Spancast across all 17 target models and 18 benchmarks. Horizontal rules separate 3B to 9B targets, 14B to 32B targets, and the 17-model mean, while vertical rules group In-Domain, Coding, MultiPL-E, General QA, and the benchmark mean.}
\label{fig:app_17x18_heatmap}
\end{figure*}

\Cref{fig:app_17x18_heatmap} summarizes zero-shot Spancast acceptance lengths across all 17 target models and 18 benchmarks, followed by per-model baseline comparisons in \crefrange{tab:app_qwen3_8b}{tab:app_exaone3_5_8b} and ablation matrices in \crefrange{tab:app_ablation_17models}{tab:app_domain_ablation_qa}. Throughout \crefrange{tab:app_qwen3_8b}{tab:app_domain_ablation_qa}, every cell reports mean accepted tokens per step $\tau$ with ITL in ms/tok in parentheses, bold marks the best $\tau$ per row, and underline marks second best where shown.

\begin{figure*}[htbp]
\centering
\includegraphics[width=\textwidth]{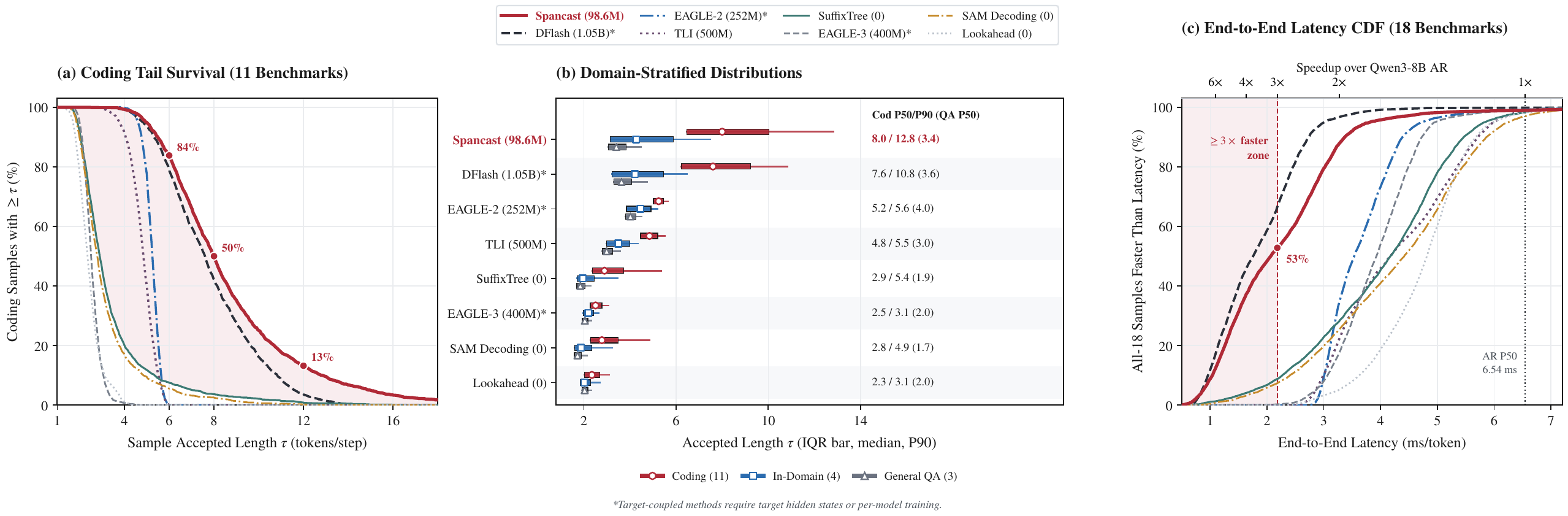}
\vspace{-6pt}
\caption{Sample-level acceptance and latency distributions across eight speculative decoders on Qwen3-8B. (a) Coding tail survival complementary cumulative distribution function (CCDF) showing the fraction of samples exceeding acceptance length $\tau$. (b) Domain-stratified interquartile bars, medians, and 90th percentiles across Coding, In-Domain, and General QA suites. (c) End-to-end decoding latency cumulative distribution function (CDF) and speedup relative to median autoregressive latency.}
\label{fig:app_distributions}
\end{figure*}

Spancast sustains a heavy upper acceptance tail on the 11 coding benchmarks in \cref{fig:app_distributions}, reaching a median of 8.0 and a 90th percentile of 12.8 while accelerating over half of all samples by at least threefold over autoregressive decoding.

\begin{table*}[htbp]
\centering
\caption{Per-benchmark results on Qwen3-8B.}
\label{tab:app_qwen3_8b}
\resizebox{\textwidth}{!}{%
\begin{tabular}{llrrrrrrrrrrrrr}
\toprule
\textbf{Category} & \textbf{Benchmark} & \textbf{Autoregressive} & \textbf{SPS} & \textbf{TLI} & \textbf{DFlash} & \textbf{EAGLE-3} & \textbf{SuffixTree} & \textbf{SAM} & \textbf{Lookup} & \textbf{Lookahead} & \textbf{REST} & \textbf{Medusa} & \textbf{EAGLE-2} & \textbf{Spancast} \\
\midrule
\multirow{4}{*}{In-Domain} & Edits & 1.00 (6.56) & 3.98 (4.37) & 3.80 (4.07) & 4.94 (1.79) & 2.30 (3.83) & 3.17 (3.28) & 2.92 (3.49) & 2.26 (3.94) & 2.45 (4.10) & 1.46 (6.46) & 2.35 (5.33) & 4.57 (3.51) & \textbf{6.06} (1.85) \\
 & Synth & 1.00 (6.65) & 4.19 (4.17) & 3.92 (4.03) & 5.27 (1.66) & 2.34 (3.73) & 2.18 (4.35) & 2.12 (4.38) & 1.43 (5.51) & 2.10 (4.74) & 1.78 (5.55) & 3.01 (4.34) & 5.01 (3.31) & \textbf{6.02} (1.93) \\
 & Agent & 1.00 (7.13) & 3.91 (4.79) & 3.56 (4.36) & \textbf{4.77} (1.94) & 2.34 (4.05) & 2.32 (4.48) & 2.21 (4.77) & 1.59 (5.74) & 2.19 (4.99) & 1.75 (6.15) & 2.74 (4.96) & 4.43 (3.94) & 4.04 (3.65) \\
 & QA & 1.00 (6.66) & 3.34 (5.45) & 3.07 (5.00) & 3.58 (2.60) & 2.01 (4.68) & 1.77 (5.22) & 1.67 (5.55) & 1.31 (6.19) & 1.92 (5.25) & 1.36 (7.02) & 2.12 (6.09) & \textbf{3.77} (4.34) & 3.23 (3.58) \\
\midrule
\multirow{11}{*}{Coding} & CanItEdit & 1.00 (6.83) & 5.40 (3.04) & 5.41 (2.75) & 9.72 (0.83) & 2.89 (3.09) & 6.93 (1.34) & 5.84 (1.55) & 4.36 (1.84) & 3.32 (2.99) & 1.64 (6.10) & 2.95 (4.44) & 5.29 (3.13) & \textbf{12.31} (1.01) \\
 & ClassEval & 1.00 (6.86) & 4.84 (3.47) & 4.66 (3.29) & 7.67 (1.14) & 2.73 (3.25) & 3.43 (2.76) & 3.19 (2.91) & 2.34 (3.52) & 2.72 (3.79) & 1.55 (6.19) & 2.89 (4.35) & 5.26 (3.10) & \textbf{8.46} (1.20) \\
 & HumanEval+ & 1.00 (6.51) & 4.90 (3.62) & 4.79 (3.29) & 9.12 (1.00) & 2.74 (3.07) & 3.80 (2.72) & 3.56 (2.76) & 2.03 (4.07) & 2.38 (4.17) & 2.00 (4.78) & 3.33 (3.78) & 5.40 (3.01) & \textbf{10.17} (1.13) \\
\bottomrule
\end{tabular}%
}
\end{table*}

\begin{table*}[htbp]
\centering
\caption{Per-benchmark results on Llama-3.1-8B.}
\label{tab:app_llama3_8b}
\resizebox{\textwidth}{!}{%
\begin{tabular}{llrrrrrrrr}
\toprule
\textbf{Category} & \textbf{Benchmark} & \textbf{Autoregressive} & \textbf{TLI} & \textbf{SuffixTree} & \textbf{SAM Decoding} & \textbf{Prompt Lookup} & \textbf{Lookahead} & \textbf{REST} & \textbf{Spancast} \\
\midrule
\multirow{4}{*}{In-Domain} & Edits & 1.00 (6.19) & 4.18 (3.52) & 3.97 (2.47) & 3.54 (2.69) & 2.69 (3.13) & 2.65 (3.82) & 1.51 (5.96) & \textbf{7.87} (1.38) \\
 & Synth & 1.00 (6.20) & 4.25 (3.50) & 2.48 (3.52) & 2.35 (3.67) & 1.55 (4.80) & 2.16 (4.63) & 1.82 (5.11) & \textbf{7.75} (1.37) \\
 & Agent & 1.00 (6.26) & 4.13 (3.46) & 3.14 (2.93) & 2.85 (3.16) & 2.05 (3.93) & 2.40 (4.24) & 1.80 (5.14) & \textbf{5.81} (3.06) \\
 & QA & 1.00 (6.08) & 3.33 (4.53) & 2.14 (4.60) & 2.00 (4.26) & 1.48 (5.14) & 2.01 (4.84) & 1.47 (5.94) & \textbf{4.37} (2.57) \\
\midrule
\multirow{11}{*}{Coding} & CanItEdit & 1.00 (6.11) & 5.16 (2.86) & 6.19 (1.46) & 5.16 (1.72) & 3.89 (2.00) & 3.23 (3.11) & 1.66 (5.70) & \textbf{11.82} (1.07) \\
 & ClassEval & 1.00 (6.15) & 4.93 (3.09) & 4.08 (2.15) & 3.70 (2.34) & 2.66 (2.79) & 2.90 (3.50) & 1.55 (5.81) & \textbf{10.26} (1.14) \\
 & HumanEval+ & 1.00 (6.09) & 4.66 (3.28) & 3.16 (3.01) & 2.92 (3.08) & 1.73 (4.75) & 2.19 (4.62) & 2.08 (4.46) & \textbf{9.72} (1.20) \\
\bottomrule
\end{tabular}%
}
\end{table*}

\begin{table*}[htbp]
\centering
\caption{Per-benchmark results on Qwen3-14B.}
\label{tab:app_qwen3_14b}
\resizebox{\textwidth}{!}{%
\begin{tabular}{llrrrrrrrr}
\toprule
\textbf{Category} & \textbf{Benchmark} & \textbf{Autoregressive} & \textbf{TLI} & \textbf{SuffixTree} & \textbf{SAM Decoding} & \textbf{Prompt Lookup} & \textbf{Lookahead} & \textbf{REST} & \textbf{Spancast} \\
\midrule
\multirow{4}{*}{In-Domain} & Edits & 1.00 (10.93) & 4.05 (4.96) & 3.94 (4.84) & 3.49 (5.07) & 2.70 (5.80) & 2.60 (6.23) & 1.50 (9.92) & \textbf{7.28} (2.58) \\
 & Synth & 1.00 (11.05) & 3.97 (5.16) & 2.17 (6.60) & 2.10 (7.21) & 1.42 (8.94) & 2.09 (7.62) & 1.79 (8.61) & \textbf{6.02} (2.81) \\
 & Agent & 1.00 (11.60) & 3.53 (5.81) & 2.24 (7.58) & 2.13 (7.56) & 1.55 (9.34) & 2.11 (7.85) & 1.74 (9.44) & \textbf{4.07} (4.95) \\
 & QA & 1.00 (11.17) & 3.02 (6.65) & 1.71 (8.37) & 1.62 (9.08) & 1.26 (10.90) & 1.85 (8.70) & 1.36 (11.21) & \textbf{3.14} (5.55) \\
\midrule
\multirow{11}{*}{Coding} & CanItEdit & 1.00 (11.35) & 5.48 (3.72) & 7.28 (2.05) & 6.08 (2.38) & 4.53 (2.91) & 3.37 (4.52) & 1.66 (9.22) & \textbf{12.65} (1.54) \\
 & ClassEval & 1.00 (11.34) & 4.71 (4.32) & 3.36 (4.24) & 3.09 (4.70) & 2.31 (5.59) & 2.69 (5.79) & 1.57 (9.16) & \textbf{8.62} (1.95) \\
 & HumanEval+ & 1.00 (10.95) & 5.01 (4.20) & 4.30 (3.69) & 4.01 (3.80) & 2.39 (5.63) & 2.54 (6.03) & 1.97 (7.79) & \textbf{11.24} (1.63) \\
\bottomrule
\end{tabular}%
}
\end{table*}

\begin{table*}[htbp]
\centering
\caption{Per-benchmark results on Qwen2.5-32B.}
\label{tab:app_qwen25_32b}
\resizebox{\textwidth}{!}{%
\begin{tabular}{llrrrrrrrr}
\toprule
\textbf{Category} & \textbf{Benchmark} & \textbf{Autoregressive} & \textbf{TLI} & \textbf{SuffixTree} & \textbf{SAM Decoding} & \textbf{Prompt Lookup} & \textbf{Lookahead} & \textbf{REST} & \textbf{Spancast} \\
\midrule
\multirow{4}{*}{In-Domain} & Edits & 1.00 (24.01) & 3.97 (8.49) & 3.11 (10.18) & 2.85 (10.87) & 2.16 (13.47) & 2.44 (12.55) & 1.48 (19.21) & \textbf{6.42} (5.47) \\
 & Synth & 1.00 (24.08) & 4.05 (8.07) & 2.17 (13.00) & 2.10 (13.63) & 1.39 (18.58) & 2.01 (14.85) & 1.81 (16.06) & \textbf{6.11} (5.37) \\
 & Agent & 1.00 (25.66) & 4.21 (8.06) & 2.76 (11.70) & 2.55 (12.20) & 1.88 (15.25) & 2.32 (13.59) & 1.78 (17.59) & \textbf{5.41} (10.46) \\
 & QA & 1.00 (24.26) & 3.38 (9.76) & 1.81 (15.78) & 1.72 (16.57) & 1.29 (20.36) & 1.83 (16.36) & 1.45 (19.69) & \textbf{3.64} (9.54) \\
\midrule
\multirow{11}{*}{Coding} & CanItEdit & 1.00 (26.38) & 5.49 (5.91) & 7.28 (4.01) & 5.87 (4.81) & 4.62 (5.69) & 3.39 (8.74) & 1.65 (18.29) & \textbf{13.06} (2.70) \\
 & ClassEval & 1.00 (24.51) & 4.88 (7.01) & 3.30 (8.90) & 3.07 (9.50) & 2.23 (12.14) & 2.64 (11.44) & 1.59 (17.99) & \textbf{8.92} (3.59) \\
 & HumanEval+ & 1.00 (23.53) & 4.90 (6.89) & 3.57 (9.13) & 3.34 (9.60) & 1.85 (14.78) & 2.23 (13.49) & 2.05 (16.79) & \textbf{9.60} (3.68) \\
\bottomrule
\end{tabular}%
}
\end{table*}

\begin{table*}[htbp]
\centering
\caption{Per-benchmark results on GLM-4-32B.}
\label{tab:app_glm4_32b}
\resizebox{\textwidth}{!}{%
\begin{tabular}{llrrrrrrrr}
\toprule
\textbf{Category} & \textbf{Benchmark} & \textbf{Autoregressive} & \textbf{TLI} & \textbf{SuffixTree} & \textbf{SAM Decoding} & \textbf{Prompt Lookup} & \textbf{Lookahead} & \textbf{REST} & \textbf{Spancast} \\
\midrule
\multirow{4}{*}{In-Domain} & Edits & 1.00 (24.20) & 3.83 (8.85) & 3.47 (9.12) & 3.19 (9.93) & 2.41 (12.22) & 2.50 (12.86) & 1.48 (20.70) & \textbf{6.71} (5.09) \\
 & Synth & 1.00 (24.06) & 3.69 (9.32) & 2.08 (14.49) & 2.02 (14.32) & 1.35 (19.19) & 2.06 (14.41) & 1.79 (16.51) & \textbf{5.72} (5.59) \\
 & Agent & 1.00 (24.00) & 3.69 (9.01) & 2.74 (11.71) & 2.53 (12.45) & 1.81 (16.42) & 2.23 (13.81) & 1.79 (16.70) & \textbf{5.13} (8.18) \\
 & QA & 1.00 (24.04) & 2.94 (12.24) & 1.79 (16.33) & 1.70 (17.18) & 1.29 (20.28) & 1.82 (16.50) & 1.42 (20.45) & \textbf{3.57} (10.30) \\
\midrule
\multirow{11}{*}{Coding} & CanItEdit & 1.00 (24.06) & 5.38 (6.20) & 7.12 (4.12) & 5.77 (4.87) & 4.51 (5.91) & 3.38 (8.65) & 1.67 (18.28) & \textbf{12.51} (2.81) \\
 & ClassEval & 1.00 (24.23) & 4.95 (6.76) & 4.11 (6.95) & 3.83 (7.56) & 2.75 (9.70) & 2.90 (10.32) & 1.54 (18.14) & \textbf{10.40} (3.13) \\
 & HumanEval+ & 1.00 (24.18) & 5.07 (6.71) & 4.49 (6.94) & 4.22 (7.23) & 2.43 (11.24) & 2.58 (11.46) & 1.94 (15.69) & \textbf{12.65} (2.65) \\
\bottomrule
\end{tabular}%
}
\end{table*}

\begin{table*}[htbp]
\centering
\caption{Per-benchmark results on Gemma-3-27B.}
\label{tab:app_gemma3_27b}
\resizebox{\textwidth}{!}{%
\begin{tabular}{llrrrrrrrr}
\toprule
\textbf{Category} & \textbf{Benchmark} & \textbf{Autoregressive} & \textbf{TLI} & \textbf{SuffixTree} & \textbf{SAM Decoding} & \textbf{Prompt Lookup} & \textbf{Lookahead} & \textbf{REST} & \textbf{Spancast} \\
\midrule
\multirow{4}{*}{In-Domain} & Edits & 1.00 (21.08) & 2.58 (12.86) & 4.25 (9.92) & 3.75 (9.78) & 2.91 (11.42) & 2.59 (11.88) & 1.57 (16.77) & \textbf{7.96} (5.32) \\
 & Synth & 1.00 (20.98) & 2.38 (13.26) & 2.75 (10.45) & 2.63 (10.93) & 1.61 (15.46) & 2.25 (12.85) & 2.08 (13.50) & \textbf{8.52} (4.40) \\
 & Agent & 1.00 (21.62) & 2.47 (14.33) & 2.60 (11.51) & 2.49 (11.88) & 1.75 (14.71) & 2.17 (13.60) & 1.90 (15.01) & \textbf{5.13} (7.52) \\
 & QA & 1.00 (20.64) & 1.88 (17.51) & 1.77 (14.85) & 1.68 (15.63) & 1.30 (17.87) & 1.87 (14.88) & 1.40 (18.61) & \textbf{3.44} (9.15) \\
\midrule
\multirow{11}{*}{Coding} & CanItEdit & 1.00 (21.46) & 2.98 (10.26) & 8.53 (3.23) & 6.96 (3.82) & 4.97 (4.83) & 3.53 (7.99) & 2.00 (14.65) & \textbf{16.15} (2.09) \\
 & ClassEval & 1.00 (21.66) & 2.91 (11.37) & 6.16 (4.46) & 5.57 (4.96) & 3.72 (6.53) & 3.42 (8.49) & 1.76 (15.53) & \textbf{15.17} (2.17) \\
 & HumanEval+ & 1.00 (21.19) & 2.81 (10.68) & 5.84 (4.67) & 5.40 (4.97) & 2.98 (8.17) & 3.02 (9.22) & 2.08 (12.95) & \textbf{16.37} (1.87) \\
\bottomrule
\end{tabular}%
}
\end{table*}

\begin{table*}[htbp]
\centering
\caption{Per-benchmark results on Muse-Glimmer.}
\label{tab:app_muse_glimmer}
\resizebox{\textwidth}{!}{%
\begin{tabular}{llrrrrrrrr}
\toprule
\textbf{Category} & \textbf{Benchmark} & \textbf{Autoregressive} & \textbf{TLI} & \textbf{SuffixTree} & \textbf{SAM Decoding} & \textbf{Prompt Lookup} & \textbf{Lookahead} & \textbf{REST} & \textbf{Spancast} \\
\midrule
\multirow{4}{*}{In-Domain} & Edits & 1.00 (21.22) & 4.35 (7.09) & 8.11 (4.15) & 6.56 (4.84) & 5.18 (5.50) & 3.40 (8.12) & 1.53 (19.02) & \textbf{12.87} (2.63) \\
 & Synth & 1.00 (21.18) & 3.01 (10.35) & 1.93 (13.72) & 1.85 (14.31) & 1.33 (17.55) & 1.92 (14.54) & 1.59 (16.90) & \textbf{4.58} (6.64) \\
 & Agent & 1.00 (21.91) & 3.77 (8.70) & 4.21 (9.18) & 3.76 (9.86) & 2.66 (11.80) & 2.49 (12.26) & 1.79 (16.63) & \textbf{7.14} (7.48) \\
 & QA & 1.00 (21.30) & 2.67 (14.13) & 2.05 (14.72) & 1.87 (15.42) & 1.51 (17.29) & 1.82 (15.46) & 1.35 (19.19) & \textbf{3.60} (9.43) \\
\midrule
\multirow{11}{*}{Coding} & CanItEdit & 1.00 (21.07) & 5.23 (6.21) & 7.81 (3.84) & 6.43 (4.46) & 4.89 (5.19) & 3.45 (8.30) & 1.64 (17.38) & \textbf{13.39} (2.66) \\
 & ClassEval & 1.00 (21.14) & 4.27 (7.76) & 3.62 (7.56) & 3.36 (8.21) & 2.51 (9.39) & 2.73 (10.64) & 1.51 (17.88) & \textbf{8.37} (3.59) \\
 & HumanEval+ & 1.00 (20.66) & 4.57 (7.10) & 4.39 (7.26) & 4.09 (8.16) & 2.45 (10.61) & 2.49 (11.24) & 1.90 (14.54) & \textbf{11.13} (3.21) \\
\bottomrule
\end{tabular}%
}
\end{table*}

\begin{table*}[htbp]
\centering
\caption{Per-benchmark results on Phi-4-mini.}
\label{tab:app_phi4_mini}
\resizebox{\textwidth}{!}{%
\begin{tabular}{llrrrrrrrr}
\toprule
\textbf{Category} & \textbf{Benchmark} & \textbf{Autoregressive} & \textbf{TLI} & \textbf{SuffixTree} & \textbf{SAM Decoding} & \textbf{Prompt Lookup} & \textbf{Lookahead} & \textbf{REST} & \textbf{Spancast} \\
\midrule
\multirow{4}{*}{In-Domain} & Edits & 1.00 (3.77) & 3.96 (3.63) & 5.08 (2.02) & 4.17 (2.21) & 3.33 (2.46) & 2.79 (3.02) & 1.52 (4.43) & \textbf{9.24} (1.17) \\
 & Synth & 1.00 (3.74) & 3.89 (3.53) & 2.32 (2.94) & 2.23 (3.16) & 1.47 (3.50) & 2.12 (3.71) & 1.84 (3.99) & \textbf{6.84} (1.20) \\
 & Agent & 1.00 (3.76) & 3.84 (4.09) & 3.28 (3.22) & 3.01 (3.28) & 2.12 (2.92) & 2.39 (4.18) & 1.79 (5.38) & \textbf{5.72} (2.96) \\
 & QA & 1.00 (3.70) & 3.11 (4.27) & 2.11 (3.30) & 1.97 (3.49) & 1.50 (3.60) & 2.01 (3.89) & 1.46 (4.90) & \textbf{4.13} (2.09) \\
\midrule
\multirow{11}{*}{Coding} & CanItEdit & 1.00 (3.85) & 5.20 (2.81) & 6.61 (1.06) & 5.50 (1.25) & 4.17 (1.23) & 3.24 (2.51) & 1.65 (4.87) & \textbf{12.65} (0.79) \\
 & ClassEval & 1.00 (3.85) & 4.87 (3.05) & 4.38 (1.79) & 3.97 (1.95) & 2.78 (1.88) & 2.92 (3.04) & 1.56 (5.14) & \textbf{10.46} (0.92) \\
 & HumanEval+ & 1.00 (3.82) & 5.10 (2.69) & 5.01 (1.41) & 4.53 (1.47) & 2.60 (2.06) & 2.64 (2.74) & 1.97 (3.62) & \textbf{13.82} (0.58) \\
\bottomrule
\end{tabular}%
}
\end{table*}

\begin{table*}[htbp]
\centering
\caption{Per-benchmark results on Falcon3-7B.}
\label{tab:app_falcon3_7b}
\resizebox{\textwidth}{!}{%
\begin{tabular}{llrrrrrrrr}
\toprule
\textbf{Category} & \textbf{Benchmark} & \textbf{Autoregressive} & \textbf{TLI} & \textbf{SuffixTree} & \textbf{SAM Decoding} & \textbf{Prompt Lookup} & \textbf{Lookahead} & \textbf{REST} & \textbf{Spancast} \\
\midrule
\multirow{4}{*}{In-Domain} & Edits & 1.00 (5.83) & 3.23 (4.83) & 4.62 (2.53) & 3.98 (2.61) & 2.99 (3.22) & 2.65 (3.82) & 1.73 (5.11) & \textbf{8.99} (1.32) \\
 & Synth & 1.00 (5.72) & 2.83 (4.95) & 2.62 (3.18) & 2.57 (3.25) & 1.57 (4.54) & 2.22 (4.33) & 2.22 (4.21) & \textbf{8.31} (1.21) \\
 & Agent & 1.00 (5.80) & 2.95 (5.38) & 3.05 (3.14) & 2.94 (3.16) & 2.01 (4.11) & 2.37 (4.29) & 2.01 (4.53) & \textbf{5.30} (2.71) \\
 & QA & 1.00 (5.71) & 2.39 (6.40) & 2.08 (3.93) & 2.00 (4.04) & 1.35 (5.27) & 1.95 (4.82) & 1.74 (5.02) & \textbf{4.08} (2.59) \\
\midrule
\multirow{11}{*}{Coding} & CanItEdit & 1.00 (5.82) & 3.82 (3.77) & 7.45 (1.18) & 6.15 (1.37) & 4.41 (1.70) & 3.29 (2.98) & 2.11 (4.52) & \textbf{16.01} (0.67) \\
 & ClassEval & 1.00 (5.86) & 3.47 (4.10) & 3.83 (2.24) & 3.71 (2.29) & 2.52 (2.94) & 2.81 (3.45) & 1.88 (4.77) & \textbf{10.96} (0.93) \\
 & HumanEval+ & 1.00 (5.78) & 3.21 (4.78) & 4.24 (2.17) & 4.11 (2.21) & 2.22 (3.73) & 2.45 (3.94) & 2.49 (3.77) & \textbf{13.15} (0.85) \\
\bottomrule
\end{tabular}%
}
\end{table*}

\begin{table*}[htbp]
\centering
\caption{Per-benchmark results on OLMo-2-7B.}
\label{tab:app_olmo2_7b}
\resizebox{\textwidth}{!}{%
\begin{tabular}{llrrrrrrrr}
\toprule
\textbf{Category} & \textbf{Benchmark} & \textbf{Autoregressive} & \textbf{TLI} & \textbf{SuffixTree} & \textbf{SAM Decoding} & \textbf{Prompt Lookup} & \textbf{Lookahead} & \textbf{REST} & \textbf{Spancast} \\
\midrule
\multirow{4}{*}{In-Domain} & Edits & 1.00 (5.93) & 3.44 (4.50) & 2.62 (3.61) & 2.38 (3.75) & 1.85 (4.42) & 2.23 (4.37) & 1.42 (5.91) & \textbf{5.23} (1.94) \\
 & Synth & 1.00 (5.95) & 3.92 (3.77) & 2.13 (3.94) & 2.03 (4.13) & 1.35 (5.42) & 2.02 (4.69) & 1.78 (5.02) & \textbf{6.17} (1.62) \\
 & Agent & 1.00 (6.26) & 3.80 (4.16) & 2.64 (3.56) & 2.43 (3.84) & 1.86 (4.47) & 2.48 (4.08) & 1.65 (5.74) & \textbf{4.53} (3.16) \\
 & QA & 1.00 (5.99) & 2.87 (5.28) & 1.79 (4.62) & 1.70 (4.91) & 1.24 (5.83) & 1.86 (5.06) & 1.47 (5.70) & \textbf{3.48} (2.97) \\
\midrule
\multirow{11}{*}{Coding} & CanItEdit & 1.00 (6.00) & 4.98 (3.15) & 5.75 (1.70) & 4.75 (1.94) & 3.61 (2.29) & 3.06 (3.18) & 1.67 (5.50) & \textbf{10.88} (1.05) \\
 & ClassEval & 1.00 (6.19) & 4.53 (3.40) & 3.53 (2.44) & 3.21 (2.65) & 2.32 (3.22) & 2.68 (3.63) & 1.56 (5.48) & \textbf{8.83} (1.16) \\
 & HumanEval+ & 1.00 (5.90) & 4.79 (3.24) & 3.26 (2.78) & 3.07 (2.91) & 1.79 (4.24) & 2.16 (4.27) & 1.98 (4.46) & \textbf{10.06} (1.13) \\
\bottomrule
\end{tabular}%
}
\end{table*}

\begin{table*}[htbp]
\centering
\caption{Per-benchmark results on SmolLM3-3B.}
\label{tab:app_smollm3_3b}
\resizebox{\textwidth}{!}{%
\begin{tabular}{llrrrrrrrr}
\toprule
\textbf{Category} & \textbf{Benchmark} & \textbf{Autoregressive} & \textbf{TLI} & \textbf{SuffixTree} & \textbf{SAM Decoding} & \textbf{Prompt Lookup} & \textbf{Lookahead} & \textbf{REST} & \textbf{Spancast} \\
\midrule
\multirow{4}{*}{In-Domain} & Edits & 1.00 (3.28) & 4.44 (2.71) & 4.75 (1.44) & 4.21 (1.56) & 3.16 (1.68) & 2.80 (2.58) & 1.51 (4.03) & \textbf{9.04} (0.83) \\
 & Synth & 1.00 (3.43) & 4.40 (3.17) & 2.67 (2.20) & 2.54 (2.31) & 1.62 (3.00) & 2.16 (3.26) & 1.87 (3.37) & \textbf{7.88} (0.93) \\
 & Agent & 1.00 (3.35) & 4.34 (2.89) & 3.73 (1.86) & 3.37 (1.92) & 2.37 (2.32) & 2.60 (2.89) & 1.80 (3.57) & \textbf{6.57} (2.05) \\
 & QA & 1.00 (3.29) & 3.51 (3.78) & 2.21 (2.63) & 2.06 (2.79) & 1.53 (3.10) & 2.05 (3.38) & 1.49 (4.05) & \textbf{4.53} (1.73) \\
\midrule
\multirow{11}{*}{Coding} & CanItEdit & 1.00 (3.39) & 5.37 (2.31) & 7.14 (0.81) & 5.84 (1.02) & 4.47 (1.10) & 3.29 (2.11) & 1.65 (3.84) & \textbf{12.74} (0.70) \\
 & ClassEval & 1.00 (3.48) & 5.01 (2.51) & 4.23 (1.34) & 3.91 (1.46) & 2.77 (1.71) & 2.90 (2.45) & 1.57 (3.83) & \textbf{10.73} (0.70) \\
 & HumanEval+ & 1.00 (3.33) & 4.97 (2.53) & 4.25 (1.53) & 4.00 (1.59) & 2.38 (2.40) & 2.50 (3.37) & 1.93 (3.23) & \textbf{12.30} (0.74) \\
\bottomrule
\end{tabular}%
}
\end{table*}

\begin{table*}[htbp]
\centering
\caption{Per-benchmark results on OpenCoder-8B.}
\label{tab:app_opencoder_8b}
\resizebox{\textwidth}{!}{%
\begin{tabular}{llrrrrrrrr}
\toprule
\textbf{Category} & \textbf{Benchmark} & \textbf{Autoregressive} & \textbf{TLI} & \textbf{SuffixTree} & \textbf{SAM Decoding} & \textbf{Prompt Lookup} & \textbf{Lookahead} & \textbf{REST} & \textbf{Spancast} \\
\midrule
\multirow{4}{*}{In-Domain} & Edits & 1.00 (5.95) & 3.06 (4.71) & 6.59 (1.92) & 5.56 (2.11) & 4.22 (2.49) & 3.07 (3.31) & 1.59 (5.87) & \textbf{10.85} (1.10) \\
 & Synth & 1.00 (6.07) & 2.47 (5.66) & 2.51 (3.43) & 2.42 (3.64) & 1.50 (5.01) & 2.13 (4.47) & 1.97 (4.87) & \textbf{7.59} (1.39) \\
 & Agent & 1.00 (6.07) & 3.12 (5.11) & 4.66 (2.18) & 4.16 (2.35) & 3.18 (2.84) & 2.83 (3.37) & 1.82 (5.03) & \textbf{6.62} (3.71) \\
 & QA & 1.00 (5.97) & 2.68 (5.86) & 2.50 (3.51) & 2.28 (3.74) & 1.79 (4.32) & 2.13 (4.29) & 1.54 (5.88) & \textbf{4.99} (2.05) \\
\midrule
\multirow{11}{*}{Coding} & CanItEdit & 1.00 (6.02) & 3.30 (5.20) & 5.96 (2.24) & 5.30 (2.22) & 4.39 (1.95) & 4.04 (2.56) & 1.37 (7.45) & \textbf{6.50} (1.73) \\
 & ClassEval & 1.00 (6.02) & 2.72 (5.45) & 4.38 (2.00) & 3.94 (2.19) & 2.81 (2.73) & 2.91 (3.28) & 1.58 (5.52) & \textbf{10.46} (0.95) \\
 & HumanEval+ & 1.00 (6.12) & 2.63 (5.64) & 4.56 (2.16) & 4.09 (2.30) & 2.48 (3.34) & 2.54 (3.82) & 2.04 (4.66) & \textbf{13.06} (0.83) \\
\bottomrule
\end{tabular}%
}
\end{table*}

\begin{table*}[htbp]
\centering
\caption{Per-benchmark results on Granite-3.3-8B.}
\label{tab:app_granite3_3_8b}
\resizebox{\textwidth}{!}{%
\begin{tabular}{llrrrrrrrr}
\toprule
\textbf{Category} & \textbf{Benchmark} & \textbf{Autoregressive} & \textbf{TLI} & \textbf{SuffixTree} & \textbf{SAM Decoding} & \textbf{Prompt Lookup} & \textbf{Lookahead} & \textbf{REST} & \textbf{Spancast} \\
\midrule
\multirow{4}{*}{In-Domain} & Edits & 1.00 (6.86) & 3.09 (5.43) & 3.63 (3.35) & 3.26 (3.55) & 2.51 (4.21) & 2.54 (4.63) & 1.59 (6.27) & \textbf{7.58} (1.79) \\
 & Synth & 1.00 (6.91) & 2.80 (5.76) & 2.32 (4.09) & 2.25 (4.25) & 1.45 (5.64) & 2.17 (5.04) & 2.03 (5.09) & \textbf{7.41} (1.60) \\
 & Agent & 1.00 (7.13) & 2.96 (5.56) & 2.79 (3.88) & 2.68 (3.94) & 1.89 (5.10) & 2.30 (5.00) & 1.92 (5.50) & \textbf{5.26} (3.41) \\
 & QA & 1.00 (6.93) & 2.38 (6.84) & 1.94 (4.99) & 1.84 (5.26) & 1.33 (6.78) & 1.95 (5.59) & 1.59 (6.22) & \textbf{3.98} (3.28) \\
\midrule
\multirow{11}{*}{Coding} & CanItEdit & 1.00 (6.88) & 3.84 (4.25) & 8.01 (1.25) & 6.44 (1.48) & 4.71 (1.96) & 3.41 (3.24) & 1.86 (5.70) & \textbf{16.43} (0.93) \\
 & ClassEval & 1.00 (6.80) & 3.57 (4.43) & 4.15 (2.30) & 3.88 (2.71) & 2.73 (3.12) & 2.92 (4.01) & 1.66 (6.00) & \textbf{11.61} (1.03) \\
 & HumanEval+ & 1.00 (6.92) & 3.33 (4.77) & 3.68 (2.77) & 3.60 (2.86) & 2.11 (4.35) & 2.47 (4.55) & 2.07 (4.94) & \textbf{11.75} (1.07) \\
\bottomrule
\end{tabular}%
}
\end{table*}

\begin{table*}[htbp]
\centering
\caption{Per-benchmark results on Yi-1.5-9B.}
\label{tab:app_yi1_5_9b}
\resizebox{\textwidth}{!}{%
\begin{tabular}{llrrrrrrrr}
\toprule
\textbf{Category} & \textbf{Benchmark} & \textbf{Autoregressive} & \textbf{TLI} & \textbf{SuffixTree} & \textbf{SAM Decoding} & \textbf{Prompt Lookup} & \textbf{Lookahead} & \textbf{REST} & \textbf{Spancast} \\
\midrule
\multirow{4}{*}{In-Domain} & Edits & 1.00 (7.45) & 2.93 (5.68) & 5.89 (2.31) & 4.93 (2.42) & 3.68 (3.01) & 2.91 (4.05) & 1.73 (6.47) & \textbf{11.35} (1.21) \\
 & Synth & 1.00 (7.61) & 2.55 (6.29) & 2.88 (3.74) & 2.80 (4.00) & 1.68 (7.98) & 2.28 (5.25) & 2.23 (5.18) & \textbf{8.50} (1.52) \\
 & Agent & 1.00 (7.96) & 2.86 (6.23) & 3.93 (3.51) & 3.61 (3.55) & 2.53 (4.56) & 2.60 (4.76) & 2.18 (5.34) & \textbf{6.92} (2.91) \\
 & QA & 1.00 (7.54) & 2.31 (7.90) & 2.10 (5.17) & 1.97 (5.31) & 1.43 (6.44) & 1.99 (5.86) & 1.59 (6.78) & \textbf{4.26} (3.16) \\
\midrule
\multirow{11}{*}{Coding} & CanItEdit & 1.00 (7.59) & 2.95 (5.63) & 8.35 (1.32) & 6.75 (1.58) & 4.83 (1.93) & 3.40 (3.39) & 2.07 (5.55) & \textbf{15.75} (0.88) \\
 & ClassEval & 1.00 (7.76) & 2.89 (5.59) & 4.78 (2.24) & 4.39 (2.42) & 2.98 (3.09) & 3.03 (4.04) & 1.88 (6.89) & \textbf{12.03} (1.01) \\
 & HumanEval+ & 1.00 (7.48) & 2.62 (6.27) & 5.04 (2.34) & 4.63 (2.44) & 2.60 (4.17) & 2.66 (4.76) & 2.39 (4.89) & \textbf{14.76} (0.94) \\
\bottomrule
\end{tabular}%
}
\end{table*}

\begin{table*}[htbp]
\centering
\caption{Per-benchmark results on StarCoder2-15B.}
\label{tab:app_starcoder2_15b}
\resizebox{\textwidth}{!}{%
\begin{tabular}{llrrrrrrrr}
\toprule
\textbf{Category} & \textbf{Benchmark} & \textbf{Autoregressive} & \textbf{TLI} & \textbf{SuffixTree} & \textbf{SAM Decoding} & \textbf{Prompt Lookup} & \textbf{Lookahead} & \textbf{REST} & \textbf{Spancast} \\
\midrule
\multirow{4}{*}{In-Domain} & Edits & 1.00 (12.13) & 3.30 (6.38) & 5.19 (3.73) & 4.46 (3.91) & 3.23 (4.89) & 2.78 (5.93) & 1.67 (9.52) & \textbf{11.28} (1.67) \\
 & Synth & 1.00 (12.00) & 2.78 (7.67) & 2.64 (6.12) & 2.61 (6.21) & 1.47 (8.92) & 2.03 (7.94) & 2.29 (7.83) & \textbf{9.42} (2.08) \\
 & Agent & 1.00 (12.19) & 3.50 (7.23) & 5.81 (4.99) & 4.94 (5.43) & 3.67 (5.57) & 2.75 (7.47) & 2.24 (9.88) & \textbf{6.49} (6.33) \\
 & QA & 1.00 (12.12) & 2.94 (7.15) & 3.20 (5.23) & 2.89 (5.61) & 2.02 (6.72) & 2.19 (7.33) & 1.88 (10.41) & \textbf{6.49} (3.60) \\
\midrule
\multirow{11}{*}{Coding} & CanItEdit & 1.00 (12.15) & 3.48 (6.41) & 4.77 (3.53) & 4.17 (3.88) & 2.90 (4.80) & 2.79 (6.07) & 1.84 (9.32) & \textbf{11.90} (1.53) \\
 & ClassEval & 1.00 (12.16) & 3.65 (6.33) & 5.08 (3.36) & 4.63 (3.65) & 3.24 (4.25) & 3.16 (5.64) & 1.70 (10.10) & \textbf{14.91} (1.25) \\
 & HumanEval+ & 1.00 (12.12) & 3.43 (6.08) & 4.59 (3.42) & 4.21 (3.69) & 2.46 (5.74) & 2.55 (6.31) & 2.19 (7.77) & \textbf{14.16} (1.21) \\
\bottomrule
\end{tabular}%
}
\end{table*}

\begin{table*}[htbp]
\centering
\caption{Per-benchmark results on InternLM3-8B.}
\label{tab:app_internlm3_8b}
\resizebox{\textwidth}{!}{%
\begin{tabular}{llrrrrrrrr}
\toprule
\textbf{Category} & \textbf{Benchmark} & \textbf{Autoregressive} & \textbf{TLI} & \textbf{SuffixTree} & \textbf{SAM Decoding} & \textbf{Prompt Lookup} & \textbf{Lookahead} & \textbf{REST} & \textbf{Spancast} \\
\midrule
\multirow{4}{*}{In-Domain} & Edits & 1.00 (7.33) & 2.37 (6.78) & 2.92 (3.65) & 2.73 (3.79) & 1.98 (4.77) & 2.38 (4.81) & 1.62 (6.37) & \textbf{4.59} (2.47) \\
 & Synth & 1.00 (7.36) & 2.26 (6.97) & 2.55 (3.88) & 2.46 (4.09) & 1.54 (5.79) & 2.24 (4.94) & 2.11 (5.15) & \textbf{6.31} (1.83) \\
 & Agent & 1.00 (7.43) & 2.56 (6.92) & 3.76 (3.37) & 3.45 (3.40) & 2.42 (4.51) & 2.45 (4.68) & 2.08 (5.25) & \textbf{5.68} (3.38) \\
 & QA & 1.00 (7.49) & 2.05 (8.65) & 2.10 (5.08) & 1.99 (5.09) & 1.43 (6.39) & 2.04 (5.54) & 1.61 (6.63) & \textbf{3.62} (3.50) \\
\midrule
\multirow{11}{*}{Coding} & CanItEdit & 1.00 (7.22) & 2.29 (7.13) & 6.88 (1.48) & 5.81 (1.75) & 4.04 (2.18) & 3.31 (3.32) & 2.08 (5.44) & \textbf{10.12} (1.29) \\
 & ClassEval & 1.00 (7.39) & 2.33 (7.06) & 4.00 (2.54) & 3.77 (2.69) & 2.48 (3.59) & 2.80 (4.02) & 1.85 (5.61) & \textbf{7.27} (1.60) \\
 & HumanEval+ & 1.00 (7.35) & 2.20 (7.55) & 3.73 (2.91) & 3.60 (3.00) & 2.02 (4.81) & 2.46 (4.58) & 2.21 (4.83) & \textbf{8.55} (1.48) \\
\bottomrule
\end{tabular}%
}
\end{table*}

\begin{table*}[htbp]
\centering
\caption{Per-benchmark results on EXAONE-3.5-7.8B.}
\label{tab:app_exaone3_5_8b}
\resizebox{\textwidth}{!}{%
\begin{tabular}{llrrrrrrrr}
\toprule
\textbf{Category} & \textbf{Benchmark} & \textbf{Autoregressive} & \textbf{TLI} & \textbf{SuffixTree} & \textbf{SAM Decoding} & \textbf{Prompt Lookup} & \textbf{Lookahead} & \textbf{REST} & \textbf{Spancast} \\
\midrule
\multirow{4}{*}{In-Domain} & Edits & 1.00 (6.10) & 2.59 (5.66) & 2.64 (3.45) & 2.47 (3.73) & 1.81 (4.50) & 2.30 (4.43) & 1.60 (5.63) & \textbf{5.19} (2.02) \\
 & Synth & 1.00 (6.29) & 2.52 (5.75) & 2.32 (3.65) & 2.27 (3.75) & 1.44 (5.13) & 2.18 (4.49) & 2.05 (4.33) & \textbf{6.38} (1.60) \\
 & Agent & 1.00 (6.20) & 2.63 (5.88) & 2.49 (3.58) & 2.42 (3.63) & 1.65 (4.68) & 2.31 (4.40) & 1.94 (4.73) & \textbf{5.10} (3.04) \\
 & QA & 1.00 (6.02) & 2.18 (7.12) & 1.97 (4.26) & 1.89 (4.42) & 1.31 (5.64) & 1.99 (4.91) & 1.65 (5.40) & \textbf{3.51} (2.95) \\
\midrule
\multirow{11}{*}{Coding} & CanItEdit & 1.00 (6.12) & 3.23 (4.63) & 5.19 (1.78) & 4.53 (1.99) & 3.26 (2.43) & 3.00 (3.28) & 1.97 (4.81) & \textbf{11.01} (1.00) \\
 & ClassEval & 1.00 (7.46) & 2.92 (4.95) & 3.39 (2.54) & 3.20 (2.71) & 2.15 (3.50) & 2.69 (3.70) & 1.84 (4.90) & \textbf{8.75} (1.15) \\
 & HumanEval+ & 1.00 (5.99) & 2.64 (5.73) & 3.13 (2.91) & 3.04 (2.97) & 1.70 (4.53) & 2.34 (4.23) & 2.28 (4.01) & \textbf{8.56} (1.23) \\
\bottomrule
\end{tabular}%
}
\end{table*}

\begin{table*}[htbp]
\centering
\caption{Zero-shot ablation matrix across all 17 target models.}
\label{tab:app_ablation_17models}
\renewcommand{\arraystretch}{0.92}
\resizebox{\textwidth}{!}{%
\begin{tabular}{lrrrrrrrrrrr}
\toprule
\multirow{2}{*}{\textbf{Target Model}} & \textbf{Full} & \multicolumn{5}{c}{\textbf{Architecture Ablations}} & \multicolumn{5}{c}{\textbf{Masked Parallel Tree Decoding Ablations}} \\
\cmidrule(lr){2-2} \cmidrule(lr){3-7} \cmidrule(lr){8-12}
 & \textbf{Spancast} & w/o GSC & w/o Rec. & w/o Cross-Grp & w/o Null-Key & w/o Spancast & Stage-0 & w/o Stage-1 & Level-1 & $B{=}4$ & $B{=}8$ \\
\midrule
\multicolumn{12}{l}{\textit{3B to 9B Target Models}} \\
\modelrow{figures/model_logos/huggingface.pdf}{SmolLM3-3B} & \underline{8.17} (1.08) & 7.58 (1.15) & 7.36 (1.20) & \textbf{8.18} (1.05) & 8.02 (1.06) & 7.82 (1.06) & 4.61 (1.75) & 7.23 (1.16) & 7.41 (1.13) & 7.23 (1.20) & 7.79 (1.12) \\
\modelrow{figures/model_logos/microsoft.pdf}{Phi-4-mini} & \textbf{7.81} (1.30) & 7.27 (1.41) & 7.01 (1.43) & \underline{7.76} (1.28) & 7.65 (1.29) & 7.45 (1.30) & 4.39 (2.12) & 6.88 (1.40) & 7.11 (1.36) & 6.96 (1.45) & 7.51 (1.33) \\
\modelrow{figures/model_logos/falcon.pdf}{Falcon3-7B} & \textbf{8.30} (1.50) & 7.84 (1.56) & 7.48 (1.62) & \underline{8.27} (1.49) & 8.09 (1.51) & 7.95 (1.51) & 4.59 (2.53) & 7.32 (1.62) & 7.59 (1.57) & 7.38 (1.69) & 7.96 (1.56) \\
\modelrow{figures/model_logos/olmo.pdf}{OLMo-2-7B} & \textbf{6.79} (1.80) & 6.36 (1.89) & 6.16 (1.98) & \underline{6.76} (1.80) & 6.62 (1.80) & 6.51 (1.81) & 3.75 (3.05) & 6.01 (1.94) & 6.13 (1.91) & 5.96 (2.07) & 6.43 (1.90) \\
\modelrow{figures/model_logos/lg.pdf}{EXAONE-3.5-7.8B} & \textbf{6.59} (1.79) & 6.18 (1.87) & 6.00 (1.94) & \underline{6.56} (1.78) & 6.45 (1.81) & 6.41 (1.78) & 3.65 (2.96) & 5.81 (1.94) & 6.05 (1.87) & 5.75 (2.03) & 6.25 (1.88) \\
\bottomrule
\end{tabular}%
}
\end{table*}

\begin{table*}[htbp]
\centering
\caption{In-Domain architectural ablation breakdown across all 17 target models.}
\label{tab:app_domain_ablation}
\renewcommand{\arraystretch}{0.92}
\resizebox{\textwidth}{!}{%
\begin{tabular}{lrrrrrr}
\toprule
\textbf{Target Model} & \textbf{Spancast} & w/o GSC & w/o Recurrence & w/o Cross-Grp & w/o Null-Key & w/o Spancast Blocks \\
\midrule
\multicolumn{7}{l}{\textit{3B to 9B Target Models}} \\
\modelrow{figures/model_logos/huggingface.pdf}{SmolLM3-3B} & \textbf{7.00} (1.38) & 6.48 (1.49) & 6.34 (1.53) & \underline{6.95} (1.37) & 6.93 (1.29) & 6.65 (1.36) \\
\modelrow{figures/model_logos/microsoft.pdf}{Phi-4-mini} & \textbf{6.48} (1.86) & 6.12 (2.10) & 5.92 (2.01) & \underline{6.46} (1.80) & 6.45 (1.76) & 6.28 (1.85) \\
\modelrow{figures/model_logos/falcon.pdf}{Falcon3-7B} & \underline{6.67} (1.95) & 6.34 (2.17) & 6.18 (2.17) & \textbf{6.71} (1.98) & 6.60 (1.90) & 6.50 (2.01) \\
\modelrow{figures/model_logos/olmo.pdf}{OLMo-2-7B} & \underline{4.85} (2.42) & 4.59 (2.64) & 4.43 (2.81) & \textbf{4.89} (2.46) & 4.80 (2.35) & 4.68 (2.45) \\
\modelrow{figures/model_logos/lg.pdf}{EXAONE-3.5-7.8B} & \textbf{5.05} (2.40) & 4.80 (2.57) & 4.66 (2.63) & \textbf{5.05} (2.38) & \underline{5.03} (2.31) & 4.95 (2.40) \\
\modelrow{figures/model_logos/qwen.pdf}{Qwen3-8B} & \textbf{4.84} (2.75) & 4.62 (3.03) & 4.47 (3.03) & \underline{4.81} (2.72) & \textbf{4.84} (2.60) & 4.75 (2.84) \\
\bottomrule
\end{tabular}%
}
\end{table*}

\begin{table*}[htbp]
\centering
\caption{Coding architectural ablation breakdown across all 17 target models.}
\label{tab:app_domain_ablation_coding}
\renewcommand{\arraystretch}{0.92}
\resizebox{\textwidth}{!}{%
\begin{tabular}{lrrrrrr}
\toprule
\textbf{Target Model} & \textbf{Spancast} & w/o GSC & w/o Recurrence & w/o Cross-Grp & w/o Null-Key & w/o Spancast Blocks \\
\midrule
\multicolumn{7}{l}{\textit{3B to 9B Target Models}} \\
\modelrow{figures/model_logos/huggingface.pdf}{SmolLM3-3B} & \underline{9.45} (0.84) & 8.73 (0.93) & 8.45 (0.96) & \textbf{9.47} (0.81) & 9.24 (0.84) & 9.03 (0.83) \\
\modelrow{figures/model_logos/microsoft.pdf}{Phi-4-mini} & \textbf{9.24} (0.92) & 8.53 (1.00) & 8.22 (1.04) & \underline{9.17} (0.91) & 9.01 (0.94) & 8.74 (0.93) \\
\modelrow{figures/model_logos/falcon.pdf}{Falcon3-7B} & \textbf{9.92} (1.09) & 9.31 (1.14) & 8.81 (1.21) & \underline{9.85} (1.09) & 9.61 (1.15) & 9.43 (1.12) \\
\modelrow{figures/model_logos/olmo.pdf}{OLMo-2-7B} & \textbf{8.33} (1.29) & 7.78 (1.35) & 7.53 (1.42) & \underline{8.28} (1.28) & 8.10 (1.32) & 7.96 (1.30) \\
\modelrow{figures/model_logos/lg.pdf}{EXAONE-3.5-7.8B} & \textbf{7.84} (1.33) & 7.30 (1.40) & 7.09 (1.46) & \underline{7.79} (1.32) & 7.63 (1.38) & 7.58 (1.35) \\
\modelrow{figures/model_logos/qwen.pdf}{Qwen3-8B} & \underline{8.68} (1.27) & 8.17 (1.47) & 7.84 (1.49) & \textbf{8.73} (1.28) & 8.49 (1.33) & 8.46 (1.31) \\
\bottomrule
\end{tabular}%
}
\end{table*}

\begin{table*}[htbp]
\centering
\caption{General QA architectural ablation breakdown across all 17 target models.}
\label{tab:app_domain_ablation_qa}
\renewcommand{\arraystretch}{0.92}
\resizebox{\textwidth}{!}{%
\begin{tabular}{lrrrrrr}
\toprule
\textbf{Target Model} & \textbf{Spancast} & w/o GSC & w/o Recurrence & w/o Cross-Grp & w/o Null-Key & w/o Spancast Blocks \\
\midrule
\multicolumn{7}{l}{\textit{3B to 9B Target Models}} \\
\modelrow{figures/model_logos/huggingface.pdf}{SmolLM3-3B} & \underline{5.05} (1.53) & 4.82 (1.55) & 4.74 (1.64) & \textbf{5.08} (1.52) & 4.99 (1.57) & 4.94 (1.52) \\
\modelrow{figures/model_logos/microsoft.pdf}{Phi-4-mini} & \textbf{4.36} (1.94) & 4.17 (2.00) & 4.02 (2.08) & \underline{4.32} (1.96) & 4.29 (1.96) & 4.29 (1.94) \\
\modelrow{figures/model_logos/falcon.pdf}{Falcon3-7B} & \underline{4.56} (2.37) & 4.44 (2.30) & 4.30 (2.41) & \textbf{4.58} (2.27) & 4.51 (2.32) & 4.49 (2.25) \\
\modelrow{figures/model_logos/olmo.pdf}{OLMo-2-7B} & \textbf{3.69} (2.84) & 3.54 (2.83) & 3.46 (2.94) & \underline{3.67} (2.80) & 3.62 (2.86) & 3.64 (2.80) \\
\modelrow{figures/model_logos/lg.pdf}{EXAONE-3.5-7.8B} & \textbf{4.08} (2.65) & 3.93 (2.64) & 3.82 (2.77) & \underline{4.05} (2.63) & 4.04 (2.72) & 4.04 (2.57) \\
\modelrow{figures/model_logos/qwen.pdf}{Qwen3-8B} & \textbf{3.62} (3.07) & 3.48 (3.35) & 3.41 (3.32) & \underline{3.59} (3.06) & 3.58 (3.18) & 3.53 (3.10) \\
\bottomrule
\end{tabular}%
}
\end{table*}

\FloatBarrier
\section{Output Verification}
\label{app:lossless}

Under bfloat16 precision, batched tree verification differs in floating-point accumulation order from single-token decoding, which can flip argmax selections on near-tied logits over long sequences. Scoring every generated sequence through a teacher-forced pass of the target model quantifies output agreement across all targets and benchmarks in \cref{tab:app_lossless_qwen3_8b,tab:app_lossless_suites,tab:app_lossless_families}.

Across more than 35M generated tokens spanning 17 target models, Spancast averages 99.76\% top-1 agreement and stays within 0.02 percentage points of unaccelerated Autoregressive decoding on every target, with matching tail log-probability gaps across every Qwen3-8B benchmark and identical baseline bfloat16 variation shared across Autoregressive and speculative decoding.

\begin{table*}[htbp]
\centering
\caption{Output verification on Qwen3-8B. Each generated sequence is scored through a teacher-forced forward pass of Qwen3-8B.}
\label{tab:app_lossless_qwen3_8b}
\small
\setlength{\tabcolsep}{7pt}
\begin{tabular}{lrrrrrr}
\toprule
\textbf{Method} & \textbf{Total Tokens} & \textbf{Top-1 Match (\%)} & \textbf{Gap $>$ 0.25 (\%)} & \textbf{Gap $>$ 0.50 (\%)} & \textbf{Max Gap} & \textbf{Seq Match (\%)} \\
\midrule
Autoregressive & 2,622,878 & 99.770 & 0.0032 & 0.0007 & 1.75 & 100.0 \\
SPS & 2,545,524 & 99.764 & 0.0033 & 0.0004 & 1.25 & 35.1 \\
TLI & 2,542,934 & 99.765 & 0.0040 & 0.0007 & 2.50 & 35.0 \\
DFlash & 2,607,907 & 99.767 & 0.0037 & 0.0008 & 2.25 & 85.5 \\
EAGLE-3 & 2,605,544 & 99.769 & 0.0033 & 0.0007 & 1.75 & 89.7 \\
SuffixTree & 2,536,954 & 99.764 & 0.0037 & 0.0007 & 2.25 & 34.4 \\
SAM Decoding & 2,545,605 & 99.768 & 0.0037 & 0.0007 & 2.50 & 34.6 \\
Prompt Lookup & 2,601,862 & 99.767 & 0.0034 & 0.0005 & 1.75 & 81.1 \\
Lookahead & 2,542,085 & 99.766 & 0.0033 & 0.0006 & 2.25 & 35.0 \\
REST & 2,546,461 & 99.762 & 0.0033 & 0.0004 & 1.25 & 34.8 \\
Medusa & 2,536,455 & 99.768 & 0.0034 & 0.0005 & 1.50 & 35.3 \\
EAGLE-2 & 2,542,260 & 99.763 & 0.0041 & 0.0007 & 2.50 & 35.0 \\
Transformer & 2,541,718 & 99.768 & 0.0032 & 0.0005 & 2.25 & 35.4 \\
\textbf{Spancast} & 2,544,641 & 99.764 & 0.0035 & 0.0005 & 2.25 & 34.6 \\
\bottomrule
\end{tabular}
\end{table*}

\begin{table*}[htbp]
\centering
\caption{Per-benchmark token-level top-1 agreement (\%) on Qwen3-8B.}
\label{tab:app_lossless_suites}
\resizebox{\textwidth}{!}{%
\begin{tabular}{llrrrrrrrrrrrrrr}
\toprule
\textbf{Category} & \textbf{Benchmark} & \textbf{AR} & \textbf{SPS} & \textbf{TLI} & \textbf{DFlash} & \textbf{EAGLE-3} & \textbf{SuffixTree} & \textbf{SAM} & \textbf{Lookup} & \textbf{Lookahead} & \textbf{REST} & \textbf{Medusa} & \textbf{EAGLE-2} & \textbf{Transformer} & \textbf{Spancast} \\
\midrule
\multirow{4}{*}{In-Domain} & Edits & 99.81 & 99.82 & 99.81 & 99.81 & 99.81 & 99.80 & 99.80 & 99.81 & 99.81 & 99.80 & 99.81 & 99.80 & 99.81 & 99.82 \\
 & Synth & 99.83 & 99.82 & 99.82 & 99.81 & 99.83 & 99.82 & 99.82 & 99.83 & 99.84 & 99.82 & 99.83 & 99.84 & 99.83 & 99.83 \\
 & Agent & 99.81 & 99.79 & 99.79 & 99.83 & 99.81 & 99.80 & 99.79 & 99.81 & 99.79 & 99.77 & 99.81 & 99.80 & 99.80 & 99.82 \\
 & QA & 99.71 & 99.69 & 99.71 & 99.70 & 99.70 & 99.70 & 99.71 & 99.69 & 99.68 & 99.70 & 99.69 & 99.70 & 99.70 & 99.70 \\
\midrule
\multirow{11}{*}{Coding} & CanItEdit & 99.97 & 99.98 & 99.98 & 99.97 & 99.97 & 99.97 & 99.98 & 99.98 & 99.98 & 99.98 & 99.97 & 99.98 & 99.98 & 99.98 \\
 & ClassEval & 99.91 & 99.91 & 99.92 & 99.91 & 99.91 & 99.91 & 99.91 & 99.91 & 99.91 & 99.91 & 99.91 & 99.92 & 99.92 & 99.93 \\
 & HumanEval+ & 99.93 & 99.92 & 99.93 & 99.94 & 99.94 & 99.91 & 99.89 & 99.94 & 99.92 & 99.90 & 99.90 & 99.91 & 99.89 & 99.89 \\
 & MBPP+ & 99.86 & 99.87 & 99.86 & 99.86 & 99.86 & 99.87 & 99.87 & 99.86 & 99.87 & 99.88 & 99.88 & 99.88 & 99.87 & 99.88 \\
 & LiveCode & 99.90 & 99.86 & 99.87 & 99.90 & 99.90 & 99.89 & 99.88 & 99.90 & 99.87 & 99.89 & 99.89 & 99.87 & 99.87 & 99.89 \\
 & MultiPL-E C++ & 99.94 & 99.93 & 99.95 & 99.94 & 99.93 & 99.92 & 99.94 & 99.94 & 99.93 & 99.93 & 99.92 & 99.94 & 99.95 & 99.93 \\
 & MultiPL-E Rust & 99.94 & 99.96 & 99.96 & 99.95 & 99.95 & 99.93 & 99.94 & 99.95 & 99.94 & 99.95 & 99.95 & 99.95 & 99.95 & 99.92 \\
 & MultiPL-E Java & 99.95 & 99.94 & 99.94 & 99.93 & 99.95 & 99.92 & 99.92 & 99.92 & 99.93 & 99.94 & 99.94 & 99.93 & 99.93 & 99.92 \\
 & MultiPL-E Go & 99.94 & 99.93 & 99.93 & 99.94 & 99.94 & 99.94 & 99.94 & 99.94 & 99.94 & 99.94 & 99.93 & 99.92 & 99.93 & 99.93 \\
 & MultiPL-E TS & 99.95 & 99.94 & 99.96 & 99.95 & 99.95 & 99.94 & 99.96 & 99.95 & 99.95 & 99.96 & 99.95 & 99.96 & 99.94 & 99.95 \\
 & MultiPL-E Bash & 99.91 & 99.92 & 99.90 & 99.90 & 99.90 & 99.91 & 99.92 & 99.90 & 99.91 & 99.91 & 99.93 & 99.93 & 99.91 & 99.92 \\
\midrule
\multirow{3}{*}{General QA} & InfiBench & 99.73 & 99.71 & 99.73 & 99.72 & 99.73 & 99.71 & 99.73 & 99.73 & 99.73 & 99.72 & 99.73 & 99.71 & 99.72 & 99.71 \\
 & StackEval & 99.70 & 99.69 & 99.69 & 99.69 & 99.69 & 99.69 & 99.70 & 99.69 & 99.69 & 99.68 & 99.69 & 99.69 & 99.70 & 99.69 \\
 & MT-Bench & 99.73 & 99.69 & 99.65 & 99.73 & 99.73 & 99.66 & 99.68 & 99.73 & 99.71 & 99.63 & 99.74 & 99.71 & 99.74 & 99.71 \\
\bottomrule
\end{tabular}%
}
\end{table*}

\begin{table*}[htbp]
\centering
\caption{Cross-family output verification across all 17 target models. Each cell reports token-level top-1 agreement (\%) with the percentage of tokens whose log-probability gap exceeds 0.50 nats in parentheses.}
\label{tab:app_lossless_families}
\renewcommand{\arraystretch}{0.92}
\resizebox{\textwidth}{!}{%
\begin{tabular}{lrrrrrrrrr}
\toprule
\textbf{Target Model} & Autoregressive & TLI & SuffixTree & SAM Decoding & Prompt Lookup & Lookahead & REST & Transformer & \textbf{Spancast} \\
\midrule
\multicolumn{10}{l}{\textit{3B--9B Target Models}} \\
\modelrow{figures/model_logos/huggingface.pdf}{SmolLM3-3B} & 99.77\% (0.0002) & 99.76\% (0.0001) & 99.76\% (0.0001) & 99.77\% (0.0000) & 99.77\% (0.0000) & 99.76\% (0.0001) & 99.76\% (0.0001) & 99.77\% (0.0001) & 99.76\% (0.0002) \\
\modelrow{figures/model_logos/microsoft.pdf}{Phi-4-mini} & 99.53\% (0.0374) & 99.53\% (0.0373) & 99.52\% (0.0375) & 99.53\% (0.0345) & 99.53\% (0.0382) & 99.53\% (0.0383) & 99.52\% (0.0373) & 99.53\% (0.0388) & 99.52\% (0.0384) \\
\modelrow{figures/model_logos/falcon.pdf}{Falcon3-7B} & 99.85\% (0.0000) & 99.85\% (0.0000) & 99.85\% (0.0001) & 99.85\% (0.0001) & 99.85\% (0.0000) & 99.84\% (0.0000) & 99.84\% (0.0000) & 99.85\% (0.0001) & 99.85\% (0.0000) \\
\modelrow{figures/model_logos/olmo.pdf}{OLMo-2-7B} & 99.76\% (0.0000) & 99.76\% (0.0002) & 99.76\% (0.0001) & 99.76\% (0.0001) & 99.76\% (0.0001) & 99.75\% (0.0001) & 99.76\% (0.0001) & 99.75\% (0.0001) & 99.75\% (0.0002) \\
\modelrow{figures/model_logos/lg.pdf}{EXAONE-3.5-7.8B} & 99.55\% (0.1826) & 99.57\% (0.1764) & 99.56\% (0.1774) & 99.56\% (0.1784) & 99.56\% (0.1818) & 99.56\% (0.1762) & 99.56\% (0.1784) & 99.56\% (0.1799) & 99.56\% (0.1781) \\
\modelrow{figures/model_logos/qwen.pdf}{Qwen3-8B} & 99.77\% (0.0007) & 99.77\% (0.0007) & 99.76\% (0.0007) & 99.77\% (0.0007) & 99.77\% (0.0005) & 99.77\% (0.0006) & 99.76\% (0.0004) & 99.77\% (0.0005) & 99.76\% (0.0005) \\
\modelrow{figures/model_logos/meta.pdf}{Llama-3.1-8B} & 99.83\% (0.0000) & 99.83\% (0.0001) & 99.84\% (0.0001) & 99.83\% (0.0001) & 99.83\% (0.0000) & 99.83\% (0.0001) & 99.83\% (0.0001) & 99.84\% (0.0001) & 99.83\% (0.0002) \\
\modelrow{figures/model_logos/opencoder.pdf}{OpenCoder-8B} & 99.87\% (0.0000) & 99.87\% (0.0000) & 99.87\% (0.0000) & 99.86\% (0.0000) & 99.87\% (0.0000) & 99.86\% (0.0000) & 99.87\% (0.0000) & 99.86\% (0.0000) & 99.87\% (0.0000) \\
\modelrow{figures/model_logos/ibm.pdf}{Granite-3.3-8B} & 99.75\% (0.0009) & 99.78\% (0.0007) & 99.77\% (0.0004) & 99.77\% (0.0005) & 99.76\% (0.0008) & 99.77\% (0.0004) & 99.77\% (0.0005) & 99.78\% (0.0006) & 99.77\% (0.0008) \\
\modelrow{figures/model_logos/internlm.pdf}{InternLM3-8B} & 99.84\% (0.0000) & 99.83\% (0.0001) & 99.83\% (0.0000) & 99.84\% (0.0001) & 99.84\% (0.0000) & 99.83\% (0.0000) & 99.84\% (0.0000) & 99.83\% (0.0002) & 99.84\% (0.0000) \\
\modelrow{figures/model_logos/yi.pdf}{Yi-1.5-9B} & 99.74\% (0.0015) & 99.73\% (0.0027) & 99.73\% (0.0019) & 99.73\% (0.0022) & 99.73\% (0.0019) & 99.73\% (0.0024) & 99.72\% (0.0016) & 99.73\% (0.0020) & 99.73\% (0.0021) \\
\midrule
\multicolumn{10}{l}{\textit{14B--32B Target Models}} \\
\modelrow{figures/model_logos/qwen.pdf}{Qwen3-14B} & 99.76\% (0.0003) & 99.76\% (0.0001) & 99.76\% (0.0003) & 99.75\% (0.0004) & 99.88\% (0.0001) & 99.76\% (0.0005) & 99.75\% (0.0004) & 99.76\% (0.0005) & 99.76\% (0.0003) \\
\modelrow{figures/model_logos/starcoder.pdf}{StarCoder2-15B} & 99.91\% (0.0000) & 99.91\% (0.0001) & 99.91\% (0.0000) & 99.91\% (0.0000) & 99.91\% (0.0000) & 99.91\% (0.0000) & 99.91\% (0.0000) & 99.91\% (0.0000) & 99.91\% (0.0000) \\
\modelrow{figures/model_logos/gemma.pdf}{Gemma-3-27B} & 99.80\% (0.0009) & 99.80\% (0.0007) & 99.81\% (0.0008) & 99.81\% (0.0011) & 99.80\% (0.0009) & 99.80\% (0.0008) & 99.81\% (0.0008) & 99.81\% (0.0007) & 99.80\% (0.0007) \\
\modelrow{figures/model_logos/meta.pdf}{Muse-Glimmer} & 99.63\% (0.0180) & 99.64\% (0.0198) & 99.64\% (0.0178) & 99.64\% (0.0165) & 99.65\% (0.0177) & 99.64\% (0.0187) & 99.63\% (0.0182) & 99.63\% (0.0186) & 99.63\% (0.0192) \\
\modelrow{figures/model_logos/qwen.pdf}{Qwen2.5-32B} & 99.79\% (0.0002) & 99.78\% (0.0003) & 99.78\% (0.0002) & 99.79\% (0.0001) & 99.88\% (0.0003) & 99.79\% (0.0004) & 99.79\% (0.0003) & 99.79\% (0.0001) & 99.79\% (0.0002) \\
\modelrow{figures/model_logos/glm.pdf}{GLM-4-32B} & 99.81\% (0.0003) & 99.81\% (0.0005) & 99.81\% (0.0003) & 99.81\% (0.0004) & 99.82\% (0.0006) & 99.81\% (0.0005) & 99.82\% (0.0004) & 99.81\% (0.0005) & 99.82\% (0.0004) \\
\midrule
\textbf{17-Model Mean} & 99.76\% (0.0143) & 99.76\% (0.0141) & 99.76\% (0.0140) & 99.76\% (0.0138) & 99.78\% (0.0143) & 99.76\% (0.0141) & 99.76\% (0.0140) & 99.76\% (0.0143) & 99.76\% (0.0142) \\
\bottomrule
\end{tabular}%
}
\end{table*}

\FloatBarrier
\section{Qualitative Case Studies}
\label{app:case_studies}

\begin{figure*}[htbp]
\centering
\includegraphics[width=\textwidth]{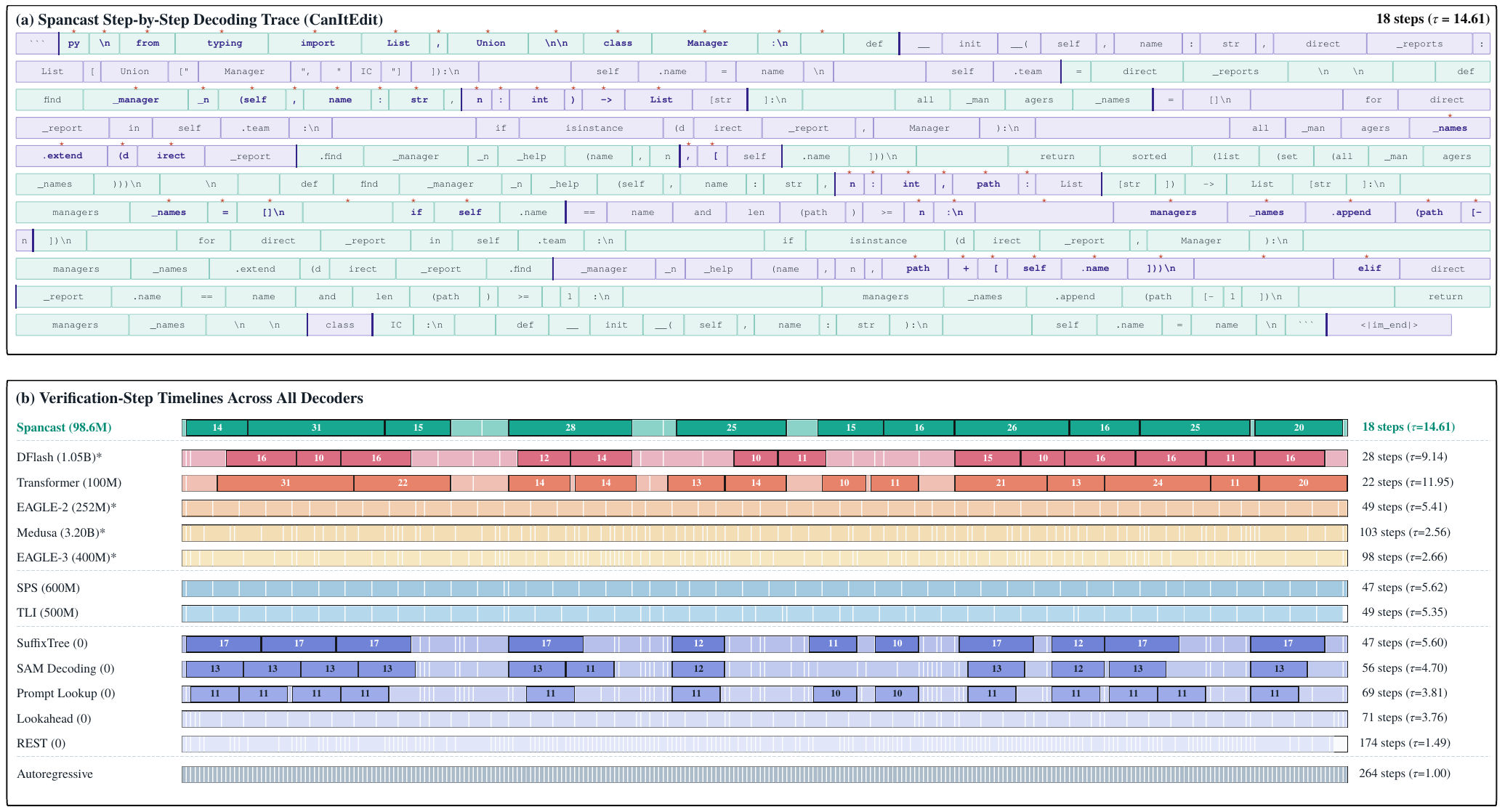}
\vspace{-6pt}
\caption{Full 264-token Python class refactoring trace from CanItEdit.}
\label{fig:app_case_full_edit}
\end{figure*}

\begin{figure*}[htbp]
\centering
\includegraphics[width=\textwidth]{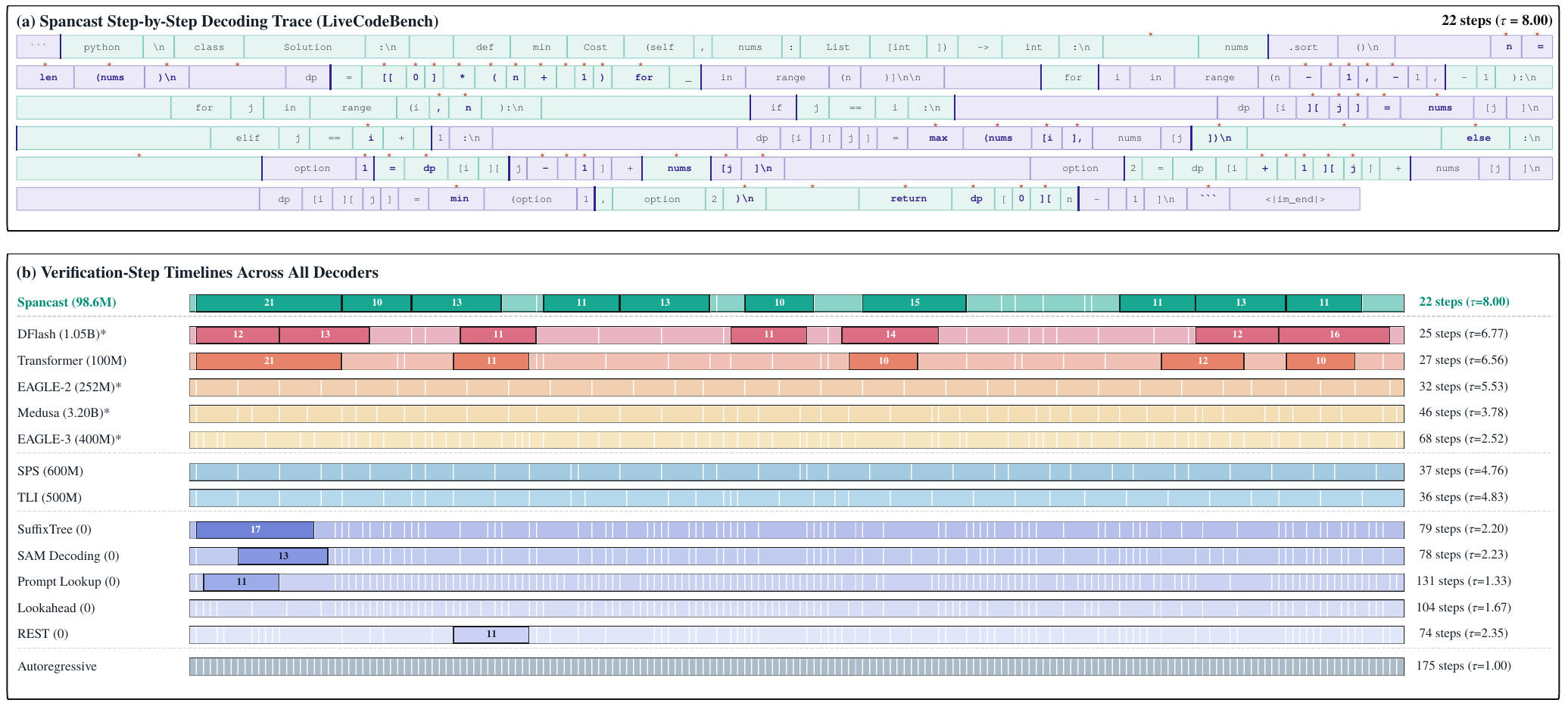}
\vspace{-6pt}
\caption{Full 175-token competitive programming trace from LiveCodeBench.}
\label{fig:app_case_full_algo}
\end{figure*}

\begin{figure*}[htbp]
\centering
\includegraphics[width=\textwidth]{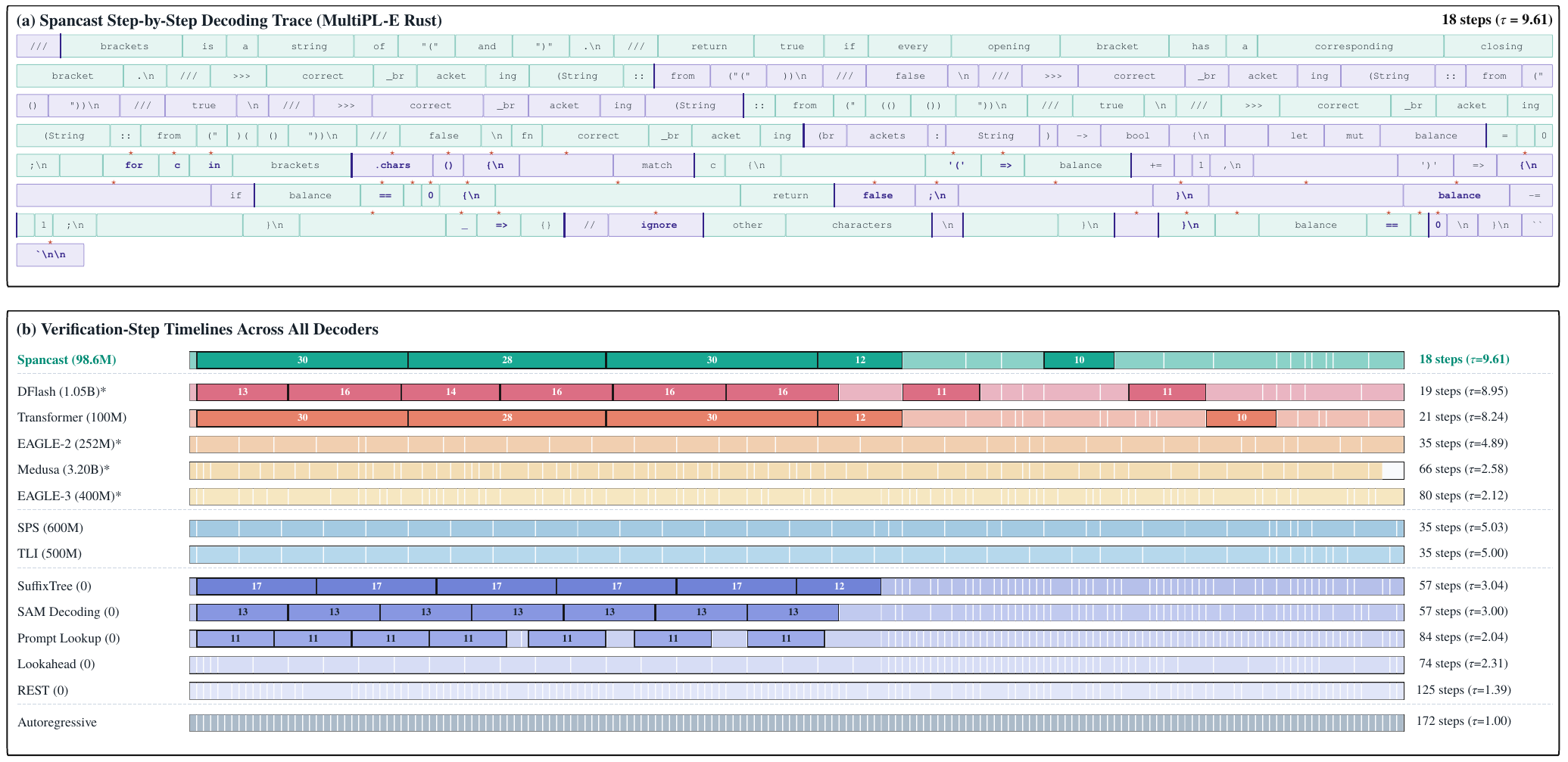}
\vspace{-6pt}
\caption{Full 172-token statically typed Rust trace from MultiPL-E Rust.}
\label{fig:app_case_full_rust}
\end{figure*}

\begin{figure*}[htbp]
\centering
\includegraphics[width=\textwidth]{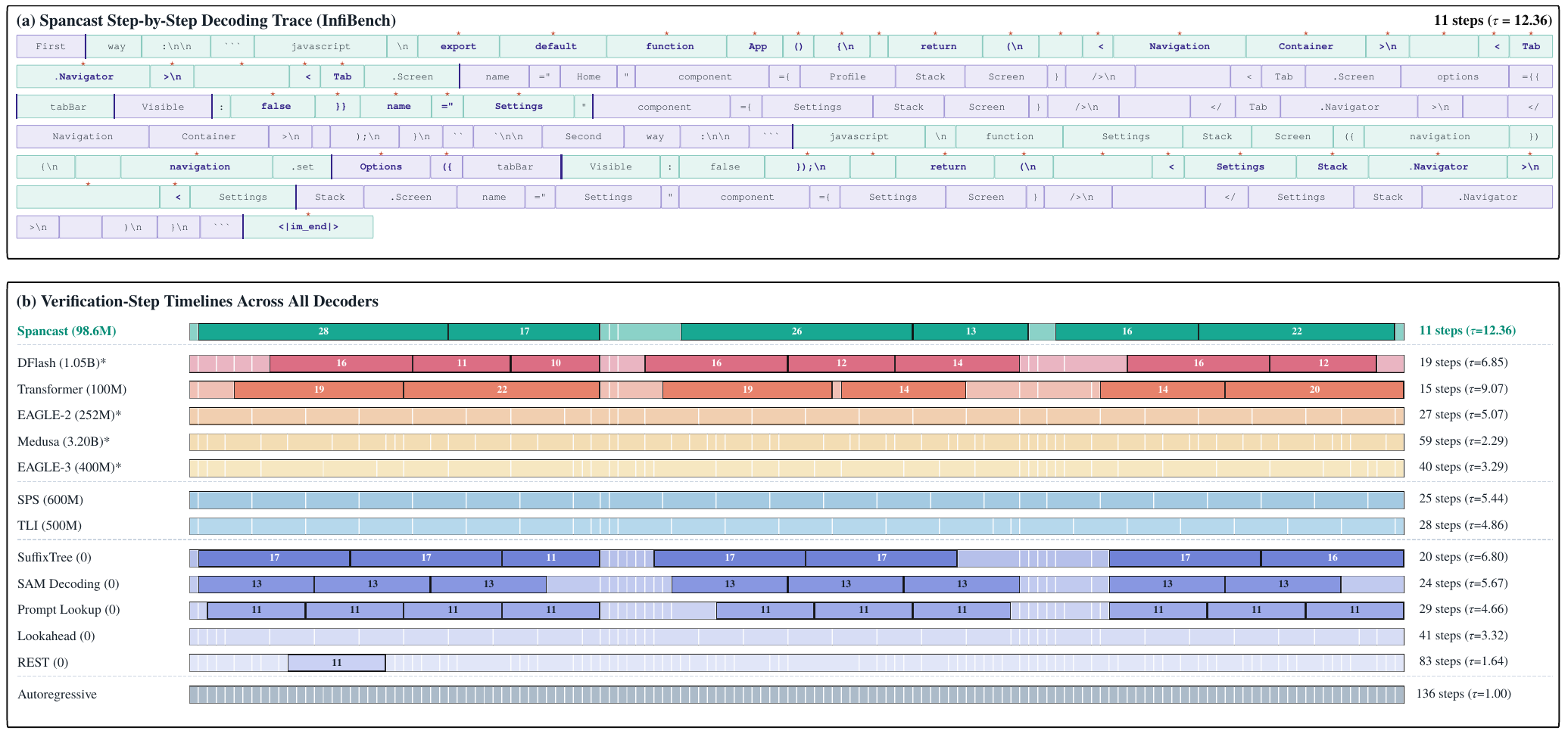}
\vspace{-6pt}
\caption{Full 136-token mixed prose and JSX trace from InfiBench.}
\label{fig:app_case_full_qa}
\end{figure*}

\begin{figure*}[htbp]
\centering
\includegraphics[width=\textwidth]{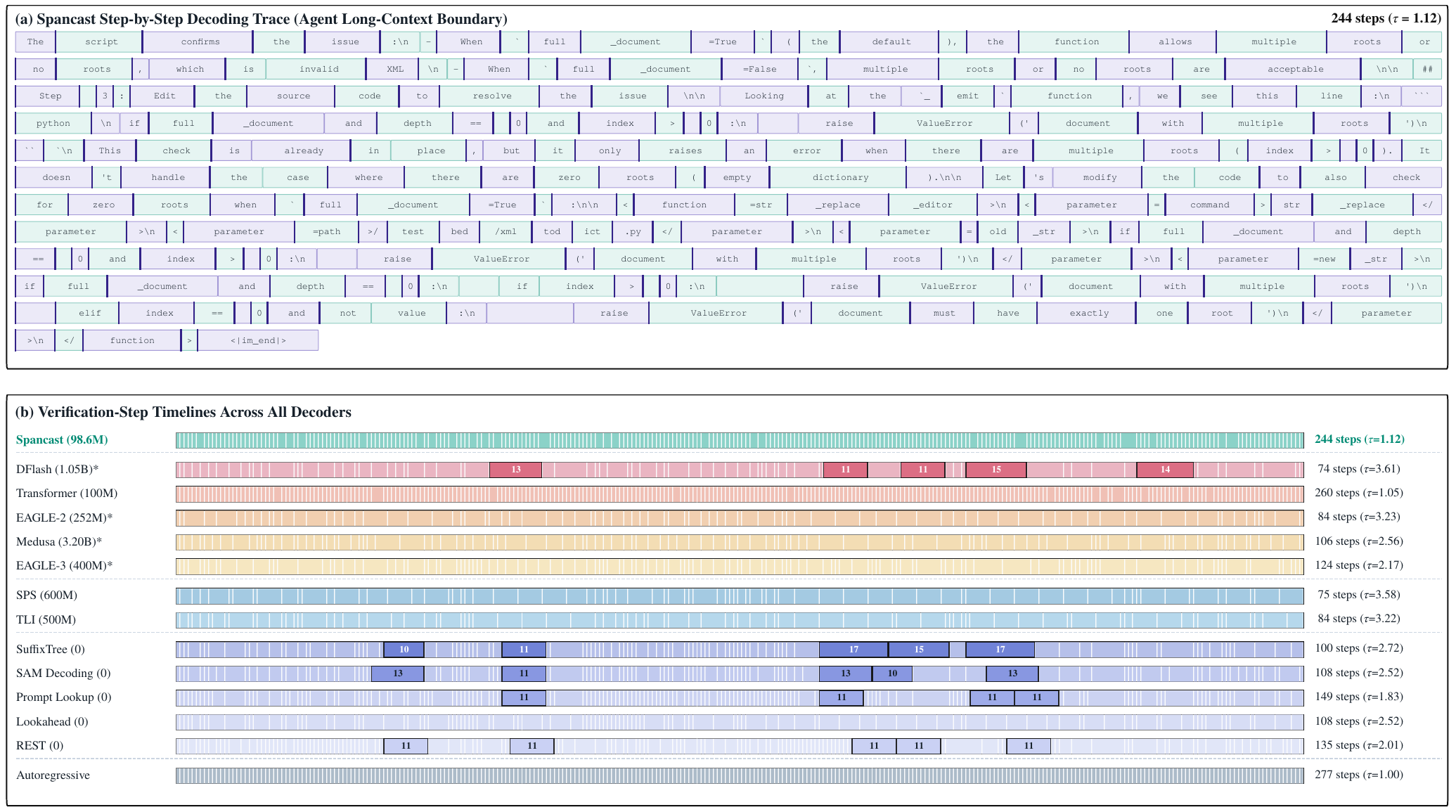}
\vspace{-6pt}
\caption{Full 277-token coding-agent trace with a 5,592-token input context beyond the 2,048-token drafter training window.}
\label{fig:app_case_full_boundary}
\end{figure*}

Aggregate acceptance metrics summarize average speedups across suites, yet individual decoding traces reveal why architectural families diverge in practice. \Cref{tab:app_case_studies} and \crefrange{fig:app_case_full_edit}{fig:app_case_full_boundary} examine five complementary Qwen3-8B regimes spanning high-reuse code refactoring, low-reuse algorithmic synthesis, statically typed systems code, mixed prose-to-code switching, and out-of-window context extrapolation. Across \crefrange{fig:app_case_full_edit}{fig:app_case_full_boundary}, (a) shows the full Spancast output with alternating shading and vertical dividers separating consecutive verification steps and $\star$ marking Stage-2 branch rescues, while (b) aligns verification-step timelines across all methods with dark borders marking steps of at least ten accepted tokens and asterisks marking target-coupled baselines.

\begin{table*}[htbp]
\centering
\caption{Quantitative summary for all methods across the five Qwen3-8B case studies in \crefrange{fig:app_case_full_edit}{fig:app_case_full_boundary}, reporting $\tau$ with ITL (ms/tok) in parentheses. Column headers list input length, output length, and prompt 3-gram overlap. Bold marks best and underline marks second best $\tau$ per case, and asterisks mark target-coupled baselines.}
\label{tab:app_case_studies}
\renewcommand{\arraystretch}{1.06}
\resizebox{\textwidth}{!}{%
\begin{tabular}{lccccc}
\toprule
\textbf{Method} & \textbf{CanItEdit} & \textbf{LiveCodeBench} & \textbf{MultiPL-E Rust} & \textbf{InfiBench} & \textbf{Agent Boundary} \\
 & \scriptsize{\cref{fig:app_case_full_edit} (421 / 264 / 0.81)} & \scriptsize{\cref{fig:app_case_full_algo} (532 / 175 / 0.12)} & \scriptsize{\cref{fig:app_case_full_rust} (142 / 172 / 0.56)} & \scriptsize{\cref{fig:app_case_full_qa} (451 / 136 / 0.86)} & \scriptsize{\cref{fig:app_case_full_boundary} (5,592 / 277 / 0.48)} \\
\midrule
\textbf{Spancast (98.6M)} & \textbf{14.61} (0.70) & \textbf{8.00} (1.27) & \textbf{9.61} (0.92) & \textbf{12.36} (0.84) & 1.12 (10.96) \\
\midrule
DFlash (1.05B)*      & 9.14 (0.89) & \underline{6.77} (1.26) & \underline{8.95} (0.92) & 6.85 (1.22) & \textbf{3.61} (3.11) \\
Transformer (100M)   & \underline{11.95} (0.82) & 6.56 (1.51) & 8.24 (1.26) & \underline{9.07} (1.08) & 1.05 (12.91) \\
EAGLE-2 (252M)*      & 5.41 (3.02) & 5.53 (3.01) & 4.89 (3.31) & 5.07 (3.20) & 3.23 (5.87) \\
Medusa (3.20B)*      & 2.56 (4.78) & 3.78 (3.20) & 2.58 (4.76) & 2.29 (5.36) & 2.56 (5.72) \\
EAGLE-3 (400M)*      & 2.66 (3.19) & 2.52 (3.35) & 2.12 (4.02) & 3.29 (2.61) & 2.17 (5.45) \\
\midrule
SPS (600M)           & 5.62 (2.93) & 4.76 (3.53) & 5.03 (3.57) & 5.44 (3.05) & \underline{3.58} (6.02) \\
TLI (500M)           & 5.35 (2.76) & 4.83 (3.09) & 5.00 (3.13) & 4.86 (3.27) & 3.22 (5.46) \\
\midrule
SuffixTree (0)       & 5.60 (1.55) & 2.20 (4.05) & 3.04 (3.04) & 6.80 (1.31) & 2.72 (4.20) \\
SAM Decoding (0)     & 4.70 (1.86) & 2.23 (3.99) & 3.00 (2.87) & 5.67 (1.58) & 2.52 (4.61) \\
Prompt Lookup (0)    & 3.81 (2.02) & 1.33 (5.93) & 2.04 (3.81) & 4.66 (1.66) & 1.83 (5.75) \\
Lookahead (0)        & 3.76 (2.71) & 1.67 (6.02) & 2.31 (4.47) & 3.32 (3.02) & 2.52 (5.00) \\
REST (0)             & 1.49 (6.00) & 2.35 (3.83) & 1.39 (6.52) & 1.64 (5.30) & 2.01 (5.73) \\
\midrule
Autoregressive       & 1.00 (6.63) & 1.00 (6.47) & 1.00 (6.28) & 1.00 (6.60) & 1.00 (9.12) \\
\bottomrule
\end{tabular}%
}
\end{table*}

\paragraph{Structural horizon ceilings in high-reuse code refactoring.}
\Cref{fig:app_case_full_edit} contrasts all methods on a high-reuse Python class refactoring from CanItEdit. Stage-2 branch rescues in (a) bridge copied class definitions and newly edited method signatures inside single verification steps, whereas (b) exposes the horizon ceiling of every competing family. Target-coupled DFlash hits the 16-token block cap and splits Spancast's longest spans into shorter blocks, sequential drafters saturate at shallow depths and produce dense grids, and retrieval baselines match verbatim class headers before fragmenting into single-token stripes at every refactored signature.

\paragraph{Branch rescues under low-reuse algorithmic synthesis.}
\Cref{fig:app_case_full_algo} examines the opposite regime on a low-reuse dynamic-programming solution from LiveCodeBench. Once retrieval baselines copy the short opening signature, SuffixTree, SAM Decoding, and Prompt Lookup collapse into near-single-token decoding across the remaining body. In (a), Stage-2 branch rescues cluster on high-entropy algorithmic decisions inside the recurrence body, including table initialization, index offsets, subscripts, and control keywords. Resolving local disagreements inside the masked parallel tree sustains multi-token spans across novel code, finishing ahead of both DFlash and the matched Transformer.

\paragraph{Cross-language systems code and mixed prose-to-code switching.}
\Cref{fig:app_case_full_rust,fig:app_case_full_qa} test whether long parallel horizons persist outside Python and across natural-language transitions. On the statically typed Rust solution in \cref{fig:app_case_full_rust}, Spancast absorbs full docstring spans and transitions into the novel iterator and pattern-matching body through Stage-2 rescues on loop binders and match arms, whereas retrieval baselines stall at function entry. On the InfiBench answer in \cref{fig:app_case_full_qa}, which alternates between prose headings and React Native JSX snippets, Spancast maintains multi-token spans across both modalities and outpaces every neural and retrieval baseline in \cref{tab:app_case_studies}.

\paragraph{Explicit out-of-window context boundary.}
\Cref{fig:app_case_full_boundary} isolates the primary failure mode on a coding-agent example whose input context exceeds the 2,048-token drafter training window by 2.7 times. Both Spancast and the matched Transformer degrade uniformly toward single-token verification throughout the generated patch, confirming that the breakdown originates in out-of-window rotary position extrapolation rather than recurrent state tracking. On the same input, long-context neural drafters and context-agnostic retrieval baselines continue matching long spans across the structured patch body, suggesting extended-context training or rotary frequency scaling as a natural direction for future work.

\end{document}

%% file: appendix_algorithms.tex
\begin{algorithm}[H]
\caption{Spancast Training Procedure}
\label{alg:spancast_train}
\small
\begin{algorithmic}[1]
\STATE {\bfseries Input:} Draft token sequence $x_{1:T+1}$, prefix positions $\mathcal{P} \subset \{1,\dots,T-K_{\mathrm{train}}\}$, horizon $K = K_{\mathrm{train}}$, depths $(R_0, R_{\mathrm{path}}, R_1)$, loss weights $(\lambda_{\mathrm{pref}}, \lambda_{\mathrm{blk}}, \lambda_{\mathrm{path}}, \lambda_{\mathrm{branch}})$
\STATE {\bfseries Output:} Updated drafter parameters $\theta$
\STATE {\bfseries function} \textsc{GroupedState}($X, \mathbf{s}_0, E_{\mathrm{obs}} = \mathbf{0}$) \COMMENT{$X \in \mathbb{R}^{n \times d}$}
  \STATE \quad $(\mathbf{e}, \boldsymbol{\rho}) \gets \RMSNorm(X)\,W_{eb}^\top + [E_{\mathrm{obs}} W_{\mathrm{obs}}^\top,\, \mathbf{0}]$ \COMMENT{$\mathbf{e} \in \mathbb{R}^{n \times G \times d_g},\; \boldsymbol{\rho} \in \mathbb{R}^{n \times G}$}
  \FOR{$t = 1 \dots n$ {\bfseries and} $g = 1 \dots G$ {\bfseries in parallel over} $g$}
    \STATE $\boldsymbol{\alpha}_t^{(g)} \gets \sigma\!\left(W_a^{(g)}\mathbf{s}_{t-1}^{(g)} + \rho_t^{(g)}\mathbf{1}_{d_g} + \mathbf{b}_a^{(g)}\right)$
    \STATE $\mathbf{v}_t^{(g)} \gets \RMSNorm_0\!\left(\boldsymbol{\alpha}_t^{(g)} \odot \mathbf{s}_{t-1}^{(g)} + (1 - \boldsymbol{\alpha}_t^{(g)}) \odot \mathbf{e}_t^{(g)}\right)$
    \STATE $\mathbf{u}_{1,t}^{(g)} \gets W_1^{(g)}\mathbf{v}_t^{(g)},\quad \mathbf{u}_{2,t}^{(g)} \gets W_2^{(g)}\mathbf{v}_t^{(g)},\quad \mathbf{v}_{\mathrm{rot},t}^{(g)} \gets W_s^{(g)}\mathbf{v}_t^{(g)}$
    \STATE $\mathbf{z}_t^{(g)} \gets \SiLU(\mathbf{u}_{1,t}^{(g)}) \odot \mathbf{u}_{2,t}^{(g)}$
    \STATE $\mathbf{s}_t^{(g)} \gets \RMSNorm_0\!\left(\mathbf{v}_{\mathrm{rot},t}^{(g)} + \kappa_s \tanh(\mathbf{u}_{1,t}^{(g)}) \odot \mathbf{u}_{2,t}^{(g)}\right)$
  \ENDFOR
  \STATE \quad $\tilde{\mathbf{z}} \gets \mathbf{z} + \RMSNorm_0\!\left(\mathbf{z} \odot (W_{\mathrm{mix}} \mathbf{z})\right) \odot \boldsymbol{\zeta}_{\mathrm{mix}}$
  \STATE \quad {\bfseries return} $\mathrm{vec}(\tilde{\mathbf{z}})\,(W_o^{\mathrm{ch}})^\top,\; \mathbf{s}$
\STATE {\bfseries end function}
\STATE {\bfseries function} \textsc{NullKeyAttn}($\tilde{\mathbf{Q}}, \tilde{\mathbf{K}}, \mathbf{V}, \psi, \gamma, \mathcal{M}$) \COMMENT{applied per head $h$}
  \STATE \quad $A_{ij,h} \gets \frac{\gamma_h}{\sqrt{d_k}} \langle \tilde{\mathbf{Q}}_{i,h}, \tilde{\mathbf{K}}_{j,h} \rangle$ {\bfseries for} $j \in \mathcal{M}(i)$
  \STATE \quad $Z_{i,h} \gets e^{\psi_{i,h}} + \sum_{j \in \mathcal{M}(i)} e^{A_{ij,h}}$
  \STATE \quad {\bfseries return} $\mathrm{Concat}_h\!\left(\sum_{j \in \mathcal{M}(i)} \frac{e^{A_{ij,h}}}{Z_{i,h}} \mathbf{V}_{j,h}\right)$
\STATE {\bfseries end function}
\STATE \textbf{Prefix Encoding and Shared Representation Aggregation}
\STATE $\mathbf{h}^{(0)} \gets \mathrm{Emb}(x_{1:T})$
\FOR{$\ell = 1 \dots L_{\mathrm{pref}}$}
  \STATE $(\Delta \mathbf{h}, \mathbf{s}^{(\ell)}) \gets \textsc{GroupedState}\!\left(\mathbf{h}^{(\ell-1)},\, \mathbf{0}\right)$
  \STATE $\mathbf{u}^{(\ell)} \gets \mathbf{h}^{(\ell-1)} + \Delta \mathbf{h}$
  \STATE $(\mathbf{Q}, \mathbf{K}, \mathbf{V}, \phi, \psi) \gets \mathrm{Proj}_{qkv\phi\psi}\!\left(\RMSNorm(\mathbf{u}^{(\ell)})\right)$
  \STATE $(\tilde{\mathbf{Q}}, \tilde{\mathbf{K}}) \gets \mathrm{RoPE}_{\tilde{t}_h(t) = t + \kappa_\phi\tanh(\phi_{t,h})}\!\left(\RMSNorm(\mathbf{Q}),\, \RMSNorm(\mathbf{K})\right)$
  \STATE $\mathbf{h}^{(\ell)} \gets \mathbf{u}^{(\ell)} + \textsc{NullKeyAttn}\!\left(\tilde{\mathbf{Q}}, \tilde{\mathbf{K}}, \mathbf{V}, \psi, \gamma^{(\ell)}, \mathcal{M}_{\mathrm{causal}}\right)(W_o^{(\ell)})^\top$
\ENDFOR
\STATE $\bar{\mathbf{h}} \gets \RMSNorm(\mathbf{h}^{(L_{\mathrm{pref}})})$
\STATE $\mathbf{h}_{\mathrm{lex}} \gets \sum_{\ell=1}^{L_{\mathrm{pref}}} w_{\mathrm{lex},\ell}\, \mathbf{h}^{(\ell)}$,\quad $\mathbf{h}_{\mathrm{ctx}} \gets \sum_{\ell=1}^{L_{\mathrm{pref}}} w_{\mathrm{ctx},\ell}\, \mathbf{h}^{(\ell)}$
\STATE $(\mathbf{K}_{\mathrm{mem}}, \mathbf{V}_{\mathrm{mem}}) \gets \mathrm{Proj}_{kv\phi}(\RMSNorm(\mathbf{h}_{\mathrm{lex}}), \RMSNorm(\mathbf{h}_{\mathrm{ctx}}))$
\STATE $\mathbf{s}_{\mathrm{bnd}} \gets \RMSNorm(\mathrm{vec}(\mathbf{s}^{(L_{\mathrm{pref}})}))\,W_{\mathrm{bnd}}^\top$,\quad $\mathcal{C}_{\mathrm{mem}} \gets (\mathbf{K}_{\mathrm{mem}}, \mathbf{V}_{\mathrm{mem}}, \mathbf{s}_{\mathrm{bnd}})$
\STATE \textbf{Masked Parallel Tree Stages} \textit{(in parallel over positions $c \in \mathcal{P}$; $\mathrm{In}(Z) \triangleq \RMSNorm(Z)W_{\mathrm{in}}^\top$)}
\STATE $\mathbf{y}_c \gets x_{c+1:c+K}$,\quad $\mathbf{s}_0^{(g)} \gets \RMSNorm_0(\mathbf{s}_{\mathrm{bnd},c}^{(g)})$
\STATE $H_{\mathrm{blk}} \gets \textsc{DecodeLayers}\!\left(\mathrm{In}(\mathbf{1}_K\mathbf{e}_{\mathrm{mask}}^\top + E_{\mathrm{pos}}),\, \mathbf{0},\, \mathbf{0}_K,\, \mathbf{s}_0,\, \mathcal{C}_{\mathrm{mem}},\, R_0\right)$
\STATE $H_{\mathrm{path}} \gets \textsc{DecodeLayers}\!\left(\Phi(\mathrm{In}(\mathrm{Emb}(\mathbf{y}_c)), H_{\mathrm{blk}}),\, \mathrm{Emb}(\mathbf{y}_c),\, \mathbf{1}_K,\, \mathbf{s}_0,\, \mathcal{C}_{\mathrm{mem}},\, R_{\mathrm{path}}\right)$
\STATE Sample $a \sim \mathcal{U}\{1,\dots,K-1\}$,\quad $M_k \gets \mathbb{I}[k > a]$,\quad $E_{\mathrm{obs}} \gets (\mathbf{1}_K - M) \odot \mathrm{Emb}(\mathbf{y}_c)$
\STATE $H_{\mathrm{branch}} \gets \textsc{DecodeLayers}\!\left(\Phi(\mathrm{In}(\mathrm{Mask}(\mathbf{y}_c, M)), H_{\mathrm{blk}}),\, E_{\mathrm{obs}},\, \mathbf{1}_K - M,\, \mathbf{s}_0,\, \mathcal{C}_{\mathrm{mem}},\, R_1\right)$
\STATE \textbf{Composite Masked Objective and Parameter Update}
\STATE $\mathcal{L}_{\mathrm{pref}} \gets \mathrm{MixNLL}(\bar{\mathbf{h}}, x_{2:T+1})$
\STATE $\mathcal{L}_{\mathrm{blk}} \gets \sum_{k=1}^{K} \mu_k\,\mathrm{MixNLL}(H_{\mathrm{blk},k}, y_{c,k})$
\STATE $\mathcal{L}_{\mathrm{path}} \gets \frac{1}{K-1}\sum_{k=1}^{K-1} \mathrm{MixNLL}(H_{\mathrm{path},k}, y_{c,k+1})$
\STATE $\mathcal{L}_{\mathrm{branch}} \gets \sum_{k=1}^{K} \mu^{\mathrm{branch}}_k M_k\,\mathrm{MixNLL}(H_{\mathrm{branch},k}, y_{c,k})$
\STATE $\theta \gets \mathrm{AdamW}\!\left(\theta,\, \nabla_\theta(\lambda_{\mathrm{pref}}\mathcal{L}_{\mathrm{pref}} + \lambda_{\mathrm{blk}}\mathcal{L}_{\mathrm{blk}} + \lambda_{\mathrm{path}}\mathcal{L}_{\mathrm{path}} + \lambda_{\mathrm{branch}}\mathcal{L}_{\mathrm{branch}})\right)$
\end{algorithmic}
\end{algorithm}

\begin{algorithm}[H]
\caption{Spancast Inference with Masked Parallel Tree Decoding}
\label{alg:spancast_infer}
\small
\begin{algorithmic}[1]
\STATE {\bfseries Input:} Target LLM $\mathcal{M}_{\mathrm{tgt}}$, trained Spancast drafter $\theta$, prompt $x_{1:n_0}$, horizon $K = K_{\mathrm{infer}}$, branch width $B$, depths $(R_0, R_{\mathrm{path}}, R_1)$
\STATE {\bfseries Output:} Generated token sequence $x$
\STATE Initialize $x \gets x_{1:n_0}$, $\mathcal{C}_{\mathrm{pref}} \gets \emptyset$, $\mathcal{C}_{\mathrm{mem}} \gets \emptyset$, $n \gets 0$, $\Delta x \gets x_{1:n_0}$
\STATE {\bfseries function} \textsc{DecodeLayers}($H, E_{\mathrm{obs}}, M_{\mathrm{obs}}, \mathbf{s}_0, \mathcal{C}_{\mathrm{mem}}, R$)
  \STATE \quad $(\mathbf{K}_{\mathrm{mem}}, \mathbf{V}_{\mathrm{mem}}, \mathbf{s}_{\mathrm{bnd}}) \gets \mathcal{C}_{\mathrm{mem}}$
  \FOR{$r = 1 \dots R$}
    \STATE $j \gets (r - 1) \bmod N_{\mathrm{cells}}$
    \STATE $(\Delta H, \cdot) \gets \textsc{GroupedState}_j\!\left(H + \mathbf{1}_K(\mathbf{e}_{\mathrm{depth}}^{(r)})^\top,\, \mathbf{s}_0,\, E_{\mathrm{obs}}\right)$
    \STATE $U \gets H + \Delta H \odot \eta_{\mathrm{ch}}^{(r)}$
    \IF{$M_{\mathrm{obs}} \neq \mathbf{0}_K$}
      \STATE $(\mathbf{K}_{\mathrm{obs}}, \mathbf{V}_{\mathrm{obs}}) \gets \mathrm{Proj}^{\mathrm{obs}}_{kv\phi}\!\left(\RMSNorm(M_{\mathrm{obs}} \odot U)\right)$
    \ELSE
      \STATE $(\mathbf{K}_{\mathrm{obs}}, \mathbf{V}_{\mathrm{obs}}) \gets (\emptyset, \emptyset)$
    \ENDIF
    \STATE $(\tilde{\mathbf{Q}}, \psi) \gets \mathrm{Proj}_{q\phi\psi,j}(\RMSNorm(U))$
    \STATE $O \gets \textsc{NullKeyAttn}\!\left(\tilde{\mathbf{Q}},\, [\mathbf{K}_{\mathrm{mem}},\, \mathbf{K}_{\mathrm{obs}}],\, [\mathbf{V}_{\mathrm{mem}},\, \mathbf{V}_{\mathrm{obs}}],\, \psi,\, \gamma_j,\, \mathcal{M}_{\mathrm{obs}}\right)$ \COMMENT{prefix $\cup$ causal observed}
    \STATE $H \gets U + (O W_{o,j}^\top) \odot \eta_{\mathrm{att}}^{(r)}$
  \ENDFOR
  \STATE \quad {\bfseries return} $\RMSNorm(H)$
\STATE {\bfseries end function}
\WHILE{$\mathrm{EOS} \notin \Delta x$}
  \STATE $(\bar{\mathbf{h}}, \mathcal{C}_{\mathrm{pref}}, \mathcal{C}_{\mathrm{mem}}) \gets \mathrm{EncodePrefix}(\Delta x, n;\, \mathcal{C}_{\mathrm{pref}}, \mathcal{C}_{\mathrm{mem}})$
  \STATE $(\mathbf{K}_{\mathrm{mem}}, \mathbf{V}_{\mathrm{mem}}, \mathbf{s}_{\mathrm{bnd}}) \gets \mathcal{C}_{\mathrm{mem}}$
  \STATE $c \gets n + |\Delta x|$,\quad $\mathbf{s}_0^{(g)} \gets \RMSNorm_0(\mathbf{s}_{\mathrm{bnd},c}^{(g)})$
  \STATE \textbf{Stage 0: Initial parallel span prediction}
  \STATE $H_{\mathrm{blk}} \gets \textsc{DecodeLayers}\!\left(\mathrm{In}(\mathbf{1}_K\mathbf{e}_{\mathrm{mask}}^\top + E_{\mathrm{pos}}),\, \mathbf{0},\, \mathbf{0}_K,\, \mathbf{s}_0,\, \mathcal{C}_{\mathrm{mem}},\, R_0\right)$
  \STATE $q^{(0)} \gets \mathrm{MixDist}(H_{\mathrm{blk}}, \mathcal{C}_{\mathrm{mem}})$,\quad $\mathbf{y}^{(0)} \gets \arg\max q^{(0)}$
  \STATE \textbf{Stage 1: Causal path probability scoring}
  \STATE $H_{\mathrm{path}} \gets \textsc{DecodeLayers}\!\left(\Phi(\mathrm{In}(\mathrm{Emb}(\mathbf{y}^{(0)})), H_{\mathrm{blk}}),\, \mathrm{Emb}(\mathbf{y}^{(0)}),\, \mathbf{1}_K,\, \mathbf{s}_0,\, \mathcal{C}_{\mathrm{mem}},\, R_{\mathrm{path}}\right)$
  \STATE $q \gets \big[q^{(0)}_1;\; \mathrm{MixDist}(H_{\mathrm{path},1:K-1}, \mathcal{C}_{\mathrm{mem}})\big]$,\quad $\pi_0 \gets 1$,\quad $\pi_k \gets \prod_{j=1}^{k} q_j(y^{(0)}_j)$
  \STATE \textbf{Stage 2: Two-level masked branch suffix completion}
  \STATE $\{(a^{(1)}_b, \tilde y^{(1)}_b)\}_{b=1}^{B} \gets \mathrm{TopB}\!\left(\pi_{a-1}\cdot q_a(\tilde y)\;:\; \tilde y \neq y^{(0)}_a\right)$
  \STATE $Y^{(1)}_b \gets \mathbf{y}^{(0)}[a^{(1)}_b \leftarrow \tilde y^{(1)}_b]$,\quad $M^{(1)}_{b,k} \gets \mathbb{I}[k > a^{(1)}_b]$
  \STATE $E_{\mathrm{obs}}^{(1)} \gets (\mathbf{1}_K - M^{(1)}) \odot \mathrm{Emb}(Y^{(1)})$
  \STATE $H^{(1)} \gets \textsc{DecodeLayers}\!\left(\Phi(\mathrm{In}(\mathrm{Mask}(Y^{(1)}, M^{(1)})), H_{\mathrm{blk}}),\, E_{\mathrm{obs}}^{(1)},\, \mathbf{1}_K - M^{(1)},\, \mathbf{s}_0,\, \mathcal{C}_{\mathrm{mem}},\, R_1\right)$
  \STATE $(p^{(1)}, i^{(1)}, p^{(2)}) \gets \mathrm{Top2}\!\left(\mathrm{MixDist}(H^{(1)}, \mathcal{C}_{\mathrm{mem}})\right)$
  \STATE $\hat{Y}^{(1)}_{b,k} \gets M^{(1)}_{b,k} i^{(1)}_{b,k} + (1 - M^{(1)}_{b,k}) Y^{(1)}_{b,k}$,\quad $\pi^{(1)}_{b,k} \gets \pi_{a^{(1)}_b - 1} q_{a^{(1)}_b}(\tilde y^{(1)}_b) \prod_{j=a^{(1)}_b+1}^{k} p^{(1)}_{b,j}$
  \STATE Expand Level-2 branches $Y^{(2)} \to H^{(2)} \to \hat{Y}^{(2)}$ via $\mathrm{TopB}\!\left(\pi^{(1)}_{b,a-1}\cdot p^{(2)}_{b,a}\right)$
  \STATE $\mathcal{T} \gets \mathrm{BuildTree}(\mathbf{y}^{(0)}, \hat{Y}^{(1)}, \hat{Y}^{(2)})$
  \STATE \textbf{Target Verification}
  \STATE $P_{\mathrm{tgt}} \gets \mathcal{M}_{\mathrm{tgt}}(\mathcal{T} \mid x_{1:c}^{\mathrm{tgt}})$
  \STATE $\Delta x \gets \mathrm{VerifyTree}(\mathcal{T}, P_{\mathrm{tgt}})$
  \STATE $x \gets [x;\, \Delta x]$,\quad $n \gets c$
\ENDWHILE
\STATE {\bfseries return} $x$
\end{algorithmic}
\end{algorithm}